%% file: main_v1.tex
\documentclass{article}
\usepackage{authblk}
\usepackage[utf8]{inputenc}
\usepackage[T1]{fontenc}
\usepackage{main}
\usepackage{microtype}
\usepackage{subcaption}
\usepackage{graphicx}
\usepackage{times}
\usepackage{latexsym}
\usepackage{amsmath}
\usepackage{float}
\usepackage{placeins}
\usepackage{footnote}
\usepackage{enumitem}
\usepackage{bm}
\usepackage{arydshln}
\usepackage{booktabs}
\usepackage{array}     
\usepackage{multicol}
\usepackage{multirow}
\usepackage{color}
\usepackage{xcolor}     
\usepackage{colortbl}
\usepackage{bbding}
\usepackage{makecell}
\usepackage{mathtools}
\usepackage{imakeidx}
\usepackage{longtable}
\usepackage{wrapfig}
\usepackage{algorithmic}
\usepackage{rotating}
\makeindex
\usepackage{arydshln}
\usepackage{lipsum}
\usepackage{natbib}
\usepackage[edges]{forest}
\usepackage[normalem]{ulem}
\definecolor{mydarkblue}{rgb}{0,0.08,0.45}
\usepackage[colorlinks=true,linkcolor=mydarkblue,citecolor=mydarkblue,filecolor=mydarkblue,urlcolor=mydarkblue]{hyperref}
\usepackage{CJKutf8}
\usepackage{awesomebox} 
\usepackage{bbding}
\usepackage[most]{tcolorbox}
\usepackage{booktabs}
\usepackage{geometry}
\definecolor{wkblue}{rgb}{0.2, 0.3, 0.6}
\definecolor{meta-color}{rgb}{0.5, 0.5, 0.5}
\usepackage{amsmath}
\usepackage{enumitem}
\usepackage{lscape} 
\usepackage{booktabs}
\usepackage{algorithm}   
\usepackage{setspace}

\usepackage{algorithmic}
\usepackage{tabularx,booktabs}
\usepackage{makecell}

\usepackage{amssymb}
\usepackage{pifont}
\usepackage{amsfonts}

\usepackage{booktabs} 
\usepackage{geometry} 

\usepackage{multirow}

\usepackage[tikz]{bclogo}
\usepackage[framemethod=tikz]{mdframed}
\definecolor{bgblue}{RGB}{245,243,253}
\definecolor{ttblue}{RGB}{91,194,224}

\usepackage{pgfplots}
\usepackage{pgfplotstable}

\usepackage{wrapfig}
\usepackage{graphicx}

\mdfdefinestyle{mystyle}{%
  rightline=true,
  innerleftmargin=10,
  innerrightmargin=10,
  outerlinewidth=3pt,
  topline=false,
  rightline=true,
  bottomline=false,
  skipabove=\topsep,
  skipbelow=\topsep
}

\newtcolorbox{myboxi}[1][]{
  breakable,
  title=#1,
  colback=red!5,
  colbacktitle=red!5,
  coltitle=black,
  fonttitle=\bfseries,
  bottomrule=0pt,
  toprule=0pt,
  leftrule=2pt,
  rightrule=2pt,
  titlerule=0pt,
  arc=0pt,
  outer arc=0pt,
  colframe=red,
}

\newtcolorbox{myboxnote}[1][]{
  breakable,
  title=#1,
  colback=orange!0,
  colbacktitle=orange!0,
  coltitle=black,
  fonttitle=\bfseries,
  bottomrule=0pt,
  toprule=0pt,
  leftrule=2pt,
  rightrule=2pt,
  titlerule=0pt,
  arc=0pt,
  outer arc=0pt,
  colframe=orange,
}

\newtcolorbox{myboxii}[1][]{
  breakable,
  freelance,
  title=#1,
  colback=white,
  colbacktitle=white,
  coltitle=black,
  fonttitle=\bfseries,
  bottomrule=0pt,
  boxrule=0pt,
  colframe=white,
  overlay unbroken and first={
  \draw[red!75!black,line width=3pt]
    ([xshift=5pt]frame.north west) -- 
    (frame.north west) -- 
    (frame.south west);
  \draw[red!75!black,line width=3pt]
    ([xshift=-5pt]frame.north east) -- 
    (frame.north east) -- 
    (frame.south east);
  },
  overlay unbroken app={
  \draw[red!75!black,line width=3pt,line cap=rect]
    (frame.south west) -- 
    ([xshift=5pt]frame.south west);
  \draw[red!75!black,line width=3pt,line cap=rect]
    (frame.south east) -- 
    ([xshift=-5pt]frame.south east);
  },
  overlay middle and last={
  \draw[red!75!black,line width=3pt]
    (frame.north west) -- 
    (frame.south west);
  \draw[red!75!black,line width=3pt]
    (frame.north east) -- 
    (frame.south east);
  },
  overlay last app={
  \draw[red!75!black,line width=3pt,line cap=rect]
    (frame.south west) --
    ([xshift=5pt]frame.south west);
  \draw[red!75!black,line width=3pt,line cap=rect]
    (frame.south east) --
    ([xshift=-5pt]frame.south east);
  },
}

\usepackage{fontawesome5}
\usepackage{fancyhdr} 
\usepackage{blindtext} 
\usepackage{makecell}

\DeclareCaptionFont{black}{\color{black}}

\definecolor{myblue}{rgb}{0.9, 0.1, 0.94}
\definecolor{mygreen}{rgb}{0.64, 0.56, 0.88}
\definecolor{myyellow}{rgb}{0.68, 0.6, 0.1}
\definecolor{fancygreen}{rgb}{0.33, 0.68, 0.20}
\definecolor{salmon}{rgb}{0.94, 0.52, 0.49}
\definecolor{tablegreen}{rgb}{0.82, 0.94, 0.75}
\definecolor{tableblue}{rgb}{0.81, 0.90, 0.94}
\definecolor{tablered}{rgb}{0.97, 0.85, 0.85}
\definecolor{tableorange}{rgb}{0.96, 0.85, 0.81}

\newenvironment{itemize*}%
 {\leftmargini=10pt\begin{itemize}%
  \setlength{\itemsep}{0pt}%
  \setlength{\parskip}{0pt}%
  }%
 {\end{itemize}}
\newenvironment{enumerate*}%
 {\begin{enumerate}%
  \setlength{\itemsep}{0pt}%
  \setlength{\parskip}{0pt}}%
 {\end{enumerate}}

\usepackage{xcolor}
\usepackage{listings}  

\newcommand\JSONnumbervaluestyle{\color{blue}}
\newcommand\JSONstringvaluestyle{\color{red}}

\newif\ifcolonfoundonthisline

\makeatletter

\lstdefinestyle{json}
{
  showstringspaces    = false,
  keywords            = {false,true},
  alsoletter          = 0123456789.,
  morestring          = [s]{"}{"},
  stringstyle         = \ifcolonfoundonthisline\JSONstringvaluestyle\fi,
  MoreSelectCharTable =%
    \lst@DefSaveDef{`:}\colon@json{\processColon@json},
  basicstyle          = \ttfamily,
  keywordstyle        = \ttfamily\bfseries,
}

\newcommand\processColon@json{%
  \colon@json%
  \ifnum\lst@mode=\lst@Pmode%
    \global\colonfoundonthislinetrue%
  \fi
}

\lst@AddToHook{Output}{%
  \ifcolonfoundonthisline%
    \ifnum\lst@mode=\lst@Pmode%
      \def\lst@thestyle{\JSONnumbervaluestyle}%
    \fi
  \fi
  \lsthk@DetectKeywords%
}

\lst@AddToHook{EOL}%
  {\global\colonfoundonthislinefalse}

\makeatother

\usepackage{etoolbox}
\usepackage{natbib}
\usepackage{url}
\newcounter{bibcount}
\makeatletter
\patchcmd{\@lbibitem}{\item[}{\item[\hfil\stepcounter{bibcount}{[\thebibcount]}}{}{}
\renewcommand\NAT@bibsetup%
  [1]{\setlength{\leftmargin}{\bibhang}\setlength{\itemindent}{-\parindent}%
      \setlength{\itemsep}{\bibsep}\setlength{\parsep}{\z@}}
\makeatother

\definecolor{mybrown}{RGB}{128,64,0}

\definecolor{titlecolor}{HTML}{4c9cff}
\definecolor{coolblue3}{rgb}{0.91, 0.94, 0.98}

\usetikzlibrary{arrows.meta,calc,positioning}
\pgfplotsset{compat=1.18}
\definecolor{scheduleTeal}{HTML}{187D8D}
\definecolor{schedulePurple}{HTML}{975579}
\definecolor{scheduleGray}{HTML}{627080}
\definecolor{scheduleInk}{HTML}{203040}

\definecolor{badgeGitHub}{HTML}{24292F}
\definecolor{badgeModel}{HTML}{C79100}
\definecolor{badgeData}{HTML}{0F766E}
\definecolor{badgeSFT}{HTML}{6D28D9}
\newtcbox{\relbadge}[1][badgeGitHub]{on line, nobeforeafter,
  colback=#1, colframe=#1, coltext=white,
  boxrule=0pt, arc=3.2pt, outer arc=3.2pt,
  boxsep=0pt, left=5pt, right=5pt, top=2.6pt, bottom=2.6pt,
  fontupper=\footnotesize\bfseries}
\newcommand{\hficon}{\raisebox{-.18em}{\includegraphics[height=.95em]{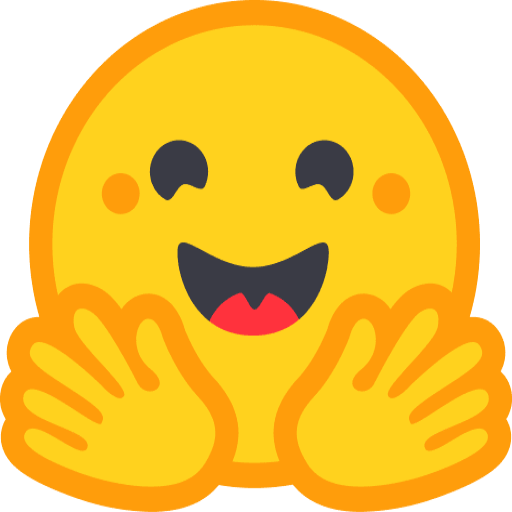}}}
\providecommand{\PaperMaiStyle}{1}

\usepackage{main_v1}
\renewcommand{\relbadge}[2][]{%
  \mbox{\footnotesize\bfseries\textcolor{black!80}{#2}}%
}

\begin{document}




\providecommand{\PLACEHOLDER}[1]{{\color{red}\textbf{[TODO: #1]}}}
\providecommand{\TODOcite}[1]{{\color{red}\textbf{[CITE?: #1]}}}
\providecommand{\revision}[1]{\textcolor{red}{#1}}
\providecommand{\modelname}{N3-266B-Base\xspace}
\providecommand{\evalmodelname}{N3-Base\\266B-A13B}

\providecommand{\pilotforty}{pilot-40B-A3B\xspace}
\providecommand{\pilottwosixsix}{pilot-266B-A13B\xspace}

\author{%
\href{https://github.com/sii-nex/Nex-N3-266B-Base}{\relbadge[badgeGitHub]{\faGithub\; GitHub}}\hspace{1.2em}%
\href{https://huggingface.co/nex-agi/Nex-N3-266B-Base}{\relbadge[badgeModel]{\hficon\; Nex N3-266B-Base}}\hspace{1.2em}%
\href{https://huggingface.co/nex-agi/Nex-N3-266B-Phase3}{\relbadge[badgeModel]{\hficon\; Nex N3-266B-Phase3}}\hspace{1.2em}%
\href{https://huggingface.co/datasets/nex-agi/Nex-N3-266B-Base-PretrainData}{\relbadge[badgeData]{\hficon\; Pretrain Data}}\hspace{1.2em}%
\href{https://huggingface.co/datasets/nex-agi/Nex-N3-266B-Base-Tiny-SFT}{\relbadge[badgeSFT]{\hficon\; Tiny-SFT Data}}%
}

\title{Nex N3-266B-Base Technical Report\\[0.3em] Scaling Human Supervision to the Full Pre-training Corpus}


\input{preamble}

\maketitle
\ifdefined\PaperRecyclerStyle
\pagestyle{plain}
\else
\ifdefined\PaperMaiStyle
\pagestyle{plain}
\else
\pagestyle{fancy}
\thispagestyle{fancy}
\fancyhead{}
\renewcommand{\headrulewidth}{0pt}
\setlength{\headsep}{2mm} 
\fi
\fi


\renewcommand{\thefootnote}{}
\ifdefined\PaperRecyclerStyle\vspace{2pt}\else\vspace{-50pt}\fi


\vspace{10pt}

\begin{abstract}

We present \modelname{}, a pre-trained mixture-of-experts (MoE) model with 266B total and 13B active parameters, trained from scratch on 15.8T tokens in two months. Human supervision of pre-training data has so far been limited to filters and spot checks. We instead build it into the pipelines that produce the data: researchers define explicit quality standards for each family of pipelines, and agents test every pipeline against these standards and rebuild it wherever it fails. We apply these pipelines across all 4,000+ datasets in our corpus.

We systematically evaluate \modelname{} using \emph{prompted evaluation} under both few-shot and zero-shot protocols, the same \emph{tiny-SFT} applied to every base model, and \emph{log perplexity}, alongside benchmark test-set contamination detection and anti-hacking evaluation. \modelname{} achieves an average score of 80.63 across 17 screened benchmarks, on par with Hy4-Flash-Base (80.47). After the same lightweight SFT, it leads across 18 general benchmarks (76.30 vs. 74.11) and on five of six agentic benchmarks.

We release two base checkpoints, before and after annealing, for organizations with and without abundant domain data. 514B tokens of verified pre-training data with processing traces; and the tiny-SFT data. Together with this report documenting the data mixture, processing pipelines, and training recipe, \modelname{} is a frontier-scale base model developed through pipeline-level supervision and agentic loops, with a data pipeline that is inspectable end to end.

  \begin{figure}[h]
      \centering
      \includegraphics[width=0.96\linewidth]{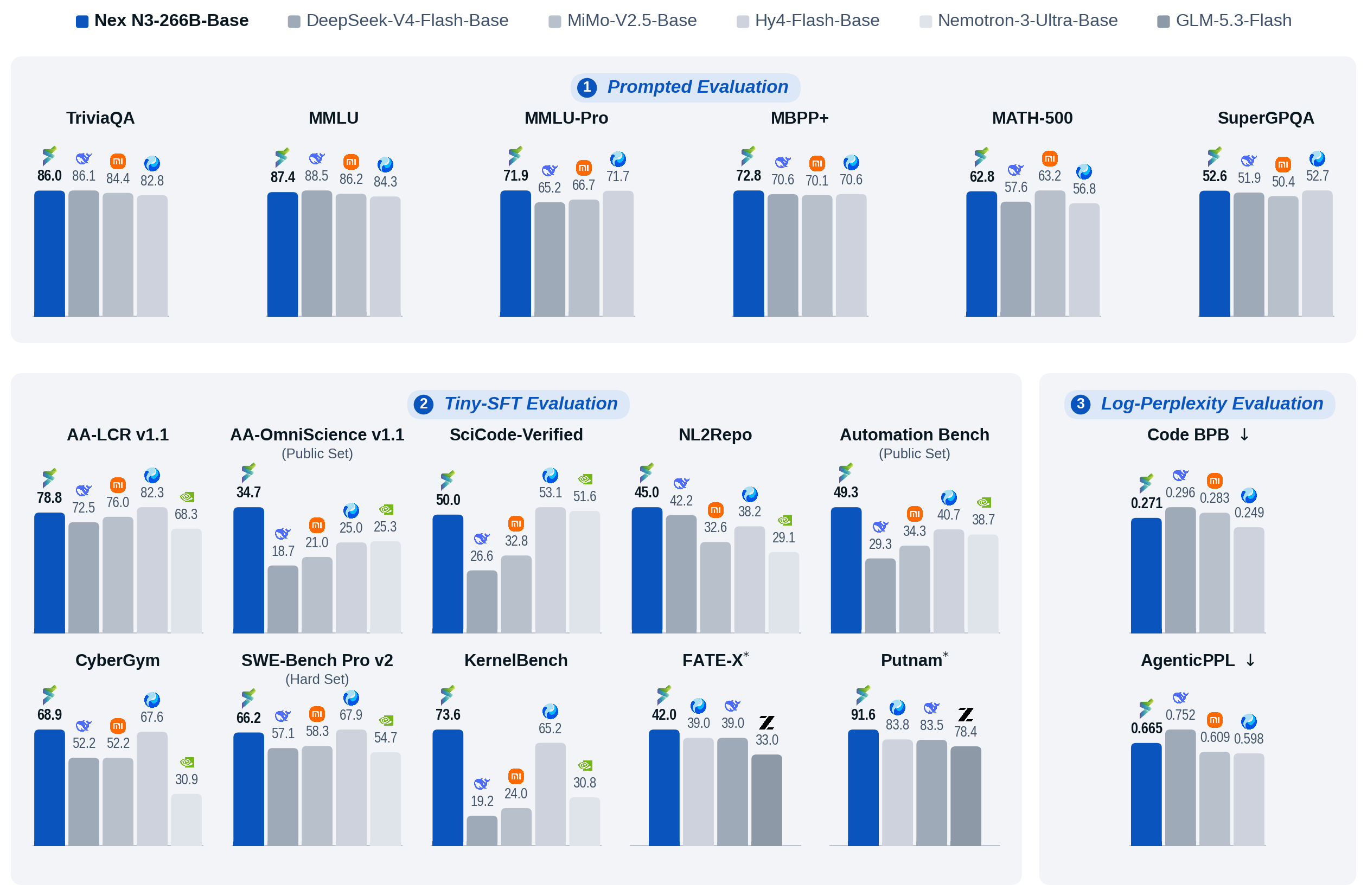}
      \caption{\textbf{Performance of \modelname{}}. (1)~Prompted evaluation of the base models. (2)~Evaluation after Tiny-SFT, one epoch of the same lightweight SFT applied to every base model to probe its potential. (3)~Log-perplexity of the base checkpoints. $\downarrow$ indicates that lower is better. Asterisked benchmarks ($^{*}$) compare against the vendors' officially released post-trained models.}
      \label{fig:teaser}
  \end{figure}

\end{abstract}

\clearpage

\pagestyle{fancy}
\lhead{\rightmark}
\renewcommand{\headrulewidth}{0.7pt}
\setlength{\headsep}{5mm}



\renewcommand{\thefootnote}{\arabic{footnote}}
\setcounter{footnote}{0}  

\ApplyPaperBodyStyle
\begingroup
\setcounter{tocdepth}{2}
\tableofcontents
\endgroup
\clearpage

\input{1_intro}
\input{2_architecture}
\input{3_data}
\input{4_training}
\input{5_evaluation}

\input{6_contamination}
\input{7_discussion}
\input{8_release}

\input{author_contributions}

\clearpage
\bibliographystyle{acl_natbib}
\bibliography{main}

\clearpage
\appendix
\input{appendix_A_training}
\input{appendix_B_evaluation}
\input{appendix_C_contamination}

\end{document}

%% file: preamble.tex
\providecommand{\todo}[1]{\textcolor{red}{[TODO: #1]}}

\setcounter{topnumber}{3}
\setcounter{bottomnumber}{2}
\setcounter{totalnumber}{4}
\renewcommand{\topfraction}{0.9}
\renewcommand{\bottomfraction}{0.6}
\renewcommand{\textfraction}{0.07}
\renewcommand{\floatpagefraction}{0.7}
\newcommand{\MethodFull}{Chain of Pull Requests\xspace}
\newcommand{\methodShort}{daVinci-Agency\xspace}
\newcommand{\ourDataset}{daVinci-Agency\xspace}
\definecolor{medalGold}{HTML}{D4A017}
\definecolor{medalSilver}{HTML}{9EA3A8}
\definecolor{medalBronze}{HTML}{B0703C}
\providecommand{\rankmedal}[2]{\tikz[baseline=(m.base)]{%
  \fill[#1!65!black] (-0.11,0.06)--(-0.17,0.30)--(-0.06,0.30)--(0.0,0.10)--cycle;%
  \fill[#1!65!black] (0.11,0.06)--(0.17,0.30)--(0.06,0.30)--(0.0,0.10)--cycle;%
  \fill[#1] (0,0) circle (0.155);%
  \draw[white,line width=0.35pt] (0,0) circle (0.12);%
  \node[inner sep=0pt,font=\sffamily\bfseries\scriptsize,text=white] (m) at (0,-0.005) {#2};}\,}
\providecommand{\goldmedal}{\rankmedal{medalGold}{1}}
\providecommand{\silvermedal}{\rankmedal{medalSilver}{2}}
\providecommand{\bronzemedal}{\rankmedal{medalBronze}{3}}

%% file: 1_intro.tex
\section{Introduction}
We present \modelname{}, a mixture-of-experts base model with 266B total and 13B active parameters, trained from scratch on 15.8T tokens with a 1M-token context. The run took two months, a pace made possible by the recursive self-improvement (RSI) workflow of \emph{No Second Run}~\citep{nsr2026}, in which agents and researchers diagnose, repair, and verify the system that produces the model. This report describes the architecture, data, training, and evaluation of \modelname{}. We focus on scaling data quality: how human supervision can reach every dataset in a frontier pre-training corpus.

Pre-training data already carry supervision through filters, reference answers, and execution feedback, but the human judgment behind it is applied unevenly. A few slices of a corpus are checked carefully. Most are trusted on a provider's claim or a spot check, because no team can inspect trillions of tokens. This matters beyond data quality. Scaling laws forecast a ``data wall'' in which high-quality public text runs out~\citep{kaplan2020scaling,hoffmann2022chinchilla,villalobos2022data,muennighoff2023data}, but the forecast takes the value of existing data as fixed. Raising that value, by processing and verifying data better, is one way to move the wall (Section~\ref{sec:discussion}).

Raising the value of data, however, is not a matter of checking it once. It is tempting to validate a dataset or a rewrite on a proxy model and carry the decision forward, but our experiments show that this fails for two reasons (Section~\ref{sec:relativity}). First, data value depends on the learner and the training configuration. The same rewrite of a competitive-programming dataset lowers LiveCodeBench v5~\citep{jain2025livecodebench} by 6.63 points for Qwen3-30B-A3B-Base~\citep{yang2025qwen3}, leaves 801-30B-A3B-Base~\citep{nsr2026} roughly unchanged, and raises DeepSeek-V4-Flash-Base~\citep{deepseek2026v4} by 6.55 points (Section~\ref{sec:relativity-init}). The same target data yields more when concentrated in a short window than when spread over a long one (Section~\ref{sec:relativity-concentration}), and with the same data, restricting Muon to feed-forward layers costs \pilotforty{} about 10\% more data but costs \pilottwosixsix{} more than 30\% (Section~\ref{sec:relativity-scale}). 
Second, as the learning signal from clean data weakens, persistent noise can increasingly interfere with optimization (Section~\ref{sec:noise}).
Data must therefore be re-verified across the whole corpus whenever the data pipeline changes, far more often than researchers can manage by hand.

We address this by building supervision into the pipelines that produce the data, rather than applying on specific data sources. For each family of pipelines, researchers write down once what correct, learnable data looks like: answers that follow from their reasoning, code that passes its tests, rewrites that lose no facts. Agents then test every pipeline against these standards, trace each failure to its cause, and rebuild the pipeline. We call these loops over pipelines \emph{meta-loops} (Section~\ref{sec:metaloop}). Verification is carried out per source--pipeline pair, and every dataset a pair produces inherits its verdict. In this way, 264 verification experiments and 2,675 evaluations covered all of the more than 4,000 datasets in our corpus. At the most complex level, where pipelines synthesize executable environments (Section~\ref{sec:metaloop-repo}), researchers remain substantially involved in pipeline design. Meta-loops extend the reach of their judgments by making the resulting verification criteria reusable.

This supervision pays off in the data itself: verified pipelines make existing sources more useful for training. We continued pre-training an 801-30B-A3B checkpoint for 300B tokens, keeping the source text (Nemotron-CC)~\citep{su2024nemotroncc} and the token budget fixed and changing only the processing pipeline. On the original text the model plateaus, with MMLU-Pro~\citep{wang2024mmlupro} ending 0.8 points below its start. On the rewritten text it keeps improving, ending 3.1 points ahead of the original (Section~\ref{sec:metaloop-supervision}). In a targeted probe, six successive versions of a data pipeline raise a student fine-tuned from Qwen3-235B-A22B~\citep{yang2025qwen3} to 84.0\% on SimpleQA~\citep{wei2024simpleqa}, far above its starting point (56.1\%) and the closed-book score of the generator that wrote the data (35.6\%). The pipeline supplies the generator with retrieved and cleaned source documents (Section~\ref{sec:metaloop-teacher}).

Whether such gains carry over to the final model can only be judged by comparing base models, which is easy to get wrong. We therefore spent as much care on evaluating \modelname{} as on training it. We evaluate it through three complementary lenses (Section~\ref{sec:eval}):
(i) \emph{Prompted evaluation} compares raw checkpoints on 17 benchmarks under few-shot or zero-shot prompts;
(ii) \emph{Tiny-SFT evaluation} applies one identical lightweight SFT recipe to every base model, so that 18 general and 6 agentic benchmarks can be run without differences in post-training confounding the comparison, plus 3 formal theorem-proving benchmarks where we compare our Tiny-SFTed model against other fully post-trained released models instead; and
(iii) \emph{Log-perplexity evaluation} measures how well each base model predicts held-out text (bits per byte)~\citep{pretrainingindex2026} and fixed terminal-agent trajectories (AgenticPPL)~\citep{chai2026agenticppl} without task-specific elicitation prompts or generated answers. 

To make the comparison scientifically sound, we take two measures:
(i) we run contamination detection on all candidate benchmarks and models in \emph{Prompted evaluation}, and compare models only on benchmarks that pass this screening (Section~\ref{sec:contamination}, Appendix~\ref{app:contamination}); and
(ii) within prompted evaluation, we run all four models under both few-shot and zero-shot protocols on 15 benchmarks. Switching protocols changes the top-ranked model on 14 of them, so we report both rather than relying on a single protocol (Section~\ref{sec:eval-protocol-sensitivity}).

Under these conditions, \modelname{} averages 80.63 on the 17 screened prompted-evaluation benchmarks, on par with Hy4-Flash-Base~\citep{hy4flash} (80.47) and ahead of DeepSeek-V4-Flash-Base~\citep{deepseek2026v4} (80.05) and MiMo-V2.5-Base~\citep{mimov25} (79.17). After Tiny-SFT, it has the highest average on the 18 general benchmarks (76.30, against 74.11 for Hy4-Flash-Base~\citep{hy4flash} and 72.27 for Nemotron-3-Ultra~\citep{nvidia_nemotron_3_ultra_2026}, which activates about four times as many parameters per token) and leads on five of six agentic benchmarks. Its log perplexity is competitive on code and scientific text but worse on news and fiction, which our data recipe did not target. We report log perplexity with caution: cross-model comparisons remain sensitive to tokenizers and training mixtures, and lower loss does not necessarily translate into stronger downstream or post-training performance. We discuss these limitations in Section~\ref{sec:eval-language-modeling} and hope this increasingly popular metric will be interpreted with similar care.

\input{tables/release_openness}

Finally, for anyone looking to inspect and build on this work, we release two base checkpoints, before and after annealing, so that organizations with abundant domain data can continue pre-training while those with little data can post-train directly. We also release 514B tokens of verified pre-training data with processing traces from raw sources to released text, and the Tiny-SFT data used to compare base models. Together with this report, which documents the data mixture, token counts, processing pipeline, and training recipe, the release makes \modelname{} a frontier-scale base model whose data pipeline can be inspected end to end (Table~\ref{tab:release-openness}, Section~\ref{sec:release}).

Section~\ref{sec:architecture} describes the model architecture and examines its phase sensitivity. Section~\ref{sec:data} explains why data requires systematic verification, presents meta-loops, and details three verified pipelines. Section~\ref{sec:recipe} presents the training recipe, controlled studies of sparse-attention training, and recommended adaptation settings. Sections~\ref{sec:eval} and~\ref{sec:contamination} report model evaluations, contamination analysis, and anti-hacking checks. Section~\ref{sec:discussion} discusses what these results imply for the data wall, and Section~\ref{sec:release} describes the open release.

%% file: tables/release_openness.tex
\providecommand{\relyes}{\ding{51}}
\providecommand{\relno}{\textcolor{black!35}{--}}
\providecommand{\relpart}{\textcolor{black!60}{$\circ$}}
\providecommand{\relunk}{\textcolor{red}{\textbf{?}}}
\begin{table*}[t]
\centering
\caption{What base-model releases make available.
\relyes: released or documented; \relpart: partially; \relno: not released.
Existing releases either offer strong performance with mostly final weights and
limited disclosure, or share intermediate checkpoints and corpora without matching frontier performance. \modelname{} pairs a pre-annealing checkpoint and a verified data subset with
frontier-scale performance, a multi-model recitation audit, and the Tiny-SFT
evaluation set.}
\label{tab:release-openness}
\small
\setlength{\tabcolsep}{3.6pt}
\renewcommand{\arraystretch}{1.15}
\resizebox{\linewidth}{!}{%
\begin{tabular}{@{}lc|cc|ccc|ccc|cc@{}}
\toprule
& & \multicolumn{2}{c|}{\textbf{Weights}} & \multicolumn{3}{c|}{\textbf{Documentation}} & \multicolumn{3}{c|}{\textbf{Data}} & \multicolumn{2}{c}{\textbf{Evaluation}} \\
Release & \makecell{Total /\\active}
& Final & \makecell{Pre-\\anneal}
& Recipe & \makecell{Mixture \&\\tokens} & \makecell{Processing\\pipeline}
& \makecell{Pre-train\\data} & \makecell{Verified\\per unit} & \makecell{Processing\\traces}
& \makecell{Recitation\\audit} & \makecell{SFT probe\\data} \\
\midrule
\multicolumn{12}{@{}l}{\textit{Open weights, frontier performance}} \\
DeepSeek-V4-Flash-Base~\citep{deepseek2026v4} & 284B / 13B & \relyes & \relno & \relyes & \relpart & \relno & \relno & \relno & \relno & \relno & \relno \\
Hy4-Flash-Base~\citep{hy4flash} & 220B / 12B & \relyes & \relno & \relno & \relno & \relno & \relno & \relno & \relno & \relno & \relno \\
MiMo-V2.5-Base~\citep{mimov25} & 310B / 15B & \relyes & \relno & \relpart & \relpart & \relno & \relno & \relno & \relno & \relno & \relno \\
Nemotron-3-Ultra-Base~\citep{nvidia_nemotron_3_ultra_2026} & 550B / 55B & \relyes & \relno & \relyes & \relyes & \relyes & \relyes & \relno & \relno & \relno & \relyes \\
\midrule
\multicolumn{12}{@{}l}{\textit{Open-data research releases}} \\
OLMo 3~\citep{olmo3_2025} & 32B / 32B & \relyes & \relyes & \relyes & \relyes & \relyes & \relyes & \relno & \relno & \relno & \relyes \\
Marin-Base~\citep{dial2026_marin_535b_architecture} & 535B / 23B & \relyes & \relyes & \relyes & \relyes & \relyes & \relyes & \relno & \relno & \relno & \relno \\
\midrule
\rowcolor{blue!6}
\textbf{\modelname{} (ours)} & 266B / 13B & \relyes & \relyes & \relyes & \relyes & \relyes & \relyes\,(514B) & \relyes & \relyes & \relyes & \relyes \\
\bottomrule
\end{tabular}}

\vspace{2pt}
\end{table*}

%% file: 2_architecture.tex
\section{Model Architecture}
\label{sec:architecture}

\subsection{Overview}
\modelname{} is a mixture-of-experts transformer with 265.4B total
parameters and 13.8B activated parameters per token. It has 43 Transformer
layers: the first three are dense and the remaining 40 are MoE layers. Each
MoE layer has 256 routed experts and one shared expert, with six routed experts
selected for each token.

\modelname{} is based on the DeepSeek-V4-Flash architecture~\citep{deepseek2026v4}.
Building on this architecture, we make the following changes:

\begin{itemize}
    \item the first three
hash-routed MoE layers are replaced with dense SwiGLU~\citep{shazeer2020glu}
layers;
    \item  the Sinkhorn-normalized manifold-constrained hyper-connections
(mHC)~\citep{xie2025mhc} are replaced with Identity HC\footnote{\url{https://zhuanlan.zhihu.com/p/2010852389670908320}}
with an expansion rate of 4;
    \item the multi-token prediction (MTP) module
is omitted~\citep{gloeckle2024mtp,liu2024deepseek}.
\end{itemize}

Attention begins with two
sliding-window layers and then alternates compressed sparse attention (CSA)
and heavily compressed attention (HCA)~\citep{deepseek2026v4}. The indexer has
64 heads with head dimension 128 and selects the top 512 positions.
We use RMSNorm~\citep{zhang2019rmsnorm} for normalization. Table~\ref{tab:n266-arch}
summarizes the main configuration.

To explore training configurations quickly, we also construct \pilotforty{}, a
smaller-scale variant of the same model family. \pilotforty{} has 39.7B total parameters
and 3.3B activated parameters, with 27 Transformer layers (3 dense and 24 MoE),
a 2,560-dimensional hidden state, and 160 routed experts per MoE layer. It keeps
the attention pattern, expert topology, indexer design, and residual structure
of \modelname{} while scaling down width, depth, and expert count. We use \pilotforty{}
for low-cost ablations that require several parallel runs trained from scratch
for a comparable token budget. \pilotforty{} is a configuration-exploration proxy rather
than a direct performance counterpart:
the findings of Section~\ref{sec:relativity-scale} show that a recipe decision
verified at one size need not transfer to the other.

\begin{table}[t]
\centering
\newsavebox{\archbox}
\sbox{\archbox}{%
\scriptsize
\setlength{\tabcolsep}{3.5pt}
\renewcommand{\arraystretch}{1.22}
\begin{tabular}{@{}lll@{\hspace{14pt}}lll@{}}
\toprule
\multicolumn{3}{c}{Shared} & \multicolumn{3}{c}{Model-specific} \\
\cmidrule(r){1-3} \cmidrule{4-6}
Setting & \multicolumn{2}{c}{\modelname{} and pilot-40B-A3B} & Setting & \modelname{} & pilot-40B-A3B \\
\midrule
Experts per token & \multicolumn{2}{c}{6 routed + 1 shared} & Total / activated parameters & 265.4B / 13.8B & 39.7B / 3.3B \\
Attention pattern & \multicolumn{2}{c}{2 SWA, then CSA/HCA} & Transformer layers & 43 & 27 \\
Sliding-window size & \multicolumn{2}{c}{128} & dense / MoE layers & 3 / 40 & 3 / 24 \\
Indexer head dimension & \multicolumn{2}{c}{128} & Hidden size & 4,096 & 2,560 \\
Indexer top-$K$ & \multicolumn{2}{c}{512} & FFN intermediate (dense / expert) & 14,336 / 2,048 & 8,960 / 1,280 \\
Residual connection & \multicolumn{2}{c}{Identity HC, expansion rate 4} & Routed experts per MoE layer & 256 & 160 \\
Activation & \multicolumn{2}{c}{SwiGLU} & Attention heads / head dimension & 64 / 512 & 32 / 256 \\
Normalization & \multicolumn{2}{c}{RMSNorm} & Q LoRA rank & 1,024 & 640 \\
Tokenizer / vocabulary & \multicolumn{2}{c}{129,280} & Output groups / LoRA rank & 8 / 1,024 & 8 / 640 \\
Maximum position embeddings & \multicolumn{2}{c}{1,048,576} & SWA / CSA / HCA layers & 2 / 21 / 20 & 2 / 13 / 12 \\
Weight dtype & \multicolumn{2}{c}{BF16} & Indexer heads & 64 & 32 \\
\bottomrule
\end{tabular}}
\resizebox{\linewidth}{!}{\usebox{\archbox}}
\caption{Architecture configuration of
\modelname{} and of \pilotforty{}, the smaller model of the same family used for the
controlled experiments. The activated counts assume the 6-of-$N$ routed experts plus the shared expert.
}
\label{tab:n266-arch}
\end{table}

\subsection{Phase Vulnerability of the DeepSeek Architecture}
\label{sec:recipe-phase-attack}

The DeepSeek-V4 series incorporates Compressed Sparse Attention (CSA), which aggregates 
consecutive source tokens at a fixed stride before attending to them.
The aggregation introduces a positional coordinate with no counterpart in an uncompressed transformer: the offset of a token relative to the boundary of the window that absorbs it. 
For stride $S$ and zero-indexed position $t$, we call $\phi_S(t) = t \bmod S$ the \emph{phase} of 
that token. \citet{zhu2026periodicweakspotsphase} discovered that two similar prompts
carrying the same evidence at nearly the same depth in the context can differ in phase, and
attention components that specialize in distinct phases retrieve that evidence
unequally. They named the failure mode \emph{Periodic Weak Spots} and designed 
a phase-indexed needle-in-a-haystack retrieval task, which we
refer to as NIAH-P, to identify the effect. 
The task prepares a 128{,}000-token prompt holding 16{,}000 four-token key--value records. 
The target pair is pinned and 256 queries are replicated across eight residues of the target key 
position, so that a residue shift relocates the same evidence without altering its content, its depth, or the prompt length. 
The phase vulnerability of CSA is observed in that retrieval accuracy varies substantially across 
eight residues but exhibits an approximately period-four pattern, matching the value of the stride.
Since \modelname{} also incorporates CSA, where the stride is four, the same diagnostic applies to it. 
So we conduct experiments to investigate whether such phase vulnerability is observed 
throughout the whole training process, or in other long-context tasks.

\begin{figure}[ht]
\centering\includegraphics[width=\linewidth]{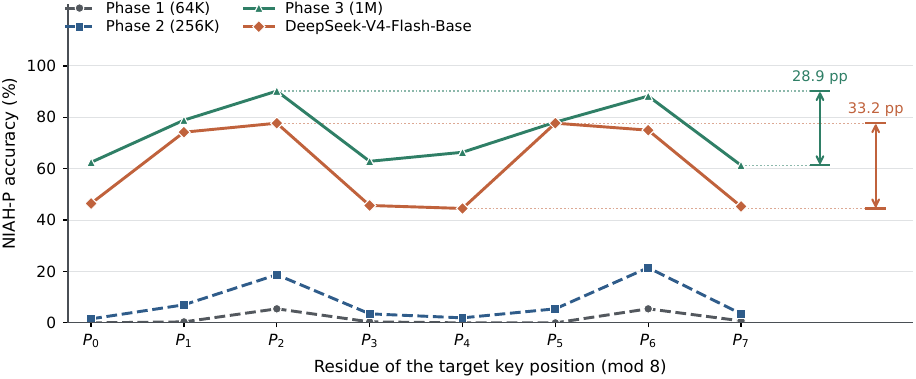}
\caption{NIAH-P accuracy by residue of the target key position. 
Each point aggregates 256 queries. Retrieval
improves by 72.0\ pp from training stage Phase~1 to Phase~3, and Phase~3 exceeds
DeepSeek-V4-Flash-Base on accuracy while carrying a smaller phase gap.}
\label{fig:niahp}
\end{figure}

\paragraph{NIAH-P across the constant-learning-rate stages}
We evaluate NIAH-P following the reference
implementation\footnote{\url{https://github.com/UltimateJupiter/Periodic-Weak-Spots},
commit \texttt{09c1099}.}, preserving its prompt construction, record count, target
index, binding replication, decoding budget and scorer. All models and checkpoints are 
evaluated on the same 2{,}048 inputs. 
Figure~\ref{fig:niahp} reports the final checkpoint of each of the
three constant-learning-rate pre-training stages, Phase 1-3, which introduce 64K, 256K and 1M
context data respectively (details are reported in Section~\ref{sec:recipe-stages}), 
alongside DeepSeek-V4-Flash-Base as an external reference. 
The phase vulnerability is observed: 
every curve is governed by the residue modulo four (consistent with 
the stride-four nature of CSA) rather than modulo
eight: letting $P_i$ denote accuracy for residue class $i$, $P_i$ and $P_{i+4}$ agree to within 3.91 \ pp, against spreads that
reach 33.20 \ pp throughout the full cycle. 

We also observe that retrieval accuracy increases from 1.56\% at Phase~1 to 7.91\% at Phase~2 and 
73.58\% at Phase~3, benefiting from longer-context data with high quality entering the mixture 
and sufficient long-context training process.
Therefore, Phase~3 outperforms DeepSeek-V4-Flash-Base on both axes that NIAH-P separates:
it retrieves more accurately, averaging 73.58\% against 60.84\%, and shows less obvious phase 
vulnerability, with a gap of 28.91 \ pp against 33.20 \ pp across four phases.

\begin{figure}[ht]
\centering\includegraphics[width=\linewidth]{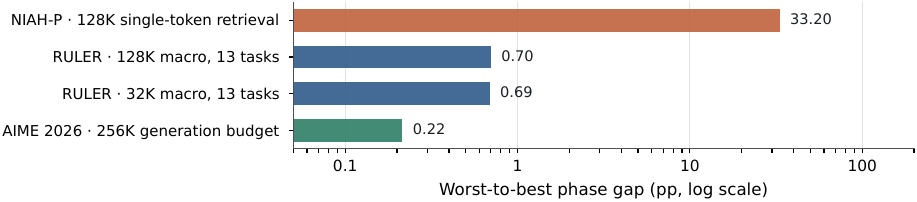}
\caption{Worst-to-best phase gap by evaluation on different benchmarks.}
\label{fig:phasegap}
\end{figure}

\paragraph{Phase shift on other long-context evaluations}
We construct the shift by inserting whitespace tokens at content-neutral positions
ahead of the material a task depends on, which advances the residue of that anchor
while leaving the documents, the question and the scoring rule untouched. Each
condition is paired against the unmodified prompt and scored by the official metric
of the benchmark. On RULER~\citep{hsieh2024ruler} we sweep the anchor across residues 
and take the macro-average over all 13 tasks at 32K and 128K budgets. On AIME 2026~\citep{dekoninck2026matharena}, where the
burden falls on a long generation rather than a long input 
(generation budget set to 256K tokens and testing on post-trained models), 
we compare accuracy scores gained on all modified versions of the same question.
Figure~\ref{fig:phasegap} places the resulting gaps on a common axis. Every gap
measured outside NIAH-P stays below 1\ pp: at most 0.69 and 0.70\ pp for the RULER
macro score at 32K and 128K, and 0.22\ pp on AIME 2026. 
In contrast, NIAH-P separates the retrieval accuracy by at most 33.20\ pp.

We conclude that the vulnerability is confined to the regime the NIAH-P task was built for, where a 
single token of evidence carries the entire answer and no redundancy is available to recover it.
In other long-context situations, the vulnerability is not observed as significant.

%% file: 3_data.tex
\DeclareRobustCommand{\datarevision}[1]{\textcolor{red}{#1}}

\section[Data]{Data}
\label{sec:data}

This section describes how we evaluate, process, and verify data for
\modelname{}. Its pre-training corpus comprises more than 4,000 datasets,
with pipelines spanning raw-data acquisition through environment synthesis.
We first explain why data quality requires systematic
verification (Section~\ref{sec:relativity}). We then present meta-loops, which
scale human supervision by translating expert-defined goals and criteria into
pipeline verification and improvement across the corpus
(Section~\ref{sec:metaloop}). Three pipeline studies illustrate how this
approach improves training data, from web-text rewriting to environment
synthesis (Section~\ref{sec:pipelines-practice}).

\subsection[Why Data Requires Systematic Verification]{Why Data Requires Systematic Verification}
\label{sec:relativity}

Preparing data for \modelname{} requires considering the capabilities it is intended to support and whether its processing meets the required
quality standards. Data value depends on the learner and training
configuration, so improvements observed in one setting may not carry over to another (Section~\ref{sec:relativity-init}). Meanwhile, noise in the training data
takes a growing share of the training signal as learning progresses, making
reliable data processing increasingly important (Section~\ref{sec:noise}).

\subsubsection[Value Depends on the Learner and Training Configuration]{Value Depends on the Learner and Training Configuration}
\label{sec:relativity-init}

We first examine how data value depends on the learner and the
training configuration.

\paragraph{Starting checkpoint}
Depending on the starting checkpoint, a fixed dataset can induce distinct
output behaviors, and the same rewrite can yield opposite effects on model
performance.

For the learner experiments, we use a single 2.6B-token competitive-programming
SFT corpus. We run two experiments. In the first, holding the original dataset fixed, we
train two different starting checkpoints under identical settings and compare
their learned output behaviors. In the second, holding every programming problem
fixed, we compare the original reasoning traces against a pipeline-rewritten
version across three starting checkpoints. All runs use the same training configuration
and evaluation setup, with learning rates decaying from $5\times10^{-5}$ to
$5\times10^{-6}$. We evaluate on LiveCodeBench v5~\citep{jain2025livecodebench}
and LiveCodeBench Pro~\citep{zheng2025livecodebenchpro}.

\begin{figure}[H]
  \centering
  \begin{subfigure}[b]{0.50\linewidth}
    \centering
    \small
    \setlength{\tabcolsep}{3pt}
    \begin{tabular}{lcccc}
      \toprule
      & \multicolumn{2}{c}{\shortstack{Qwen3-30B-A3B-\\Base}}
      & \multicolumn{2}{c}{\shortstack{801-30B-A3B-\\Base}} \\
      \cmidrule(lr){2-3} \cmidrule(lr){4-5}
      Metric & LCB v5 & LCB Pro & LCB v5 & LCB Pro \\
      \midrule
      Score & 70.61 & 40.70 & 86.29 & 66.77 \\
      \midrule
      Tokens, mean   & 65,109 & 104,885 & 47,712 & 71,586 \\
      Tokens, median & 55,644 & 103,030 & 43,200 & 68,555 \\
      ``wait''       & 136.0  & 228.1   & 80.5   & 129.9 \\
      ``wait''/1K tokens & 2.09 & 2.17    & 1.69   & 1.81 \\
      ``hmm''        & 13.3   & 27.3    & 6.6    & 13.2 \\
      Truncated      & 2.42\% & 7.77\%  & 0.09\% & 0.00\% \\
      \bottomrule
    \end{tabular}
    \caption{Same SFT corpus, two starting checkpoints.}
    \label{fig:relativity-init-style}
  \end{subfigure}%
  \hfill
  \begin{subfigure}[b]{0.48\linewidth}
    \centering
    \includegraphics[width=\linewidth]{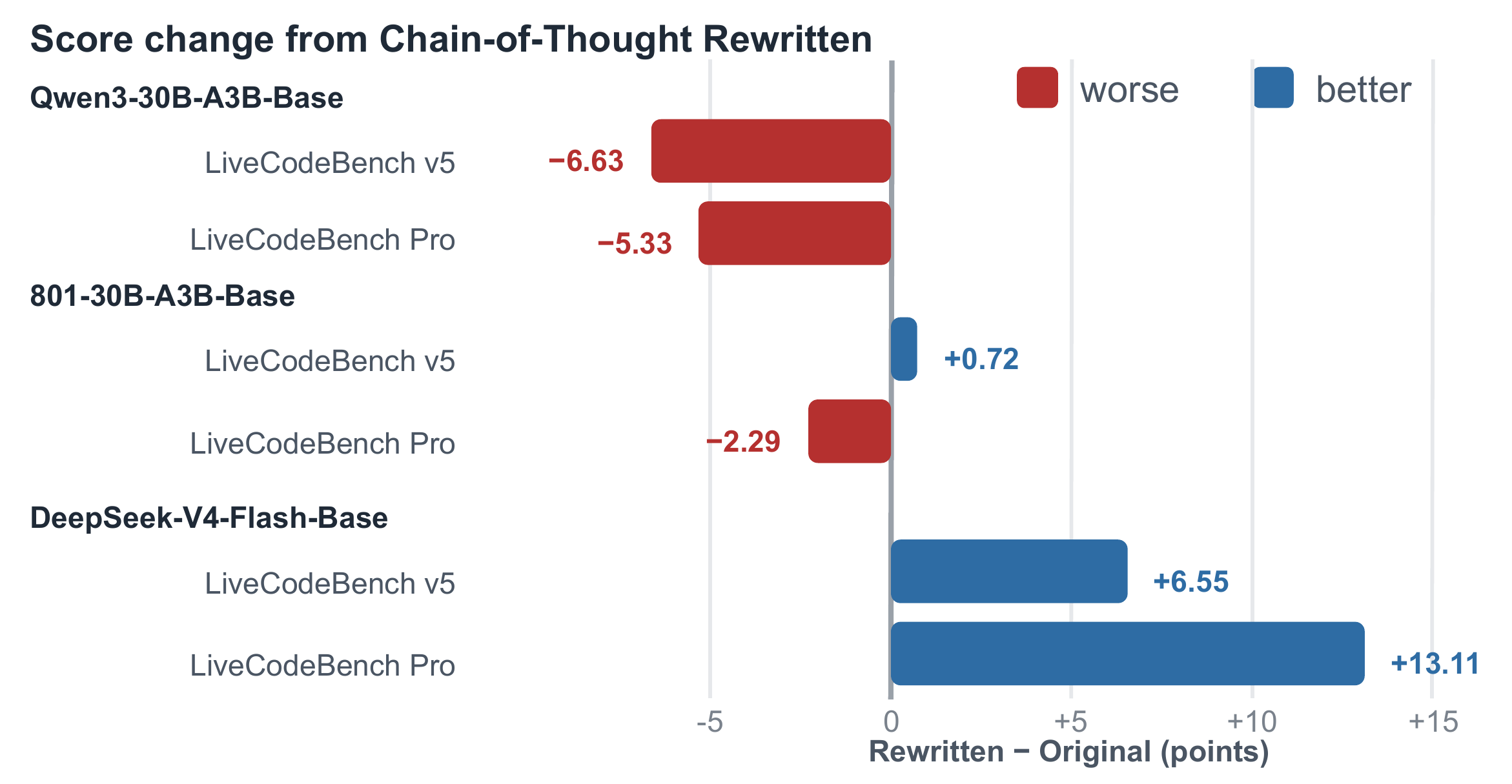}
    \caption{Same problems with rewritten reasoning.}
    \label{fig:relativity-init-rewrite}
  \end{subfigure}
\caption{The same SFT corpus, a 2.6B-token competitive-programming set, yields different behavior and different gains depending on the starting checkpoint. (a)~
Token counts and occurrences of ``wait'' and ``hmm'' are averaged over answers, with the median also reported for tokens. The ``wait''/1K tokens\ denotes occurrences per 1,000 tokens, and Truncated denotes the fraction of answers reaching the generation limit (256K). LCB denotes LiveCodeBench. (b)~Score change (rewritten minus original) for three starting checkpoints when reasoning traces are rewritten by our pipeline with DeepSeek-V4-Flash as the generator, keeping every problem fixed.}
  \label{fig:relativity-init}
\end{figure}

In the first experiment, we initialize from Qwen3-30B-A3B-Base~\citep{yang2025qwen3} and 801-30B-A3B-Base~\citep{nsr2026}, sharing the same parameter size and model architecture. We train both on the same SFT data under the same setup and report their benchmark scores and output statistics (Figure~\ref{fig:relativity-init}a).

Both models adopt the dataset's reasoning convention, opening their chains of thought with ``We need solve problem\ldots'' just as the training examples do. Beyond this shared opening, however, their behaviors diverge sharply. On both benchmarks, the model initialized from Qwen3-30B-A3B-Base generates roughly $1.4\times$ as many tokens per answer, uses hesitation markers such as ``wait'' and ``hmm'' far more frequently, and hits the length limit on 2.42\% of LiveCodeBench v5 answers and 7.77\% of LiveCodeBench Pro answers, compared with 0.09\% and 0.00\% for the model initialized from 801-30B-A3B-Base. Even after normalizing per 1K tokens, the ``wait'' frequency remains higher (2.09 vs.\ 1.69 on v5; 2.17 vs.\ 1.81 on Pro). Thus, a fixed dataset does not instill a single uniform pattern, and each learner extracts a behavior shaped by its prior state.

Next, keeping every problem unchanged, we rewrote the reasoning traces in this dataset using our pipeline (Section~\ref{sec:metaloop}) with DeepSeek-V4-Flash as the generator, and trained three starting checkpoints on both the original and rewritten versions. Whether the rewrite helps depends entirely on which checkpoint learns from it (Figure~\ref{fig:relativity-init}b). On Qwen3-30B-A3B-Base, it hurts performance, lowering LiveCodeBench v5 from 70.61 to 63.98 and LiveCodeBench Pro from 40.70 to 35.37. On 801-30B-A3B-Base, it is roughly neutral, shifting v5 from 86.29 to 87.01 and Pro from 66.77 to 64.48. On DeepSeek-V4-Flash-Base, it yields substantial gains, raising v5 from 82.03 to 88.58 and Pro from 60.75 to 73.86. A validation experiment on a single base model may reach opposite conclusions depending on which checkpoint it chose.

In the first experiment, what a learner absorbs from fixed data depends on its starting point. In the second, whether a modification to the data constitutes an improvement depends on the same factor. Neither effect can be inferred from the data alone, and neither would be discovered by validating the data once on a single base model.

\paragraph{Data concentration}
\label{sec:relativity-concentration}
Data value also depends on how data is scheduled. The total number of tokens
drawn from a target source does not specify how those tokens are distributed
over training. Using a dataset designed to improve factual recall on
SimpleQA~\citep{wei2024simpleqa}, we compare two concentrations of the
same target data, keeping the starting checkpoint and total target
exposure fixed.

\textit{Setup.} Both runs start from the same intermediate Phase~2 checkpoint of \modelname{} (step 73.5K), loading only model weights and reinitializing the optimizer state and learning-rate schedule. Both use a 1M sequence length, a global batch size of 64 (64M tokens per step), and Muon with a $5\times10^{-4}$ peak learning rate, 10\% warmup, and cosine decay to $0.1\times$ peak. The manipulated variable is the mixture ratio of target data: the \emph{high-concentration} run uses a target data ratio of
$\sim$0.8\% over 20B training tokens (300 steps), whereas the
\emph{low-concentration} run uses $\sim$0.08\% over 200B training
tokens (3,000 steps). Both runs consume exactly the same 164M tokens
of target data (one full epoch), despite differing in total training
tokens and steps. We evaluate SimpleQA via both an LLM judge for semantic correctness and exact match.

\begin{table}[H]
  \centering
\caption{SimpleQA accuracy after continual pre-training from the same
intermediate Phase~2 checkpoint of \modelname{} (step 73.5K).
Both runs use the same 164M tokens of target data but differ in
mixture ratio and total training budget.}
  \label{tab:relativity-concentration}
  \small
  \begin{tabular}{lccccc}
    \toprule
    Setting & Training tokens & Target data ratio & Steps & LLM judge & Exact match \\
    \midrule
    High concentration & 20B  & $\sim$0.8\%  & 300   & \textbf{74.6} & \textbf{54.0} \\
    Low concentration  & 200B & $\sim$0.08\% & 3,000 & 71.7 & 49.4 \\
    \bottomrule
  \end{tabular}
\end{table}

\textit{Same exposure, different value.} The high-concentration run outperforms the low-concentration run on both metrics (Table~\ref{tab:relativity-concentration}): 74.6\% vs.\ 71.7\% under the LLM judge (+2.9 points) and 54.0\% vs.\ 49.4\% on exact match (+4.6 points). The same target-token exposure yields different outcomes when concentrated in a shorter run or spread across a longer one---a distinction that target-token count alone cannot capture.

\paragraph{Optimizer configuration and model scale}
\label{sec:relativity-scale}
The training configuration matters as well. We test how the data
cost of an optimizer choice changes with model scale.

We study the effect of Muon's parameter assignment~\citep{liu2025muon} at two model scales, using \pilotforty{} and \pilottwosixsix{} trained from scratch for 400B tokens at 64K context. At each scale, we compare a matched pair of runs that shares the same data, batch size, initialization, architecture family, and constant learning rate ($5\times10^{-4}$), differing only in optimizer configuration:
\emph{FFN only} applies Muon to feed-forward and expert matrices,
whereas \emph{selected modules} additionally applies it to selected attention
matrices. All remaining parameters use AdamW; the exact assignment is given
in Section~\ref{sec:recipe-muon}.
Checkpoints are evaluated every 100B tokens using the pre-training monitoring suite in Appendix~\ref{app:pretraining-benchmarks}.

\begin{figure}[!htbp]
  \centering
  \includegraphics[width=\linewidth]{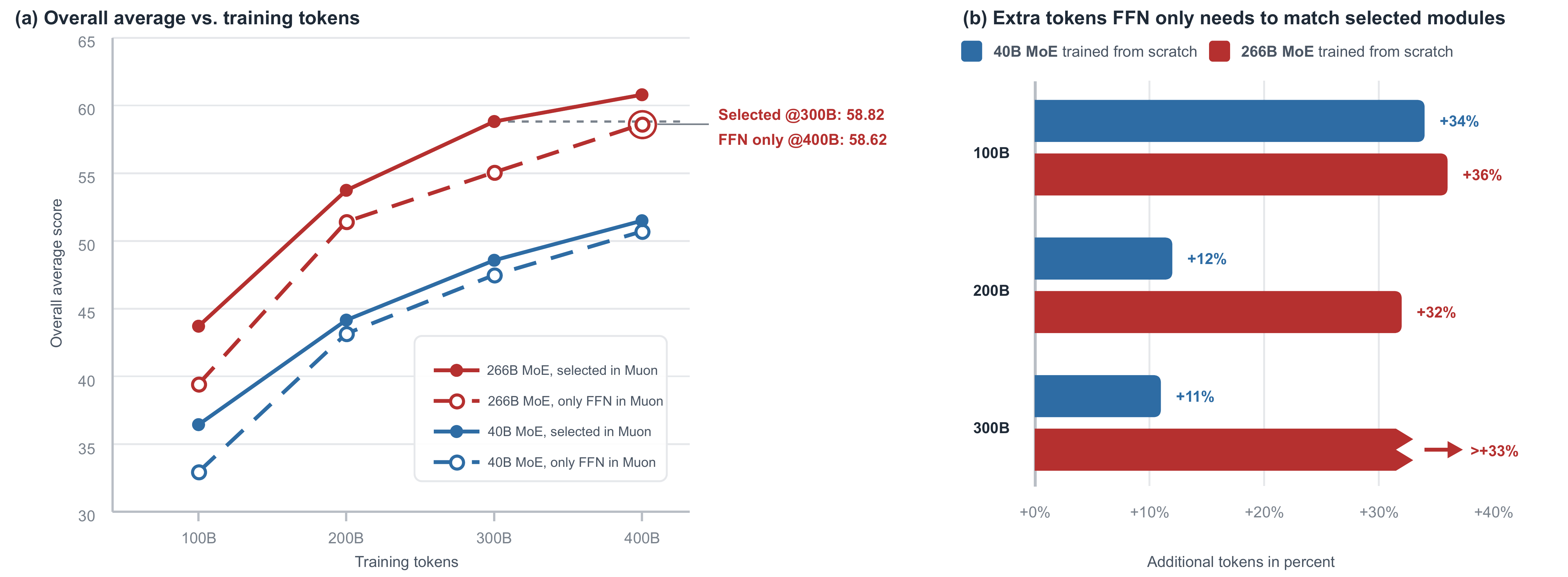}
  \caption{Restricting Muon to FFN layers costs more data at larger scale. \pilotforty{} and \pilottwosixsix{} are trained from scratch on identical data, with Muon applied either to FFN layers only (dashed) or to selected modules including attention (solid). (a)~Overall average over the pre-training monitoring suite. The gray dashed line shows that the \pilottwosixsix{} FFN-only run at 400B tokens (58.62) remains below the selected-modules run at 300B tokens (58.82). (b)~Additional tokens, as a percentage of the budget, that the FFN-only run requires to match the selected-modules score, interpolated between checkpoints. The arrow at 300B denotes a lower bound.}
  \label{fig:relativity-scale}
\end{figure}

\textit{Diverging data efficiency across scale.} At both scales, \emph{selected modules} outperform \emph{FFN only} at every checkpoint, but the gap evolves differently with scale (Figure~\ref{fig:relativity-scale}a). On \pilotforty{}, the advantage narrows from 3.48 points at 100B tokens to roughly one point from 200B onward (0.78 at 400B). On \pilottwosixsix{}, it stays between 2.17 and 4.27 points throughout, ending $2.8\times$ larger than on \pilotforty{} at 400B tokens. Because raw score gains become harder to earn later in training, Figure~\ref{fig:relativity-scale}b converts these gaps into token equivalents: the fraction of additional tokens \emph{FFN only} requires to match \emph{selected modules} at each budget (interpolated between 100B checkpoints). While the two scales look similar at 100B tokens (34\% vs.\ 36\%), from 200B onward \pilotforty{} needs roughly 10\% more tokens whereas \pilottwosixsix{} needs 30\% or more. At 300B tokens on \pilottwosixsix{}, this figure is a direct lower bound requiring no interpolation: even at 400B tokens, FFN only reaches 58.62, remaining below the 58.82 achieved by selected modules at 300B.

\textit{Implications for recipe transfer.} 
The data-efficiency benefit of extending Muon to attention depends on model scale. On \pilotforty{}, extending Muon to attention yields roughly one point (about 10\% in data efficiency) after 200B tokens---consistent with \emph{No Second Run}~\citep{nsr2026}, which reports a 0.39-point gain at the 30B scale (604B tokens). On \pilottwosixsix{}, however, restricting Muon to FFN layers costs 30\% or more in additional data from 200B tokens onward. Thus, while the \emph{ranking} of optimizer configurations transfers across scale, the \emph{data cost} of choosing the worse one does not: effective data value is coupled with both optimizer configuration and model size.

Across learners, schedules, and training configurations, these
experiments point to one conclusion: data value is not an intrinsic property
of a dataset in isolation, but depends on the learner and the training
configuration. An improvement observed on one model or proxy does not necessarily carry over to another setting. This motivates verifying data decisions under conditions that reflect the target training run, rather than relying on a single proxy result.

\subsubsection[Noise Costs More as Training Progresses]{Noise Costs More as Training Progresses}
\label{sec:noise}

\begin{figure}[t]
  \centering
   \includegraphics[width=0.5\linewidth]{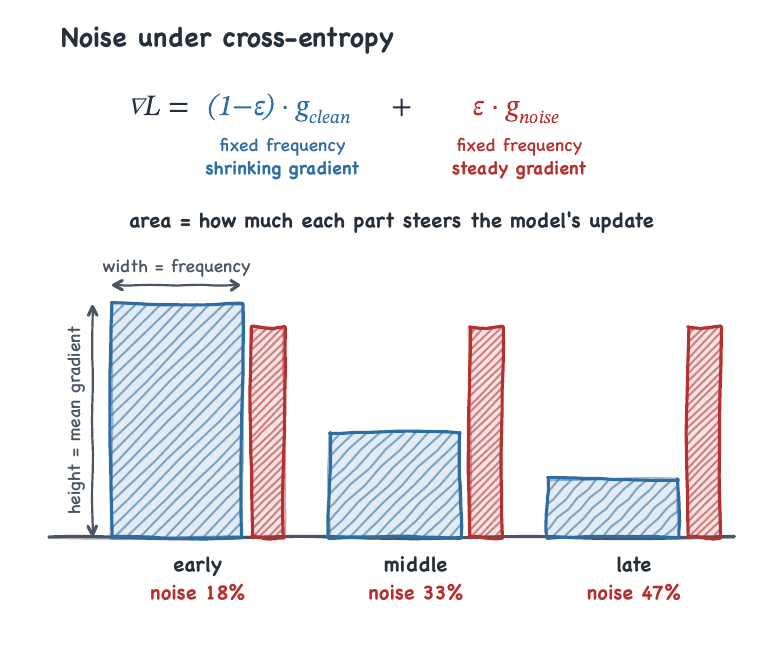}
  \caption{Noise under cross-entropy. Bar width is token frequency, height the mean per-token magnitude of $g_{\mathrm{clean}}$ or $g_{\mathrm{noise}}$, and area the share of the update. As clean data are learned, the clean gradient shrinks while the noise gradient does not, so noise steers a growing share.}
  \label{fig:noise-gradient}
\end{figure}

Data quality poses a complementary challenge: noise can become more costly as training progresses.
Suppose a fraction $\varepsilon$ of training tokens consists of pipeline noise (such as corrupted or malformed text), while the remaining $1-\varepsilon$ is clean signal. The cross-entropy objective and its resulting parameter gradient decompose directly into clean and noisy terms:
\begin{equation*}
\mathcal{L} = (1-\varepsilon)\,\mathcal{L}_{\mathrm{clean}} + \varepsilon\,\mathcal{L}_{\mathrm{noise}}, \qquad
g = (1-\varepsilon)\,g_{\mathrm{clean}} + \varepsilon\,g_{\mathrm{noise}},
\end{equation*}
where $\mathcal{L}_{\mathrm{clean}}$ and $\mathcal{L}_{\mathrm{noise}}$ denote the average losses on clean and noisy tokens, and $g_{\mathrm{clean}}$ and $g_{\mathrm{noise}}$ denote their corresponding gradients. Under cross-entropy, the model cannot simply ignore noisy tokens, because assigning them near-zero probability incurs an unbounded negative log-likelihood penalty. Early in training, gradients associated with learning clean patterns can outweigh the contribution of a small noise fraction. 
As these patterns are learned, the clean learning signal will weaken, while noisy tokens may continue to introduce variability into minibatch gradients.
If these effects persist, noise can increasingly interfere with optimization even when its fraction $\varepsilon$ remains small (Figure~\ref{fig:noise-gradient}). When corpora are repeated across epochs, the model may also memorize individual noisy samples~\citep{arpit2017closer}, compounding this degradation. Together, these dynamics suggest that noise reduction can become increasingly important as the learning signal from clean data weakens, making data cleaning a useful complement to adding more training tokens.

Changing the loss function introduces its own trade-offs. Noise-robust losses such as mean absolute error or generalized cross-entropy~\citep{ghosh2017robust,zhang2018generalized} suppress noise by down-weighting targets the model finds improbable, yet an unlearned long-tail fact appears equally improbable to the objective---reducing sensitivity to noisy targets can also weaken the learning signal for unfamiliar long-tail facts. Because language models rely heavily on the long tail, this motivates retaining cross-entropy while progressively reducing $\varepsilon$. This trade-off is consistent with both the shift toward cleaner mixtures in mid-training and annealing~\citep{hu2024minicpm,dubey2024llama3} and token filtering by excess loss against a reference model~\citep{mindermann2022prioritized,lin2024rho1}.

Together, these findings motivate bringing human supervision into data production. The value of a data choice depends on the learner and training configuration, while noise can become more costly as training progresses. Section~\ref{sec:metaloop} describes how researchers encode these considerations as explicit goals and verification criteria, and how meta-loops extend them across the full corpus.


\subsection[Scaling Human Supervision with Meta-Loops]{Scaling Human Supervision with Meta-Loops}
\label{sec:metaloop}

\begin{figure}[t]
  \centering
  \includegraphics[width=\linewidth]{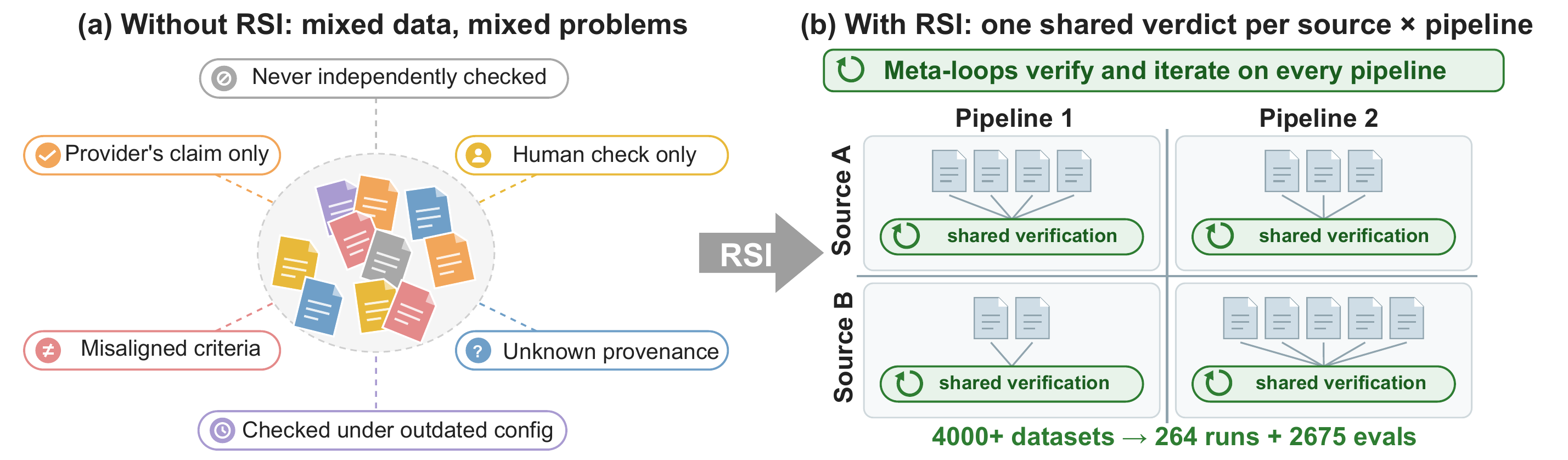}
  \caption{Verifying a corpus by pipeline rather than by dataset. (a)~Assembled dataset by dataset, a corpus accumulates checks that differ in standard, date, and coverage, so the first gap is knowing which parts have been reliably checked at all. (b)~Meta-loops verify each source $\times$ pipeline unit once under a single standard, and every dataset the unit produces inherits its verdict.}
  \label{fig:rsi-verification}
\end{figure}

The challenge is to apply expert-defined goals and verification
criteria consistently across thousands of datasets as their sources and
processing pipelines evolve. Human experts excel at crafting novel high-value data, but sustaining dataset-by-dataset verification over months of evolving sources and pipelines exceeds what expert attention can support. In practice, the immediate barrier is often not detecting bad samples, but knowing which slices of the corpus have been reliably checked at all. A pre-training pool assembled from over 4,000 datasets accumulates patchwork provenance: some slices rely solely on a provider's claim or an ad hoc human spot check, others were validated under outdated configurations or misaligned criteria, and still others have unknown provenance or no independent check (Figure~\ref{fig:rsi-verification}a).

We address this bottleneck with meta-loops, which improve and verify
the pipelines that produce \modelname{}'s training data. Researchers define the goals and verification
criteria for each pipeline family; agents use the resulting feedback to
diagnose failures and revise the pipelines. Supervision enters data
production through reference answers, execution feedback, and
expert-defined quality criteria. Reducing pipeline noise also becomes
increasingly important as clean-data loss falls (Section~\ref{sec:noise}).
Bringing supervision into the pipeline allows improvements to benefit both
the current dataset and data subsequently produced by the pipeline~\citep{nsr2026}.

\begin{figure}[t]
  \centering
  \includegraphics[width=\linewidth]{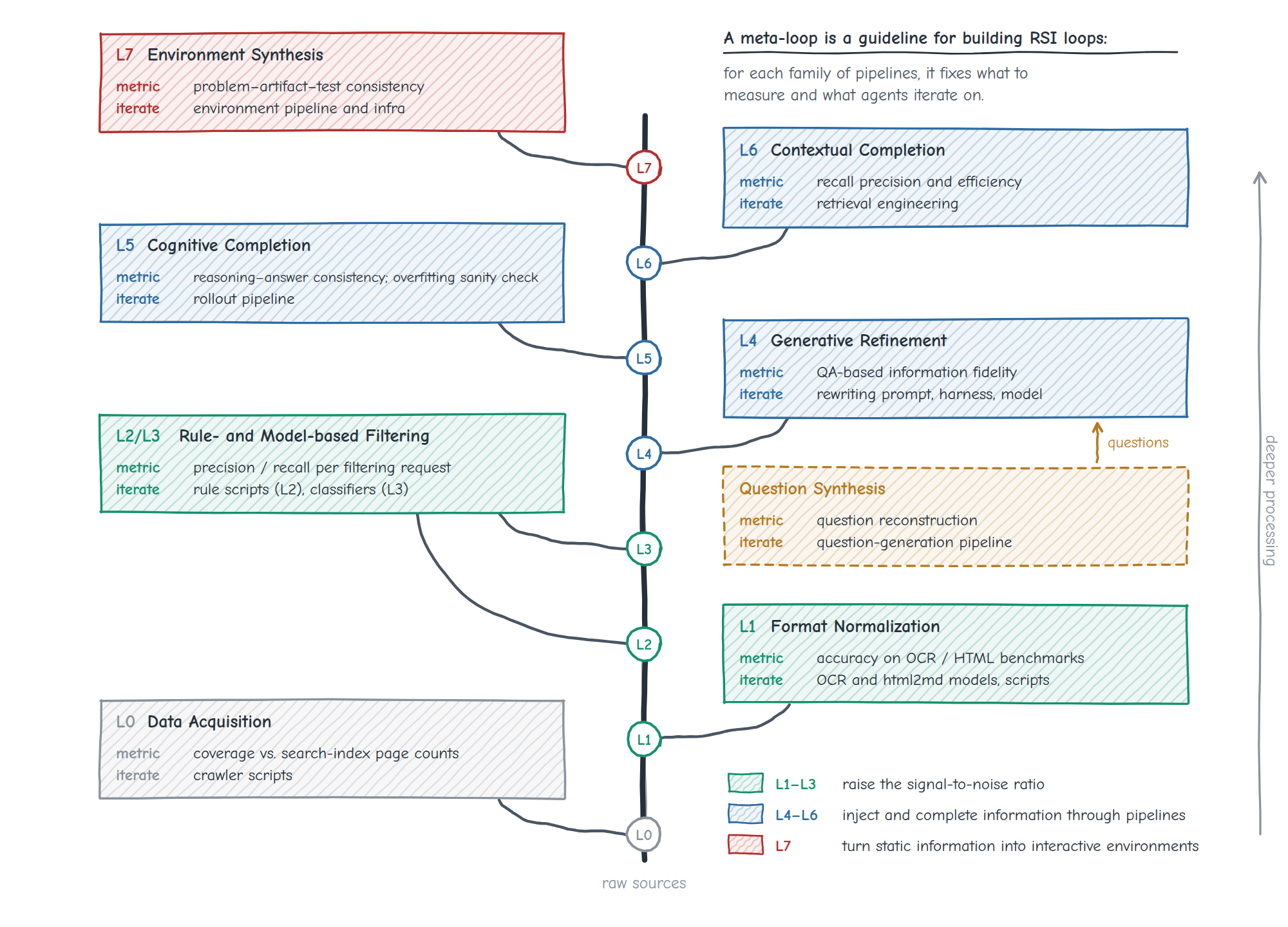}
  \caption{Meta-loops by processing level. Each level of data processing, from L0 (bottom) to L7 (top), has a meta-loop defined by the metric its pipelines are checked against and the object on which agents iteratively make improvements. L2 and L3 share a single meta-loop. The question-synthesis pipeline is verified by a meta-loop of its own and supplies the questions behind the QA-based metric of L4. Colors group levels by what they do to the data.}
  \label{fig:metaloop-levels}
\end{figure}

\subsubsection[Embedding Expert Supervision into Pipelines]{Embedding Expert Supervision into Pipelines}
\label{sec:metaloop-principle}




\begin{figure}[t]
  \centering
  \begin{subfigure}[b]{0.49\linewidth}
    \centering
    \includegraphics[width=\linewidth]{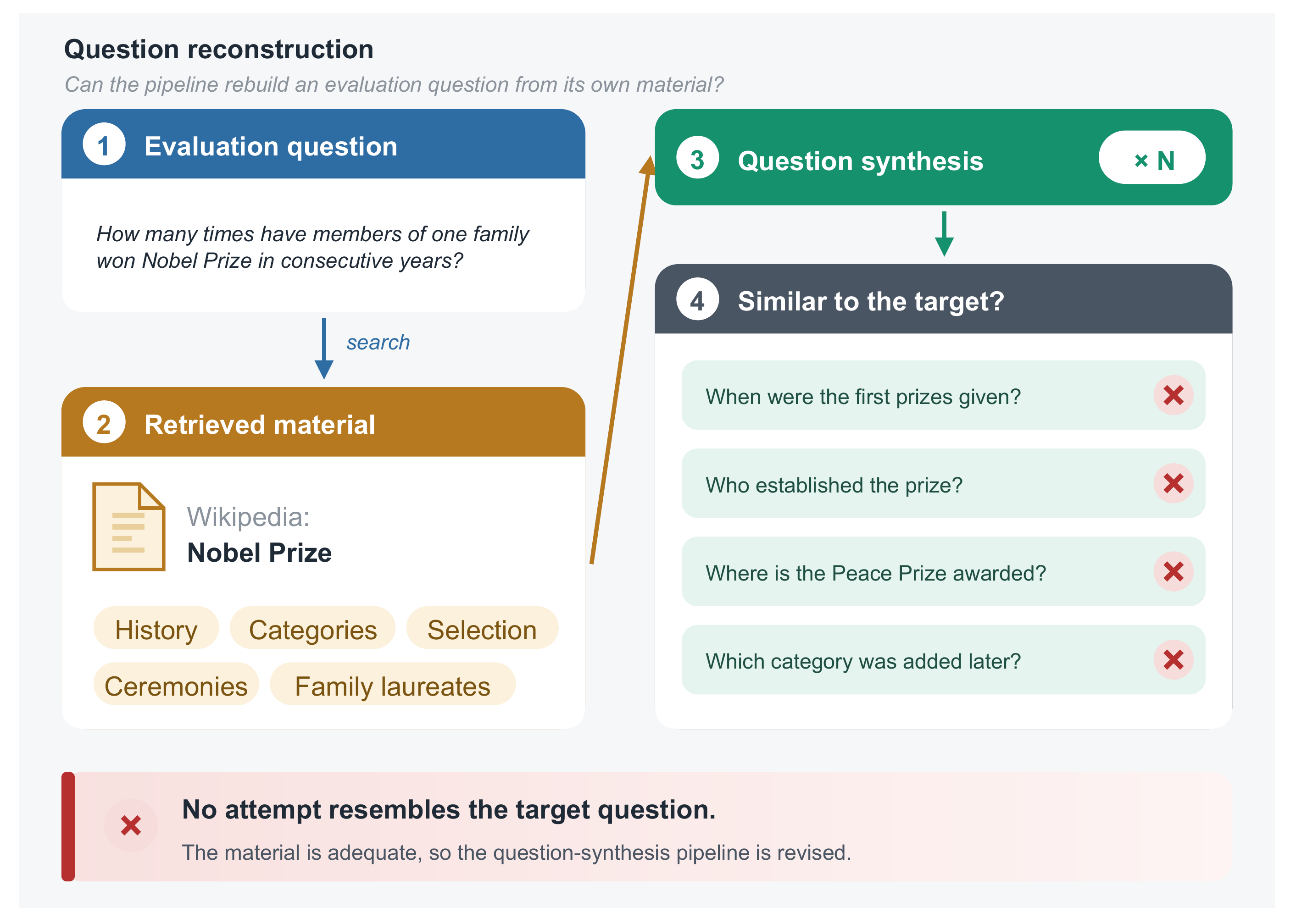}
    \caption{Question reconstruction.}
    \label{fig:metaloop-reconstruction}
  \end{subfigure}%
  \hfill
  \begin{subfigure}[b]{0.49\linewidth}
    \centering
    \includegraphics[width=\linewidth]{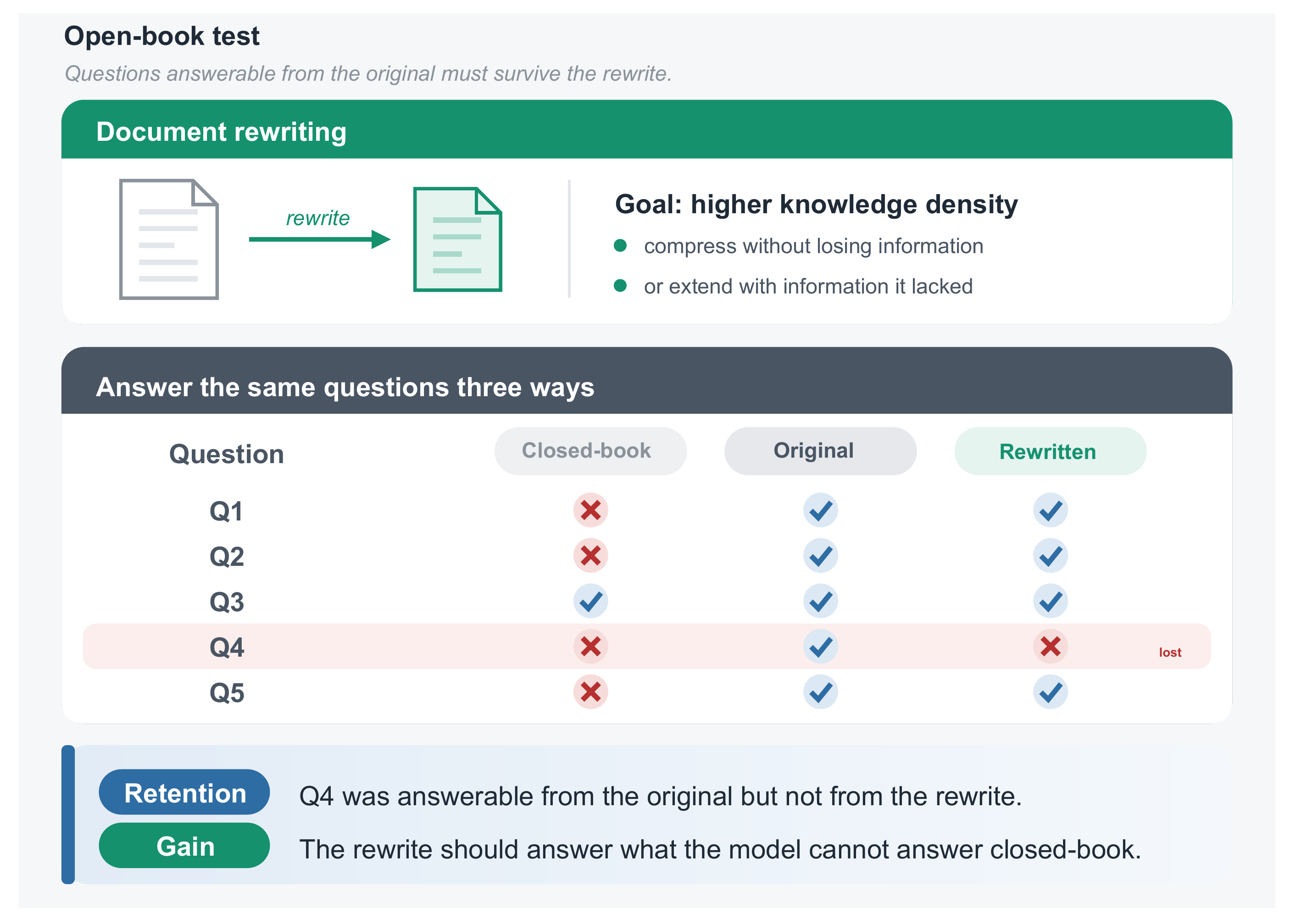}
    \caption{Open-book test.}
    \label{fig:metaloop-openbook}
  \end{subfigure}
  \caption{The two checks behind the QA-based metric of L4. (a)~Question reconstruction verifies the question-synthesis pipeline. Starting from an evaluation question, the check retrieves related material (here, the Wikipedia article on the Nobel Prize) and asks the pipeline for $N$ questions from it. All generated questions are lookup questions and none resembles the evaluation question, so the pipeline is revised. (b)~The open-book test verifies the rewriting pipeline. Questions produced by the verified question-synthesis pipeline are answered closed-book, with the original document, and with the rewritten document. A question answered with the original but not with the rewrite flags information lost in rewriting.}
  \label{fig:metaloop-static}
\end{figure}

For each pipeline, researchers define what the data should achieve and translate these goals into measurable verification criteria. Agents then construct and execute verification loops, using the resulting feedback to diagnose failures and improve the pipeline. Complex pipelines are decomposed into smaller loops, allowing individual components to be verified before they are integrated into larger pipelines. In this way, human supervision is progressively embedded in the data-production process.

We introduce \emph{meta-loops} as reusable guidelines for constructing verification loops across families of similar pipelines. A meta-loop specifies what to measure, what to revise, and in what order. Researchers define these guidelines once for each pipeline family, and agents use them to construct and execute verification loops for individual pipelines. This allows human supervision to scale across the entire corpus. Section~\ref{sec:metaloop-levels} presents the meta-loops for different data-processing levels.

\subsubsection[Processing Levels L0--L7]{Processing Levels L0--L7}
\label{sec:metaloop-levels}

We organize our pipelines according to the processing levels of Data Darwinism~\citep{qin2026datadarwinismi}, which range from L0 (raw data acquisition) to L9 (world synthesis). This report covers L0 through L7, from acquiring raw data to synthesizing executable environments. Since each level transforms data in a different way, verifying and improving its pipelines requires answering two questions: how to determine whether the data meets the intended quality requirements, and which part of the pipeline to improve when it does not. We refer to these two elements as the \emph{metric} and the \emph{object of iteration}, respectively. Figure~\ref{fig:metaloop-levels} summarizes the meta-loops across processing levels.


Designing a meta-loop often requires designing the metric itself. While some processing tasks can be evaluated using established metrics, others require new verification mechanisms tailored to what the pipeline is intended to achieve. Another consideration is the cost of verification. Although \emph{training-based verification} remains the ultimate test of data utility, we develop \emph{training-free} metrics wherever possible to reduce the cost of each iteration and enable RSI to operate at a much higher frequency.

\begin{figure}[t]
  \centering
  \includegraphics[width=\linewidth]{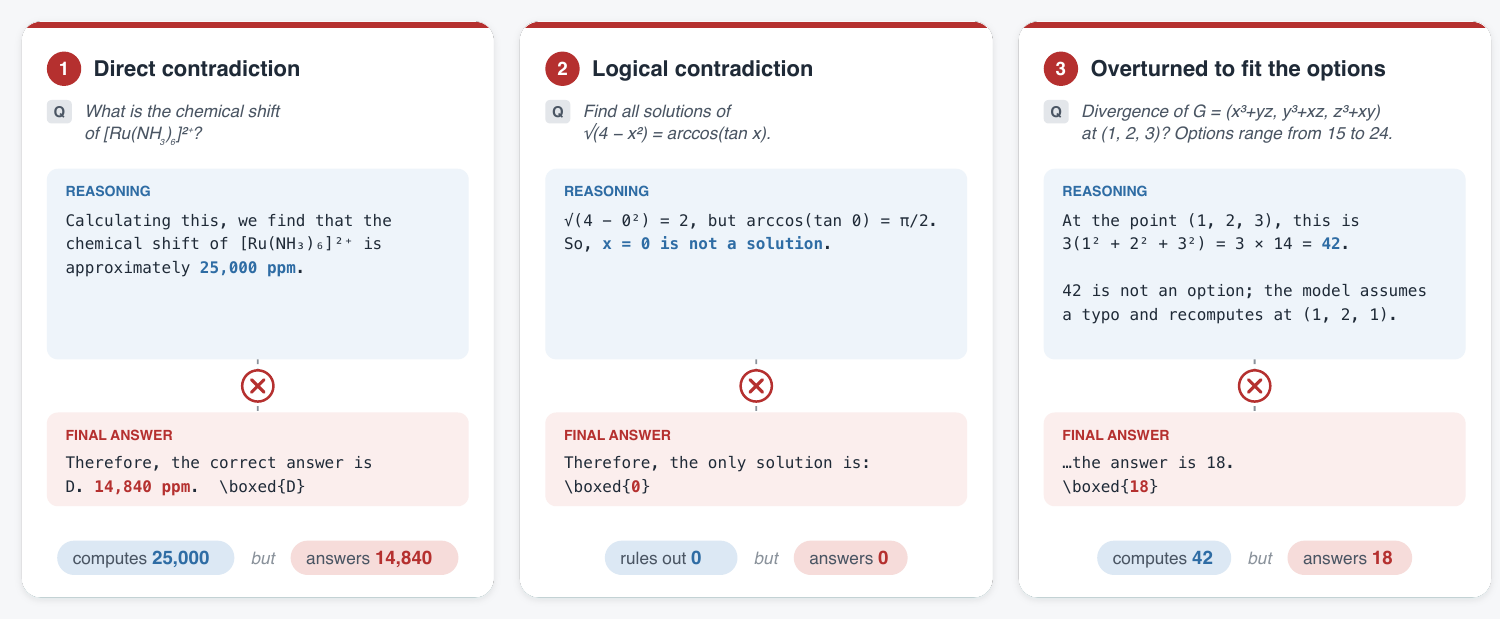}
  \caption{Three inconsistencies caught by the reasoning--answer consistency check in unprocessed data. In each case, the conclusion reached in the reasoning (blue) disagrees with the final answer (red).}
  \label{fig:metaloop-consistency}
\end{figure}


\paragraph{L0: Data Acquisition}\label{sec:metaloop-l0}
The goal of L0 is to acquire data as comprehensively as possible from the target sources. However, inspecting the acquired corpus alone cannot reveal which pages have been missed. We therefore measure \emph{coverage} by comparing the number of pages acquired from each site or domain with estimates from search-engine indexes and SEO tools. Since these estimates are approximate, we use site-level coverage primarily to identify where acquisition is insufficient. Based on this feedback, agents iterate on the \emph{crawler scripts}, particularly how links are discovered and traversed.


\paragraph{L1: Format Normalization}\label{sec:metaloop-l1}
L1 converts HTML, PDF, and images into text while preserving the original content and structure. Errors introduced during conversion are difficult to correct at subsequent processing levels. We therefore measure \emph{extraction completeness and accuracy}, checking whether the main content is fully retained, boilerplate is removed, and structural elements such as headings, tables, and formulas are preserved. We use public OCR and HTML-extraction benchmarks as well as test sets constructed from our own sources. Based on the evaluation results, agents iterate on the \emph{extraction models and their surrounding scripts}.

\paragraph{L2 and L3: Rule-Based and Model-Based Filtering}\label{sec:metaloop-l2l3}
L2 and L3 address the same filtering requirements using rules and lightweight models, respectively. These requirements typically come from domain experts, such as removing advertisements or selecting content based on educational value. Despite their different implementations, both levels share the same meta-loop: each filtering requirement is formulated as a classification task and evaluated using \emph{precision and recall} on a dedicated benchmark. We use public benchmarks where available and construct our own otherwise. Based on the evaluation results, agents iterate on the \emph{rule scripts} at L2 and the \emph{classifier models} at L3.

\paragraph{L4: Generative Refinement}\label{sec:metaloop-l4}
L4 uses language models to rewrite documents, removing noise, repairing structure, and reorganizing content to improve learnability. The challenge is to improve the presentation of knowledge without losing or distorting the knowledge itself. Our verification is based on a simple principle: if a question can be answered using the original document, it should remain answerable using the rewritten document. We refer to this metric as \emph{QA-based information fidelity}.

\textit{Open-book test.} We generate questions from the original document and answer each under three conditions: closed-book, with the original document, and with the rewritten document (Figure~\ref{fig:metaloop-static}b). Two conditions must hold. First, questions answered correctly with the original document should remain answerable with the rewrite, following the principle of QA-based factual consistency evaluation~\citep{wang2020qags,scialom2021answers,deutsch2021qa}. Second, enough questions must be answerable with the original document but not closed-book, ensuring that they probe knowledge contained in the document. Questions that become unanswerable after rewriting help agents identify specific information losses, such as an omitted table column or a truncated derivation. Agents use this feedback to improve the L4 rewriting pipeline by iterating on its \emph{prompt, harness, and model}.

\textit{Question reconstruction.} To improve the reliability of the open-book test, we introduce a nested verification loop for its question-synthesis pipeline. Good source material does not necessarily lead to good questions. For example, if the pipeline generates only simple lookup questions, the open-book test may fail to detect the loss of more complex relationships among facts. To assess whether the pipeline can generate the kinds of questions we want, we use existing evaluation questions as targets. For each target question, we provide the pipeline with material sufficient to answer it and ask the pipeline to independently generate $N$ questions from that material. If none of the generated questions resembles the target, despite access to the necessary information, this indicates a limitation of the pipeline's question-synthesis capability. We call this metric \emph{question reconstruction} and use its feedback to improve the \emph{question-synthesis pipeline} (Figure~\ref{fig:metaloop-static}a). The verified pipeline provides evaluation questions for the open-book test and generates QA data for supervised fine-tuning in the training-based verification described below.

\paragraph{L5: Cognitive Completion}\label{sec:metaloop-l5}
L5 makes implicit reasoning explicit by generating reasoning traces and answers for given questions. To improve the rollout pipeline, we first verify the consistency of its outputs and then test whether the generated rollouts provide effective training signals.

\textit{Reasoning--answer consistency.} Since learners absorb the form of reasoning alongside its content (Section~\ref{sec:relativity-init}), we check whether the conclusion of the reasoning trace agrees with the final answer and whether the answer appears before or after the reasoning as specified. Figure~\ref{fig:metaloop-consistency} illustrates three inconsistencies found in public data. Training on such inconsistent rollouts may teach the learner that the final answer need not follow from the reasoning.

\textit{Overfitting sanity check.} To verify the rollout pipeline itself, we directly use questions from the test set as inputs, train a model on the generated rollouts, and evaluate it on the same test set. If training on rollouts generated from the test questions themselves fails to improve performance, it indicates flaws in how the pipeline generates or selects rollouts. We use this feedback to refine the pipeline before applying it to synthesized questions at scale. We emphasize that this procedure is conducted solely to verify the effectiveness of the rollout pipeline itself. To prevent benchmark leakage (Section~\ref{sec:contamination}), neither the test questions nor any rollouts generated from them are included in the pre-training corpus.

Table~\ref{tab:metaloop-overfit} illustrates this process on JobBench~\citep{li2026jobbench}. The initial pipeline samples each question 16 times across seven agent harnesses and retains rollouts scoring above the median. Despite using the evaluation questions themselves, training on these rollouts reduces the score of Qwen3.8-27B from 40.78 to 37.93. Decomposing questions into sub-problems, sampling four times within a single harness, and retaining at most two full-score rollouts yields a gain of $3.08$ points over the starting model. Using a stronger generator further increases the gain to $6.14$ points. Based on the verification results, agents improve the rollout pipeline by iterating on its \emph{prompts, sampling strategy, selection rules, harnesses, and model}, while keeping the input questions fixed. Only rollout pipelines that pass this check are used to answer synthesized questions, both at L5 and in the training-based verification of other levels.

\begin{table}[t]
  \centering
  \caption{Overfitting sanity check of the L5 rollout pipeline on JobBench, from Qwen3.8-27B. Each row trains on rollouts for JobBench's own questions. The original pipeline degrades the model even on the test questions, so it should be revised before it is used to produce data.}
  \label{tab:metaloop-overfit}
  \small
  \begin{tabular}{p{0.55\linewidth}cc}
    \toprule
    Rollout pipeline & JobBench & $\Delta$ \\
    \midrule
    None (starting model) & 40.78 & -- \\
    Original questions; 16 samples, keep above median; 7 harnesses & 37.93 & $-2.85$ \\
    Sub-problems; 4 samples, keep $\le$2 full-score; 1 harness & 43.86 & $+3.08$ \\
    \quad + stronger generator & 46.92 & $+6.14$ \\
    \bottomrule
  \end{tabular}
\end{table}

\paragraph{L6: Contextual Completion}\label{sec:metaloop-l6}
L6 makes documents self-contained by retrieving and incorporating missing context, such as cited work, prerequisite definitions, and related documents~\citep{li2025datasetresearch}. The challenge is to provide sufficient context without introducing irrelevant content. For each document, the pipeline retrieves candidate materials and uses a language model to assess their relevance. We measure \emph{retrieval precision} as the proportion of retrieved candidates judged relevant, together with retrieval efficiency, since each retrieval pool can contain up to 10T tokens. Based on these metrics, agents improve the contextual completion pipeline by iterating on its \emph{retrieval strategies and data summaries}. This includes combining lexical retrieval (TF-IDF) with dense retrieval (embeddings) and constructing summaries of sources with dispersed information, such as code repositories, to improve retrieval before the more expensive LLM-based relevance assessment.

\paragraph{L7: Environment Synthesis}\label{sec:metaloop-l7}
L7 transforms static data into interactive environments where models can perform tasks and receive execution feedback. Each environment consists of a problem statement, an artifact such as a repository with its build and runtime dependencies, and tests that determine whether the task is solved. We measure the \emph{self-consistency} of these three components through pairwise verification: the statement must accurately describe the repository, the tests must pass on the reference implementation and fail without it, and the statement must specify all requirements checked by the tests without revealing their implementation. We also inspect collected trajectories for reward hacking, such as fetching the reference fix, installing an already-fixed package, or tampering with tests~\citep{nsr2026,fu2026davincienv}. Based on this feedback, agents improve the environment synthesis pipeline by iterating on its \emph{statement and test generation, environment construction, cleaning, and evaluation infrastructure}.

Although agents execute verification and iteration at L7, designing pipelines of this complexity still requires substantial human participation. In addition to the agentic bug-fix pipeline introduced in No Second Run~\citep{nsr2026,jiang2026davinciagency}, we develop a repository-rebuild pipeline that requires models to reconstruct entire repositories from natural-language requirements. The resulting trajectories constitute a major source of our 1M-token long-context training data. Section~\ref{sec:metaloop-repo} presents this pipeline as a detailed case study of RSI at L7.


\subsubsection[Training-Based Verification and Corpus Coverage]{Training-Based Verification and Corpus Coverage}\label{sec:metaloop-training}
While the level-specific checks above assess whether data meets its intended
processing objectives, supervised fine-tuning (SFT) and continual pre-training
(CPT) provide a training-based check of whether data produced by a pipeline
supports the intended capability goals. These tests are run on
data from a source--pipeline pair under a specified model and training
configuration (Section~\ref{sec:relativity-init}). Training-free metrics
provide faster, cheaper, and more diagnostic feedback, allowing agents to
resolve most pipeline defects before training-based verification and
substantially reducing its compute cost.

We conduct verification at the level of the \emph{source--pipeline pair}
rather than independently for each dataset (Figure~\ref{fig:rsi-verification}b).
Agents execute the check, trace failures back to the underlying pipeline, and
revise it iteratively. Since a single source--pipeline pair typically produces
multiple datasets, its verification verdict applies to all datasets produced by
that pair. When the source, pipeline, or verification criteria
change, we treat the resulting source--pipeline pair as a new verification
unit. This enables us to cover all 4,000+ datasets used for \modelname{} with
264 verification experiments and 2,675 evaluations. To our knowledge, this is
the first pre-training corpus in which every dataset is covered by a
verification verdict for its generating source--pipeline pair.

\subsection[Improving Data through Verified Pipelines]{Improving Data through Verified Pipelines}
\label{sec:pipelines-practice}

We now illustrate how expert-defined criteria and verification guide
data production in three pipeline studies. L4 web-text rewriting tests whether
refinement improves training utility (Section~\ref{sec:metaloop-supervision});
targeted QA synthesis uses SimpleQA to evaluate successive pipeline
improvements (Section~\ref{sec:metaloop-teacher}); and L7 repository rebuilding
turns consistency requirements into executable checks for producing agentic
and long-context data (Section~\ref{sec:metaloop-repo}).

\subsubsection[Web Data Refinement]{Web Data Refinement}
\label{sec:metaloop-supervision}

\begin{table}[t]
  \centering
  \caption{Continual pre-training of 801-30B-A3B from its 6.8T-token checkpoint with either the original Nemotron-CC or its rewritten version, at the same mixture proportion and token budget. 
  }
  \label{tab:metaloop-cc-rewrite}
  \small
  \begin{tabular}{lcccccc}
    \toprule
    & \multicolumn{3}{c}{Original Nemotron-CC} & \multicolumn{3}{c}{Rewritten Nemotron-CC} \\
    \cmidrule(lr){2-4} \cmidrule(lr){5-7}
    Tokens & MMLU-Pro & MMLU & SuperGPQA & MMLU-Pro & MMLU & SuperGPQA \\
    \midrule
    Start (6.8T) & 47.97 & 70.03 & 26.22 & 47.97 & 70.03 & 26.22 \\
    \midrule
    +100B & 48.75 & 70.90 & 25.02 & 48.81 & 72.13 & 25.06 \\
    +200B & 47.72 & 70.53 & 25.68 & 49.10 & 71.39 & 27.73 \\
    +300B & 47.15 & 70.45 & 25.87 & 50.27 & 72.11 & 27.50 \\
    \midrule
    Change & $-0.82$ & $+0.42$ & $-0.35$ & $+2.30$ & $+2.08$ & $+1.28$ \\
    \bottomrule
  \end{tabular}
\end{table}

We begin with the broadest case: general web text. Can improving how existing data is processed sustain capability gains when training on the original data begins to plateau?

To investigate this question, we apply the L4 rewriting pipeline (Section~\ref{sec:metaloop-l4}) to Nemotron-CC~\citep{su2024nemotroncc}, a web corpus derived from Common Crawl. The pipeline removes noise, repairs document structure, and improves the completeness and self-consistency of the content. The rewritten documents are on average $2.4\times$ as long as the originals. Starting from an 801-30B-A3B-base checkpoint trained on 6.8T tokens, we conduct two continual pre-training runs for another 300B tokens under the same training recipe. The only change to the data mixture is whether it contains the original or rewritten Nemotron-CC, with the mixture proportion and total token budget held fixed.

The two runs exhibit different performance trends across MMLU-Pro, MMLU, and SuperGPQA (Table~\ref{tab:metaloop-cc-rewrite}). Training on the original data yields changes of $-0.82$, $+0.42$, and $-0.35$ points, respectively, indicating little further improvement. In contrast, training on the rewritten data yields gains of $+2.30$, $+2.08$, and $+1.28$ points. By the end of training, the rewritten run outperforms the original run on all three benchmarks by $3.12$, $1.66$, and $1.63$ points, respectively, showing clear gains well above evaluation noise. Notably, these gains are achieved despite the rewritten run covering fewer unique source documents under the same token budget, highlighting the importance of how data is processed rather than simply how much source material is consumed.

These results suggest that the diminishing returns of pre-training are not solely determined by the availability of raw data. As discussed in Section~\ref{sec:noise}, improving data quality may become increasingly important as training progresses. By continuously improving data production pipelines through meta-loops, existing sources may continue to yield useful training signals even when their original forms offer diminishing returns. Although the 300B-token training window is insufficient to establish a change in scaling exponents, the results provide preliminary evidence that the apparent data wall can be shifted through improvements in data processing (Section~\ref{sec:discussion}).

\subsubsection[Targeted Data Improvement]{Targeted Data Improvement}
\label{sec:metaloop-teacher}

\begin{figure}[t]
  \centering
  \includegraphics[width=0.8\linewidth]{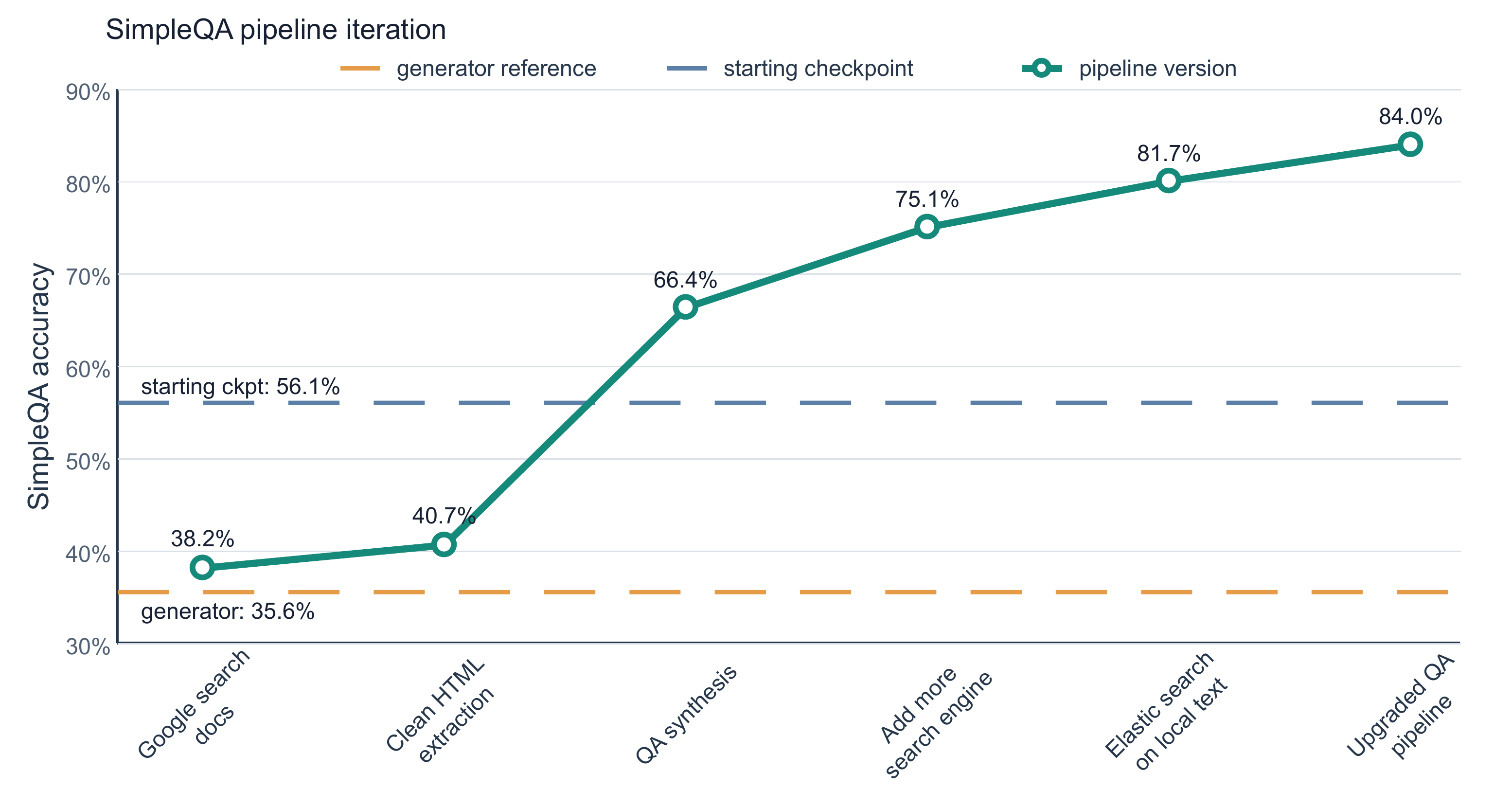}
  \caption{SimpleQA accuracy across six revisions of the data pipeline. Each point is a separate training run from the same Qwen3-235B-A22B checkpoint. The DeepSeek-V4-Flash generator enters only at QA synthesis. From that revision on, every run exceeds both the generator and the starting checkpoint, and the final run exceeds the generator by 48.4 points.}

  \label{fig:metaloop-simpleqa}
\end{figure}


Web refinement improves broad capabilities; we next ask how far
iterating on a pipeline can push a single targeted capability. The information
in processed training data comes from three sources:
the source material, the processing pipeline, and the generator model invoked
by the pipeline. Expert-designed criteria and iterative refinement shape what
the pipeline retrieves, preserves, and synthesizes. Using SimpleQA as a probe,
we examine how improvements to retrieval, extraction, and QA synthesis can
strengthen training data beyond the generator's closed-book performance.

We investigate this question on SimpleQA~\citep{wei2024simpleqa} through six successive versions of a data production pipeline (Figure~\ref{fig:metaloop-simpleqa}). Each version is evaluated through an independent training run from the same Qwen3-235B-A22B checkpoint ($56.1\%$), with the training setup and evaluation protocol held fixed. From Stage~3 onward, we use DeepSeek-V4-Flash as the QA generator. Although its closed-book SimpleQA score is only $35.6\%$, the pipeline provides it with external source documents during QA synthesis. Both source documents and synthesized questions undergo 8-gram decontamination against the SimpleQA evaluation set. And we also use an LLM as a judge to identify and remove synthesized questions that are semantically equivalent to SimpleQA evaluation questions.

The six stages illustrate how different improvements to the pipeline contribute to the learner's performance: Initially, we train on text extracted from HTML pages retrieved through Google Search using simple rule-based methods (Stage~1), achieving $38.2\%$. Improving the HTML-extraction pipeline raises the score to $40.7\%$ (Stage~2), still below the starting checkpoint of $56.1\%$. At Stage~3, we introduce QA synthesis using DeepSeek-V4-Flash while keeping the source corpus unchanged. The score rises sharply to $66.4\%$, illustrating how transforming the same source material into a different training format can substantially improve its utility. With QA synthesis in place, we turn to improving retrieval. Switching to a search engine that retrieves more relevant documents raises the score to $75.1\%$ (Stage~4), and expanding retrieval coverage through a locally deployed Elasticsearch index over the pre-training corpus further improves it to $81.7\%$ (Stage~5). Finally, refining the QA synthesis pipeline over the expanded corpus brings the score to $84.0\%$ (Stage~6).

Through successive pipeline improvements, the learner reaches $84.0\%$ on SimpleQA, gaining $27.9$ percentage points over its starting checkpoint and exceeding the generator's closed-book performance by $48.4$ points. These gains demonstrate that improving data production does not necessarily require a stronger generator. They illustrate how source material and pipeline refinement contribute to training utility alongside the generator. Meta-loops provide a way to guide this refinement with expert-defined criteria and verification feedback. The evidence here is specific to SimpleQA, and potential trade-offs on other capabilities remain unmeasured.

\subsubsection[Agentic Data from Repository Rebuilding]{Agentic Data from Repository Rebuilding}
\label{sec:metaloop-repo}

\begin{figure}[t]
  \centering
  \includegraphics[width=\linewidth]{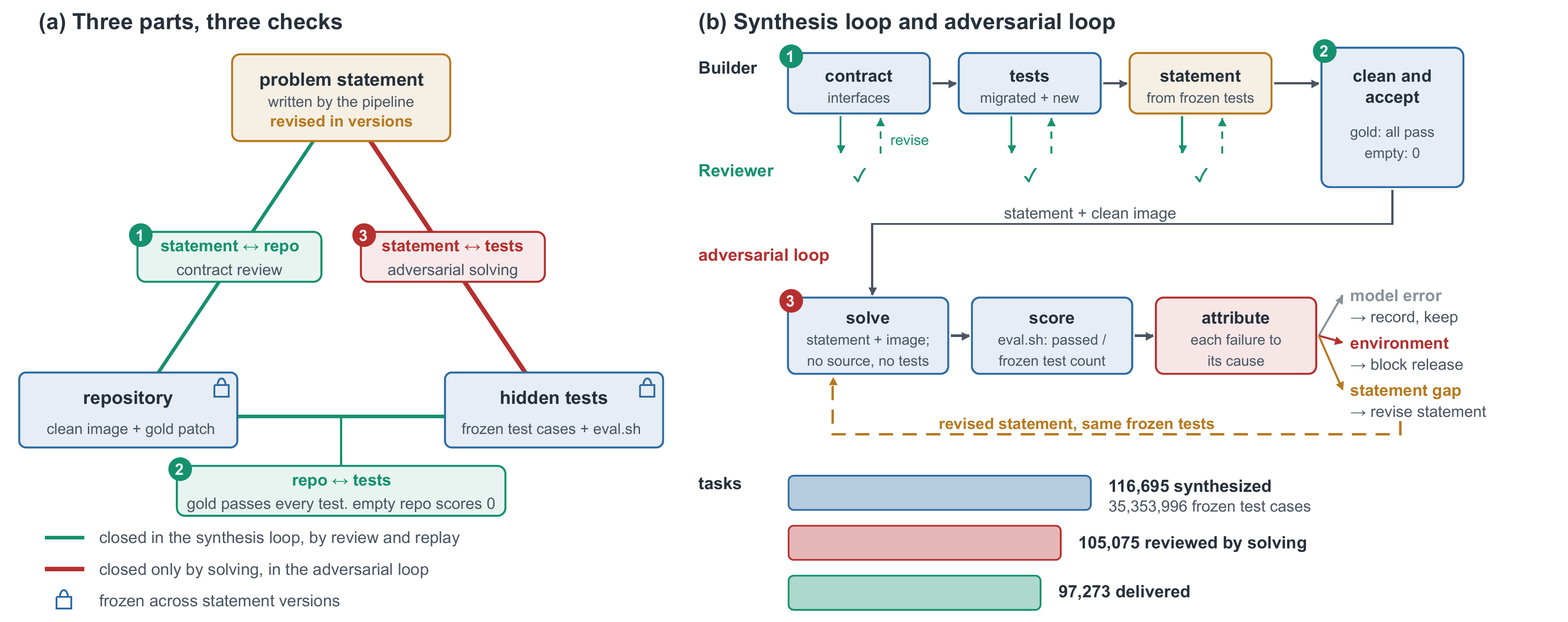}
\caption{The L7 repository-rebuild pipeline. (a)~Because the pipeline writes the problem statement itself, all three pairwise relations among statement, repository, and hidden tests must be checked. Review and replay close checks~1 and~2 but not check~3: the Builder and Reviewer both see the tests, so requirements enforced only by tests still read as specified. (b)~Check~3 is therefore closed by a solver that sees only the statement and the clean image. Failures attributed to statement gaps revise the statement against the same frozen tests.}
  \label{fig:metaloop-repo}
\end{figure}

Finally, at data process level 7, we construct
pipelines to synthesize environments. To produce agentic trajectories for 1M-token long-context training, we construct repository-rebuild tasks in which a model must reconstruct an entire repository from natural-language requirements inside a source-stripped container, with its implementation evaluated against hidden tests. Unlike the bug-fix pipeline in No Second Run~\citep{nsr2026,fu2026davinci}, where the issue description, repository, and tests are developer-authored, the repository-rebuild pipeline generates the problem statement itself. We must therefore explicitly verify the consistency among the problem statement, repository, and hidden tests (Figure~\ref{fig:metaloop-repo}a): whether the statement accurately describes the repository, whether the tests correctly evaluate its implementation, and whether the statement provides all the requirements needed to pass the tests. We address these three checks through two complementary verification loops.

\paragraph{Synthesis loop} A Builder constructs each task while a Reviewer verifies its intermediate outputs through multiple rounds of revision (Figure~\ref{fig:metaloop-repo}b). The process begins with extracting interface contracts from the original repository, followed by migrating and supplementing tests, and then generating a problem statement that covers the tested behaviors without exposing the test cases. Automated checks provide evidence for the Reviewer while accommodating different test frameworks and repository structures. The source code and test artifacts are subsequently removed from the execution environment. To verify the resulting environment, we require the reference implementation to pass all tests and the empty repository to score zero. Once verified, the clean image, reference implementation, and hidden tests are frozen, providing a fixed evaluation standard for subsequent revisions of the problem statement.

\paragraph{Adversarial loop} Review alone is insufficient to verify whether the problem statement contains all the information needed to solve the task. Since both the Builder and Reviewer have access to the tests, they may overlook requirements that are enforced by the tests but absent from the statement. We therefore introduce an additional verification loop in which a solver attempts the task using only the problem statement and the clean environment, without access to the original source code or hidden tests.

The resulting implementation is scored against the frozen test suite, with skipped, missing, and unexecuted tests counted as failures. An attribution model then traces each failed test to distinguish among three causes:

\begin{itemize}
    \item \textit{Model error:} the implementation violates an explicit requirement. The statement remains unchanged.
    \item \textit{Environment error:} the container or evaluator is defective. Delivery is blocked until the issue is resolved.
    \item \textit{Statement gap:} a required interface or behavior is missing, ambiguous, or contradictory. The statement is revised and the task is solved again under the same evaluation conditions.
\end{itemize}

By keeping the environment and tests fixed, we can assess improvements to the statement without changing the evaluation standard. Among the 105,075 tasks verified through adversarial solving, 93,273 (88.8\%) required statement revisions, revealing substantial gaps that were missed during synthesis-time review.

\paragraph{Pipeline improvement} Beyond correcting individual tasks, the verification loops also expose systematic problems in the environment synthesis pipeline. For example, failure attribution sometimes introduces implementation choices made by the solver into the problem statement as new requirements. To prevent this, we introduce a grounding rule that requires every added constraint or default value to be supported by the original repository or tests, with each revision traceable to its corresponding diagnostic evidence.

Verification also exposes defects in the execution infrastructure that can be mistaken for model failures. For example, early synthesized evaluators could sometimes mishandle test outputs and report files, leaving passing tests uncounted. To address this, we isolate test reports from candidate output and parse them only after full capture, which in one case restored a submission's recorded score from 0/171 to 152/171. Further improvements to resource allocation and execution infrastructure increased successful task construction from 189 to 209 on a set of 252 inputs, while reducing the cost per successful task from 3.25 to 2.77 slot-hours. These improvements are incorporated into the pipeline and benefit subsequent task production.

\paragraph{Scale and delivery} The pipeline synthesized 116,695 tasks containing 35,353,996 frozen test cases. After adversarial solving, filtering, snapshot deduplication, and final replay, we delivered 97,273 tasks, each with all tests passing on the reference implementation. Trajectories collected from these environments constitute a major source of our 1M-token long-context training data.


%% file: 4_training.tex
\section{Training}
\label{sec:recipe}

This section presents the full training recipe used to train
\modelname{} from scratch and progressively extend its context length to 1M tokens. 
Because the model uses
learned-indexer sparse attention, we use controlled experiments to study how
the indexer and main model should be trained together and which choices keep
their interaction stable. We also report practical adaptation settings.

\subsection{Training Recipe}
\label{sec:recipe-stages}

\paragraph{Common setup}
All stages use BF16 mixed-precision training, with FP32 gradient
reductions and router computations. The global batch contains
$2^{26}=67,108,864$ tokens per optimizer step.
Attention between documents within a pack is masked in all stages.

We refer to all parameters outside the indexer as the main model. Optimizer
assignment follows Section~\ref{sec:recipe-muon}: Muon~\citep{jordan2024muon}
is applied to the feed-forward, expert, and selected attention projections,
while AdamW~\citep{loshchilov2019adamw} updates the remaining parameters. AdamW uses $(\beta_1,\beta_2)=(0.9,0.95)$, and both
optimizers use weight decay 0.1 except on normalization parameters and biases.
The main model and indexer use learning rates of $5\times10^{-4}$ and $10^{-5}$, respectively, under a warmup--stable--decay (WSD) schedule. We measure and clip their gradients separately, each at a threshold of 1.0.

\paragraph{Multi-stage schedule}
Training uses progressively longer contexts: 64K in Phase~1, 256K in
Phase~2, and 1M in Phase~3. The rounded budgets for the three stages are
7.5T, 4.9T, and 3.0T tokens, respectively, for 15.4T pre-training tokens in
total. A 400B-token annealing stage at 1M context brings the
overall total to 15.8T tokens.

\begin{figure}[!htbp]
\centering
\newsavebox{\stagebox}
\sbox{\stagebox}{%
\small
\setlength{\tabcolsep}{1.5pt}
\renewcommand{\arraystretch}{1.15}
\begin{tabular}{@{}lcccc@{}}
\toprule
 & \multicolumn{3}{c}{Pre-training (15.4T)} & \multirow{2}{*}{Annealing} \\
\cmidrule(lr){2-4}
Setup & Phase~1 & Phase~2 & Phase~3 & \\
\midrule
Tokens added & 7.5T & 4.9T & 3.0T & 400B \\
Main-model LR & $5\times10^{-4}$ & $5\times10^{-4}$ & $5\times10^{-4}$ & \begin{tabular}[c]{@{}c@{}}$5\times10^{-4}$\\$\to5\times10^{-5}$\end{tabular} \\
LR schedule & Constant & Constant & Constant & Cosine \\
Warmup steps & 1,500 & 1,000 & 1,000 & 500 \\
LB loss coef. & $10^{-4}$ & $10^{-4}$ & $10^{-4}$ & 0 \\
Router $z$-loss & $10^{-3}$ & $10^{-3}$ & $10^{-3}$ & 0 \\
Context length & 64K & 256K & 1M & 1M \\
\bottomrule
\end{tabular}}
\newsavebox{\scaledstagebox}
\sbox{\scaledstagebox}{\resizebox{0.48\linewidth}{!}{\usebox{\stagebox}}}
\begin{subfigure}[t]{0.48\linewidth}
\vspace{0pt}\centering
\usebox{\scaledstagebox}
\subcaption{Stage configuration}
\label{tab:n266-stages}
\end{subfigure}\hfill
\begin{subfigure}[t]{0.51\linewidth}
\vspace{0pt}\centering
\includegraphics[width=\linewidth,height=\dimexpr\ht\scaledstagebox+\dp\scaledstagebox\relax]{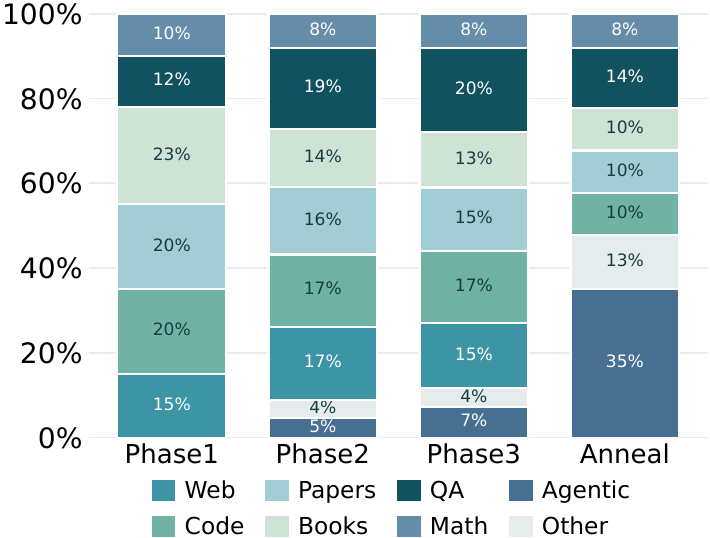}
\subcaption{Data mixture}
\label{fig:n266-stage-mixture}
\end{subfigure}
\caption{Training-stage configuration and data mixture. (a) Stage-varying
training configuration.
(b) Data mixture.}
\label{fig:training-recipe}
\end{figure}

Each stage begins with learning-rate warmup. Phases~1--3 keep the learning rates at their peak values; annealing uses
cosine decay to reduce the main-model rate from $5\times10^{-4}$ to
$5\times10^{-5}$. The indexer follows the same schedule at one fiftieth
of the main-model rate, decaying from $10^{-5}$ to $10^{-6}$ during annealing.
Following \citet{qiu2025globalbatch} and \citet{nsr2026}, we compute the
load-balancing loss over the global batch. We use router $z$-loss~\citep{zoph2022stmoe}.
Their coefficients are $10^{-4}$ and $10^{-3}$ in Phases~1--3, respectively; both auxiliary losses are set to zero during annealing. Figure~\ref{fig:training-recipe} summarizes these stage settings, the warmup lengths and the data mixture.

As context length increases across Phases~1--3, we reduce the global batch from 1,024
to 256 to 64 sequences, keeping the token budget per step fixed.
Annealing retains the Phase~3 context length and batch size.
Alongside these adjustments, we use the length-aware packing strategy
described in \citet{nsr2026} to balance attention computation across
data-parallel replicas.
With inter-document attention masked, each pack's cost is estimated by the
sum of squared document-segment lengths. The dataloader sorts existing packs
within a bounded window, groups packs of similar cost into global
training batches, and balances their assignment across replicas; batch order is shuffled deterministically within each window. Phase~1 uses the standard sampler, and this reordering is enabled from Phase~2 onward.

The data mixture in Figure~\ref{fig:training-recipe}(b) shifts from books,
papers, and code toward QA and agentic data as training progresses. Phase~1 is
dominated by books, papers, and code, which together account for about 63\%
of the mixture, and contains no agentic data. In Phase~2, QA rises to about
19\% and web data accounts for about 17\%; agentic and capability-targeted
data are introduced at this point. In Phase~3, QA remains near 20\%, while
the agentic share increases to about 7\% and the shares of books and papers
decrease. During annealing, agentic data becomes the largest category at
about 35\%, while QA is about 14\% and books, papers, and code are each about
10\%.

\begin{figure}[!htbp]
\centering
\includegraphics[width=\linewidth]{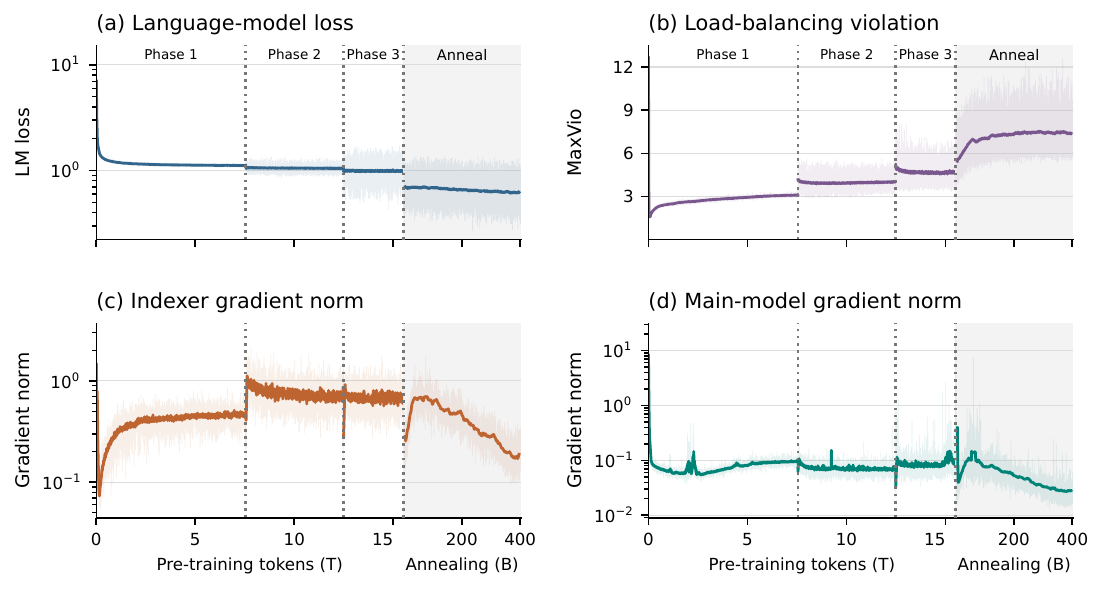}
\caption{Training dynamics of \modelname{}. The four panels show
language-model loss, load-balancing violation (MaxVio), indexer gradient norm,
and main-model gradient norm. Solid curves show smoothed
trajectories, while faint curves show sampled raw values. The left side of each
panel covers Phases~1--3 against cumulative pre-training tokens (T), and the
shaded right side covers annealing against additional tokens (B). Dotted vertical lines mark
phase boundaries; the $y$-axis is linear for MaxVio and logarithmic for the
other metrics.
}
\label{fig:n266-training-behavior}
\end{figure}

\paragraph{Observed training behavior}
Figure~\ref{fig:n266-training-behavior} shows the loss, gradient norms, and
routing balance throughout training. Loss values are not directly comparable
across stages because the data mixture and context length change. The LM loss
reaches about 1.12, 1.05, and 0.99 by the ends of Phases~1--3,
respectively, and falls from about 0.70 to 0.62 within annealing. The indexer
loss falls rapidly early in training, remains stable within each pre-training
stage, and decreases later in annealing; its full trajectory is provided in
Appendix~\ref{app:indexer-loss}. After the initial transients, the main-model
gradient norm stays around 0.07--0.10 during
pre-training. Both main-model and indexer norms decline later in annealing, without sustained growth or
divergence.

After the initial transient, mean MaxVio across MoE layers remains around
3--5 during Phases~1--3. During annealing, it rises to about 7 after the
load-balancing and router $z$-losses are disabled and then stabilizes.
The deepest layers have higher MaxVio than the other layers; the layer-wise
trajectories are provided in Appendix~\ref{app:layerwise-maxvio}.

The raw traces in Figure~\ref{fig:n266-training-behavior} become visibly
more variable in the later stages.
Length-aware packing, enabled from Phase~2 onward, groups packs with
similar attention costs into the same batch. This may increase differences
in document-length composition between steps and, in turn, fluctuations
in the monitored metrics.

\subsection{Training Configuration Studies}
\label{sec:recipe-studies}
\label{sec:recipe-indexer}

A practical challenge in training learned-indexer sparse attention is
coordinating the indexer and the main model. Although the indexer has its
own objective, its token selection and shared gradient clipping can affect
main-model training. Existing work explores different training
schedules~\citep{deepseek2026v4,deepseek2026v41flash}.
On the optimization side, VeOmni reports that enabling the detached indexer
objective changes gradient norms and LM loss under shared gradient clipping
during SFT~\citep{veomni2026indexer}, while Megatron Core supports separate
indexer clipping~\citep{nvidia2026indexerclipping}.
We therefore compare stage design, optimizer assignment, indexer learning
rates, and gradient clipping in controlled pilot experiments to guide the
training configuration of \modelname{}.

\subsubsection{Training Stage Design}
\label{sec:recipe-stage-schedule}

DeepSeek-V4 first trains with dense attention, introduces a short indexer
warm-up stage, and then continues training with sparse
attention~\citep{deepseek2026v4}. In contrast, DeepSeek-V4.1-Flash starts
sparse pre-training directly at 64K~\citep{deepseek2026v41flash}.

\begin{figure}[H]
  \centering
  \includegraphics[width=\linewidth]{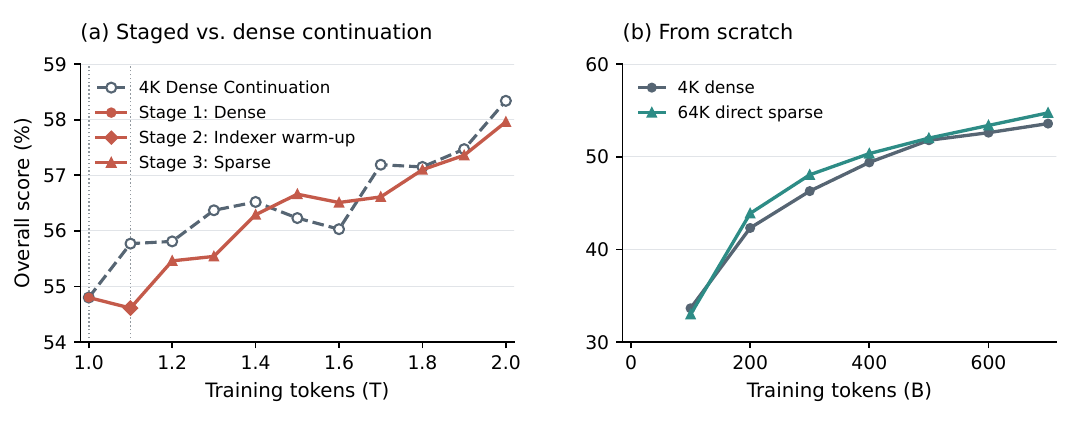}
  \caption{
  Training-stage comparisons on \pilotforty{}. Each plotted score is
  the unweighted average of the 22 benchmark scores in the pre-training
  monitoring suite (Appendix~\ref{app:pretraining-benchmarks}). (a) A staged transition compared
  with continued 4K dense training. Both runs start from the same 1T checkpoint
  and are evaluated through 2T. The staged run uses 100B tokens at 64K for
  indexer warm-up while retaining dense attention, then switches to sparse
  attention; dotted vertical lines mark these two transitions. (b) From-scratch
  comparison of 4K dense attention and direct 64K sparse attention through
  700B tokens.
  }
  \label{fig:n40-stage-ablation}
\end{figure}

We examine these training schedules on \pilotforty{}.
In the staged run, training first uses 4K dense attention for
1T tokens, with the indexer objective disabled. The model then continues at
64K for 100B tokens of indexer warm-up, enabling the indexer objective while
keeping attention dense and continuing to update the main model.
Finally, the learned selection is enabled for sparse attention.
The reference continues the same dense line without this transition.
Figure~\ref{fig:n40-stage-ablation}(a)
shows both trajectories from their shared 1T checkpoint through 2T tokens.
Across the matched checkpoints from 1.2T to 2T, the staged path has slightly
lower downstream performance than the dense continuation.

As a second comparison, we train from scratch at 4K with dense attention and
at 64K with sparse attention, keeping the other training variables matched.
The right panel follows both runs through 700B tokens. Taken together, these
two comparisons show that the staged transition is slightly worse than the
dense continuation, whereas direct 64K sparse training remains slightly better
than the 4K dense run after the first 100B tokens and stays above it at all
later recorded checkpoints. For the final recipe, we choose direct 64K sparse
training for \modelname{}.

\subsubsection{Optimizer Assignment}
\label{sec:recipe-muon}

For \modelname{}, we adopt a \emph{selected-module} assignment. Muon updates the feed-forward and expert
weights together with the query down- and up-projections
(\texttt{wq\_a}, \texttt{wq\_b}), the shared compressed key--value projection
(\texttt{wkv}), the value projection in the attention compressor
(\texttt{compressor.wkv}), and the grouped output projection (\texttt{wo\_a}).
The remaining parameters use AdamW, including the final output projection
(\texttt{wo\_b}), the compressor's remaining parameters, the indexer,
embeddings, the output head, the router, and one-dimensional parameters,
including normalization parameters and biases.

For the query up-projection (\texttt{wq\_b}), we apply Muon independently to
each attention head, orthogonalizing and scaling each head's update separately.
For the grouped output projection (\texttt{wo\_a}), Muon operates independently
on each output group.
All Muon updates use five Newton--Schulz iterations and Nesterov
momentum of 0.95.

\subsubsection{Indexer Learning Rate}
\label{sec:recipe-indexer-lr}

\begin{figure}[H]
  \centering
  \includegraphics[width=\linewidth]{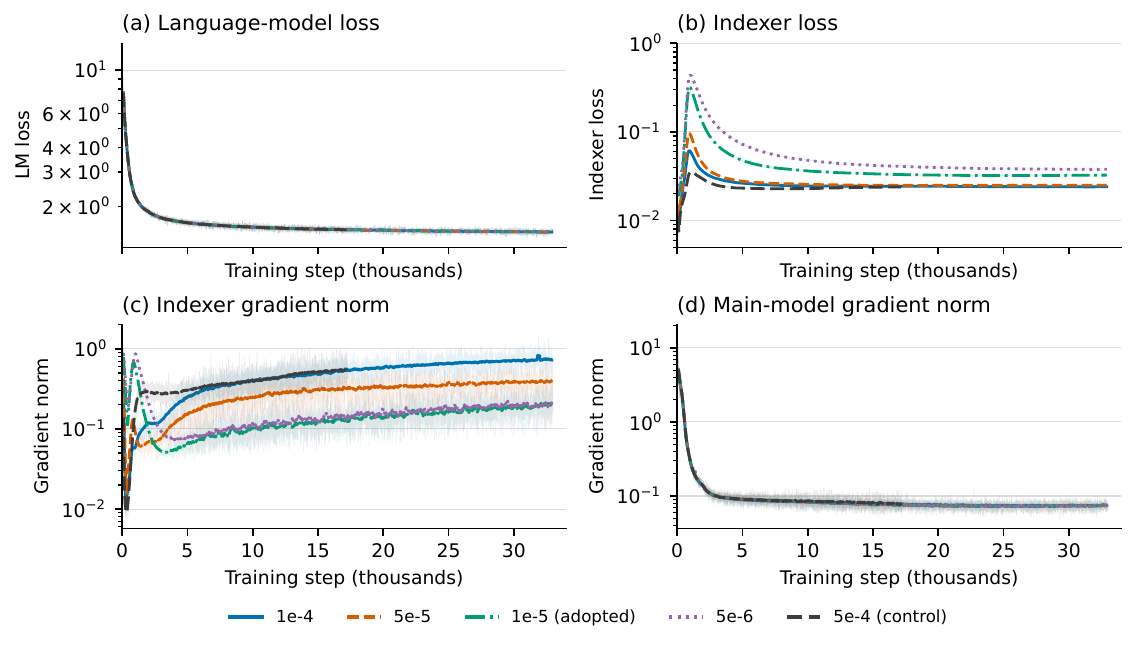}
  \caption{Indexer learning-rate sweep on \pilotforty{}, with the main model LR fixed at
  $5\times10^{-4}$ throughout. The four panels show language-model loss,
  indexer loss, indexer gradient norm, and main-model gradient norm excluding the
  indexer. Solid curves show smoothed
trajectories, while faint curves show sampled raw values.}
  \label{fig:indexer-gradnorm}
\end{figure}

The indexer receives no gradient from the LM loss through hard top-$K$
selection. It is trained with a KL objective against the main model's attention
distribution. We detach both the indexer input and the target attention
distribution when computing this KL loss. Thus, the KL term updates the indexer
parameters without backpropagating into the main model through either the
indexer input or the target distribution.
In dense-to-sparse conversion such as DeepSeek-V3.2~\citep{liu2025deepseek},
adding a new indexer to a pre-trained main model naturally motivates separate
learning rates. We instead study how to set the indexer learning rate relative
to the main model's when both are trained jointly from scratch, with sparse
attention active from the first step.

We run an indexer learning-rate sweep on \pilotforty{} trained from scratch at 64K
context, keeping the main-model learning rate at $5\times10^{-4}$ and the indexer
loss coefficient at 1.0. Figure~\ref{fig:indexer-gradnorm} shows the main-model
gradient norm, indexer gradient norm, LM loss, and indexer loss.
Across the sweep, lowering the indexer learning rate makes the upward trend in
the indexer gradient norm progressively slower; the runs with $10^{-5}$ and
$5\times10^{-6}$ show similar indexer gradient norms. Across the tested learning
rates, the main-model gradient norms and LM-loss curves are nearly
indistinguishable, which means the main effect of changing the
indexer learning rate is on the indexer gradient norm and indexer loss.

Table~\ref{tab:indexer-lr} compares training metrics and downstream evaluation
at the same 1.1T-token checkpoint. Lower rates reduce the indexer's gradient norm
at the cost of higher indexer loss, with little change in LM loss. Downstream
results provide a further basis for choosing $10^{-5}$: it achieves the best
commonsense and code scores and the highest overall score among the four
rates, with a substantially lower indexer gradient norm than the runs with
higher indexer learning rates. Reducing the rate further to $5\times10^{-6}$ brings little additional
reduction in gradient norm and lowers the overall score. We therefore adopt
an indexer learning rate of $10^{-5}$, one fiftieth of the main-model learning
rate, showing that a substantially lower indexer learning rate can be effective
even when both components are trained jointly from scratch.

\begin{table}[t]
  \centering
  \caption{Indexer learning-rate sweep on \pilotforty{} at 1.1T tokens, with main-model LR $5\times10^{-4}$. Training metrics are 201-step
  window means; downstream scores are evaluated at the corresponding
  checkpoint using the 22-benchmark monitoring suite in
  Appendix~\ref{app:pretraining-benchmarks}, grouped into commonsense,
  reasoning, code, math, and science. Overall is the unweighted mean of
  the 22 benchmark scores.
  Main-model norms exclude the indexer. Bold scores mark the best
  result in each evaluation column.
  }
  \label{tab:indexer-lr}
  \footnotesize
  \setlength{\tabcolsep}{2.2pt}
  \renewcommand{\arraystretch}{1.2}
  \begin{tabular}{@{}lcccccccccc@{}}
    \toprule
    & \multicolumn{4}{c}{Training Metrics}
    & \multicolumn{6}{c}{Downstream Evaluation ($\uparrow$)} \\
    \cmidrule(lr){2-5} \cmidrule(l){6-11}
    Indexer LR & \shortstack{LM\\loss} & \shortstack{Indexer\\loss}
    & \shortstack{Indexer\\grad. norm} & \shortstack{Main-model\\grad. norm}
    & \shortstack{Common-\\sense} & Reasoning & Code & Math & Science & Overall \\
    \midrule
    $1\times10^{-4}$ & 1.4758 & 0.0240 & 0.742 & 0.0741
    & 68.13 & 51.75 & 56.82 & 64.84 & 42.46 & 57.16 \\
    $5\times10^{-5}$ & 1.4763 & 0.0251 & 0.403 & 0.0752
    & 68.35 & 51.55 & 58.40 & \textbf{68.18} & 40.44 & 57.32 \\
    $1\times10^{-5}$ & 1.4765 & 0.0326 & 0.219 & 0.0738
    & \textbf{69.07} & 51.55 & \textbf{63.56} & 67.66 & 40.87 & \textbf{58.29} \\
    $5\times10^{-6}$ & 1.4714 & 0.0378 & 0.202 & 0.0730
    & 67.30 & \textbf{52.56} & 58.62 & 67.01 & \textbf{43.59} & 57.76 \\
    \bottomrule
  \end{tabular}
\end{table}

\subsubsection{Separate Indexer Gradient Clipping}
\label{sec:recipe-indexer-clipping}

The clipping comparison uses \pilotforty{} context-transition runs that
extend a common 4K checkpoint to 64K context.
During training, we found that the indexer's gradient norm was much larger
than the main model's.
A shared clipping rule therefore scales down the main model's
gradients even when its own norm is below the threshold. The whole-model
norm is also dominated by the indexer, making it a poor indicator of the
main model's behavior. Detaching the indexer's inputs and targets does not remove
this coupling through gradient clipping.

We therefore measure and clip the main-model and indexer gradients separately,
using a threshold of 1.0 for each. At the recorded comparison points (steps
50 and 676), the LM losses are 1.5221 and 1.4887 with shared clipping,
1.5002 and 1.4870 with clipping disabled, and 1.5003 and 1.4871 with
per-component clipping. Separate clipping therefore closely matches the
no-clipping baseline, whereas shared clipping gives higher loss. We adopt separate clipping to preserve the main model's
updates while retaining gradient clipping for both components.

In the final configuration for \modelname{}, we use separate gradient clipping and an indexer learning rate of
$10^{-5}$. We monitor the main-model and indexer norms separately.
The training curves for \modelname{} in
Figure~\ref{fig:n266-training-behavior} show stable behavior after the initial
transients, without sustained gradient growth or divergence.

\subsection{Recommended Adaptation Settings}
\label{sec:recipe-adaptation}

To support further adaptation of \modelname{}, we provide practical starting
configurations for continued pre-training (CPT) and supervised fine-tuning
(SFT). Both initialize from the base checkpoint with fresh optimizer state
and use BF16 mixed precision.

\paragraph{Continued pre-training}
For large-budget CPT, we recommend adapting the annealing recipe in
Section~\ref{sec:recipe-stages}: 64 packed 1M-token sequences per update
(about 64M input tokens), with the Muon/AdamW assignment in
Section~\ref{sec:recipe-muon}.
Use a main-model peak learning rate of $5\times10^{-5}$, matching the final
annealing rate, and an indexer peak learning rate of $10^{-5}$. Warm up over
10\% of updates and apply cosine decay to 10\% of both peak rates. Retain
weight decay 0.1 and separate gradient clipping at 1.0 for each component.
Keep the indexer loss coefficient at 1.0 and both load-balancing and router
$z$-loss coefficients at zero. Use inter-document attention masking and
length-aware packing as in Section~\ref{sec:recipe-stages}.

\paragraph{Supervised fine-tuning}
Our reference SFT recipe runs with AdamW
($\beta_1=0.9$, $\beta_2=0.95$), a peak learning rate of $5\times10^{-5}$,
10\% warmup, and cosine decay to $5\times10^{-6}$. Use 32 packed 256K-token
sequences per update (about 8.4M input tokens), weight decay 0.1, and global
gradient clipping at 0.1. Freeze the MoE router gates and disable the
load-balancing, router $z$, and indexer losses. The indexer remains fixed
but continues to select tokens for sparse attention.
Format conversations with the native DeepSeek-V4 template in
thinking mode at maximum reasoning effort, and compute the language-model
loss only on assistant responses, including their reasoning tokens.

%% file: 5_evaluation.tex
\section{Evaluation}
\label{sec:eval}

\newcommand{\inputevaltable}[1]{%
  \begingroup
  \let\originalevaltable\table
  \renewcommand{\table}[1][]{\originalevaltable[!htbp]}%
  \input{#1}%
  \endgroup
}

To distinguish intrinsic pre-training capabilities from post-training potential, we structure our base model evaluation around three settings: \emph{Prompted Evaluation}, \emph{Tiny-SFT Evaluation}, and \emph{Log-Perplexity Evaluation}. The \emph{Prompted Evaluation} (Section~\ref{sec:eval-base}) directly prompts our pre-trained checkpoint and publicly released base models, under few-shot or zero-shot protocols. The \emph{Tiny-SFT Evaluation} (Section~\ref{sec:eval-sft}) applies an identical lightweight Tiny-SFT recipe to both our model and each baseline, ensuring a controlled comparison of alignment potential; it covers general and agentic evaluation, plus with mathematical capabilities, where we compare our Tiny-SFTed model against other fully post-trained released models instead. The \emph{Log-Perplexity Evaluation} (Section~\ref{sec:eval-language-modeling}) measures the base checkpoint's log perplexity on held-out domain text, reported in bits per byte (BPB) for tokenizer-agnostic comparison.

Comparing base models on public benchmarks has become unreliable in a specific way: some released base models recite benchmark test items verbatim, at rates high enough to reorder a leaderboard. We therefore measure recitation first, using it to determine both which models to compare and on which benchmarks. Section~\ref{sec:contamination} and Appendix~\ref{app:contamination} detail these contamination measurements.

This section evaluates the resulting model. Intermediate-checkpoint
capability progression is reported in Appendix~\ref{app:capability-progression},
and the monitoring suites are distinguished from the final evaluation protocols
in Appendix~\ref{app:eval-protocols}.

\subsection{Prompted Evaluation}
\label{sec:eval-base}

\subsubsection{Evaluation Settings}
\label{sec:eval-settings}

\paragraph{Models}
For the prompted evaluation, we benchmark \modelname{} against three open-weight base models with comparable active parameter counts: DeepSeek-V4-Flash-Base~\citep{deepseek2026v4} (284B-A13B; April 2026), MiMo-V2.5-Base~\citep{mimov25} (310B-A15B; April 2026), and Hy4-Flash-Base~\citep{hy4flash} (220B-A12B; November 2026).

\paragraph{Benchmarks}
Our prompted evaluation covers 17 diverse benchmarks, with per-benchmark prompting and scoring protocols detailed in Appendix~\ref{app:eval-protocols-base}. The suite includes TriviaQA~\citep{joshi2017triviaqa}, ARC-Easy and ARC-Challenge~\citep{clark2018arc}, OpenBookQA~\citep{mihaylov2018openbookqa}, PIQA~\citep{bisk2019piqa}, MMLU~\citep{hendrycks2021mmlu}, its de-noised variant MMLU-Redux~\citep{gema2025mmluredux}, the 10-option MMLU-Pro~\citep{wang2024mmlupro}, BBH~\citep{suzgun2023bbh}, and AGIEval-EN~\citep{zhong2024agieval}. It further incorporates HumanEval+~\citep{chen2021humaneval,evalplus} and MBPP+~\citep{austin2021mbpp,evalplus} for code generation, GSM-8K~\citep{cobbe2021gsm8k} and MATH-500~\citep{hendrycks2021math,lightman2024verify} for mathematics, GPQA-Diamond~\citep{rein2024gpqa} and SuperGPQA~\citep{du2025supergpqa} for graduate-level science, as well as CMMLU~\citep{li2024cmmlu} for Chinese knowledge.

\paragraph{Benchmark Selection}
To prevent test-set recitation from distorting cross-model comparisons~\citep{qin2026benchleaking}, we filter our evaluation suite using the recitation probe described in Section~\ref{sec:contamination}. Specifically, we exclude any benchmark on which two or more evaluated models recite over 5\% of the test items verbatim; the excluded benchmarks and their corresponding recitation rates are detailed in Appendix~\ref{app:contamination}. Table~\ref{tab:eval-base} reports results across the remaining 17 low-contamination benchmarks.

\subsubsection{Results}

\input{tables/eval_base}
\paragraph{Prompted Evaluation Results}

As shown in Table~\ref{tab:eval-base}, \modelname{} achieves the highest 17-benchmark average at 80.63, matching the newly released Hy4-Flash-Base at 80.47 and ahead of DeepSeek-V4-Flash-Base at 80.05 and MiMo-V2.5-Base at 79.17. Rather than relying on isolated domain spikes, \modelname{} exhibits a balanced capability profile: it ranks first on MMLU-Pro, HumanEval+, and MBPP+, and second on seven further benchmarks. Even where competing models claim domain-specific niches---with Hy4-Flash-Base leading in commonsense reasoning and CMMLU, and DeepSeek-V4-Flash-Base excelling on MMLU, MMLU-Redux, BBH, and AGIEval-EN---\modelname{} remains consistently close behind, trailing the top performer by under a point on TriviaQA, ARC-Easy, ARC-Challenge, MATH-500, and SuperGPQA.

\paragraph{Protocol Sensitivity}
\label{sec:eval-protocol-sensitivity}

Relying on a single prompting protocol to evaluate base models is inherently limiting, as no single setup captures the full capability of a pre-trained checkpoint. One perspective holds that base models lack reliable instruction-following abilities and therefore require few-shot exemplars to specify the output format rather than teach the task itself. Conversely, modern base checkpoints typically undergo extensive mid-training and already follow instructions reasonably well; evaluating them zero-shot allows the model to naturally generate its own chain-of-thought while maintaining protocol parity with post-trained evaluations. Because both perspectives have merit, we evaluate all four models across 15 representative benchmarks under both few-shot and zero-shot protocols in Table~\ref{tab:protocol-sensitivity}.

\input{tables/protocol_sensitivity}

Switching protocols does not merely shift absolute scores---it substantially reorders the models, changing the top-ranked checkpoint on 14 of the 15 benchmarks (with only MBPP+ retaining the same winner). Moreover, the performance gap is bidirectional: few-shot prompting yields higher scores on format-sensitive knowledge tasks such as TriviaQA, whereas zero-shot evaluation improves performance for several models on reasoning-heavy benchmarks such as MMLU-Pro, GSM8K, and MATH-500, demonstrating that neither protocol is uniformly stricter. At the same time, zero-shot evaluation triggers severe formatting failures on multiple-choice commonsense tasks: across ARC-Challenge, ARC-Easy, OpenBookQA, and PIQA, both DeepSeek-V4-Flash-Base and Hy4-Flash-Base drop to 0.05\%--1.69\%, far below the 25\%--50\% random-guessing baseline. Such scores reflect whether a model emits a parseable answer (e.g., failing to follow the required output format or getting stuck in repetitive reasoning loops that lead to truncation) rather than whether it possesses the underlying knowledge.

Accordingly, for each benchmark in Table~\ref{tab:eval-base}, we adopt the protocol that most closely tracks post-SFT downstream performance in our empirical validation, while reporting both protocols here for transparency. These comparisons should also be read alongside the post-training results in Table~\ref{tab:eval-sft-general}: once models undergo lightweight alignment via Tiny-SFT, formatting artifacts largely vanish and benchmark rankings become far less sensitive to prompting choices.

\FloatBarrier
\subsection{Tiny-SFT Evaluation}
\label{sec:eval-sft}

To isolate post-training potential under strictly controlled conditions, we apply an identical \emph{Tiny-SFT} recipe to each base checkpoint for both the general and agentic evaluations. Specifically, every model is fine-tuned for one epoch on approximately 10B tokens using fixed data and hyperparameters, with no reinforcement learning. Rather than a full-scale post-training, Tiny-SFT consists of only a minimal SFT intended to endow the models with instruction-following ability, thereby unlocking evaluation on more demanding benchmarks inaccessible to raw base checkpoints. Holding the adaptation pipeline constant ensures that downstream performance differences strictly reflect the underlying base checkpoints rather than post-training engineering. 

\subsubsection{Evaluation Settings}
\label{sec:eval-sft-settings}

To the three baselines above we add
Nemotron-3-Ultra-550B~\citep{nvidia_nemotron_3_ultra_2026} (550B-A55B), which
activates roughly four times as many parameters per token and is therefore
outside the band the base comparison holds fixed. It is included as a
reference point in Tiny-SFT comparisons.

\paragraph{General Capabilities}
General capabilities are measured on AIME 2026 and HMMT February
2026~\citep{balunovic2025matharena,dekoninck2026matharena}, LiveCodeBench v5 and
v6~\citep{jain2025livecodebench}, GPQA-Diamond~\citep{rein2024gpqa},
MMLU~\citep{hendrycks2021mmlu}, MMLU-Pro~\citep{wang2024mmlupro},
IFBench~\citep{pyatkin2025ifbench}, IFEval~\citep{zhou2023ifeval},
GSM8K~\citep{cobbe2021gsm8k}, MATH-500~\citep{lightman2024verify,hendrycks2021math},
MBPP~\citep{austin2021mbpp}, SciCode-Verified~\citep{SciCode,hu2026scicodeverified},
SimpleQA-Verified~\citep{haas2025simpleqaverified}, AA-LCR
v1.1~\citep{artificialanalysis2025aalcr} and the public set of
AA-OmniScience v1.1~\citep{jackson2025aaomniscience}, CL-Bench~\citep{dou2026clbench}
and CL-Bench-Life~\citep{dou2026clbenchlife}.
Sampling and scoring protocols are detailed in
Appendix~\ref{app:eval-protocols-sft-general}.

\paragraph{Agentic Capabilities}
Interest in the agentic potential of base models is growing, and Tiny-SFT puts
the base models in a state where common agentic benchmarks can be run at all.
Agentic capabilities are measured on JobBench~\citep{li2026jobbench},
NL2Repo~\citep{ding2025nl2repo}, SWE-Bench Pro v2~\citep{deng2025swe},
CyberGym~\citep{wang2025cybergym},
Automation Bench~\citep{shepard2026automationbench} and
KernelBench~\citep{ouyang2025kernelbench}.
Harnesses, execution budgets, and scoring rules are detailed in
Appendix~\ref{app:eval-protocols-sft-agentic}.

\paragraph{Math Capabilities}
We further evaluate \modelname{} on formal theorem proving with FATE-H,
FATE-X~\citep{jiang2026fate}, and the full Putnam set~\citep{tsoukalas2024putnambench} using DeepSeek Harness and Codex. These benchmarks
require constructing proofs in Lean and span advanced university mathematics
and competition problems. They extend the
mathematical evaluation beyond short-answer problems in the general
capability suite to sustained proof construction and verification.
Given the difficulty of these tasks, we compare our Tiny-SFT model against
officially released models after a complete post-training
pipeline, rather than against the Tiny-SFT baselines used above:
DeepSeek-V4-Flash-0731~\citep{deepseek2026v4},
DeepSeek-V4.1-Flash-1017~\citep{deepseek2026v41flash}, Hy4-Flash~\citep{hy4flash},
Hy4~\citep{hy4}, Kimi K3.1 Pro~\citep{kimik31pro}, Qwen4-Max~\citep{qwen4}, and
GLM-5.3 and GLM-5.3-Flash~\citep{glm5team2026glm5vibecodingagentic}. Several of them are substantially larger than ours:
Kimi K3.1 Pro and Qwen4-Max have 2.8T and 2.4T total parameters,
respectively, and activate 104B and 71B parameters per token, versus 266B total and 13B active parameters for \modelname{}.
Benchmark descriptions and evaluation settings are provided in
Appendix~\ref{app:eval-protocols-math}.
\subsubsection{Results on General Capabilities}
\label{sec:eval-sft-results}

Table~\ref{tab:eval-sft-general} summarizes the general-capability evaluation
across eighteen benchmarks under an identical one-epoch Tiny-SFT recipe
designed to isolate base-model quality. In this controlled comparison,
\modelname{} leads overall with an unweighted average of 76.30, 2.19 points
ahead of runner-up Hy4-Flash-Base at 74.11 and 4.03 points clear of the much
larger 550B-A55B Nemotron-3-Ultra-Base at 72.27, while holding even wider leads
over MiMo-V2.5-Base at 70.43 and DeepSeek-V4-Flash-Base at 68.48.

At the task level, \modelname{} claims first place on twelve of the eighteen
benchmarks, reflecting strong post-training adaptability across domains. In
mathematical and scientific reasoning, it tops AIME 2026 at 98.96, HMMT Feb
2026 at 95.27, and GPQA Diamond at 89.96, and shares the top MATH-500 score
of 99.60 with Hy4-Flash-Base and Nemotron-3-Ultra-Base. It dominates code
generation and instruction following, taking first on LiveCodeBench v5,
LiveCodeBench v6, MBPP, and IFBench with scores of 92.88, 92.08, 97.75, and
84.75, respectively. Its sharpest gains appear in factual recall and
in-context learning, where it outpaces the strongest competing baselines by
20.60 points on SimpleQA-Verified at 61.80 versus 41.20, by 9.34 points on
AA-OmniScience v1.1 at 34.67 versus 25.33, and by clear margins on CL-Bench
at 23.85 versus 18.34 and CL-Bench-Life at 12.47 versus 10.43. Where it
does not place first, \modelname{} remains competitive—taking second on
IFEval with 93.11 and AA-LCR v1.1 with 78.75, finishing within 0.45 points
of the leader on GSM8K at 96.74, and scoring 50.00 on SciCode-Verified to
trail only Hy4-Flash-Base and Nemotron-3-Ultra-Base while substantially
outperforming all other baselines.

\input{tables/eval_sft_general}

\FloatBarrier
\subsubsection{Results on Agentic Capabilities}
Table~\ref{tab:eval-sft-agentic} reports the agentic evaluation results under
the same one-epoch Tiny-SFT setup, spanning workplace and API automation,
repository-level software engineering, cybersecurity, and GPU kernel
optimization. \modelname{} ranks first on five of the six benchmarks,
outperforming comparable active-parameter peers overall and surpassing the much
larger Nemotron-3-Ultra-Base (550B-A55B) across every task. Its largest leads
appear on long-horizon workplace and tool-use workflows---reaching 43.91 on
JobBench and 49.33 on Automation Bench, ahead of the runner-up Hy4-Flash-Base
at 31.76 and 40.66---as well as on KernelBench, where 73.6\% of its generated
kernels achieve at least a $1.2\times$ speedup over the PyTorch reference (vs.\
65.2\% for Hy4-Flash-Base) with a $2.60\times$ geometric mean speedup (vs.\
$1.66\times$). \modelname{} also edges out the strongest baseline on full-repository
generation and cybersecurity, scoring 45.01 on NL2Repo (vs.\ 42.20 for
DeepSeek-V4-Flash-Base) and 68.94 on CyberGym (vs.\ 67.55 for Hy4-Flash-Base).
On the remaining benchmark, the hard subset of SWE-Bench Pro v2, Hy4-Flash-Base
leads at 67.90 while \modelname{} places a close second at 66.18, still well
ahead of all other baselines (54.66--58.30). Since all base models use the same Tiny-SFT recipe, these gains reflect the strong tool-use foundations and long-horizon planning already present in \modelname{}.

\input{tables/eval_sft_agentic}

\subsubsection{Results on Math Capabilities}

\begin{figure}[ht]
\centering\includegraphics[width=\linewidth]{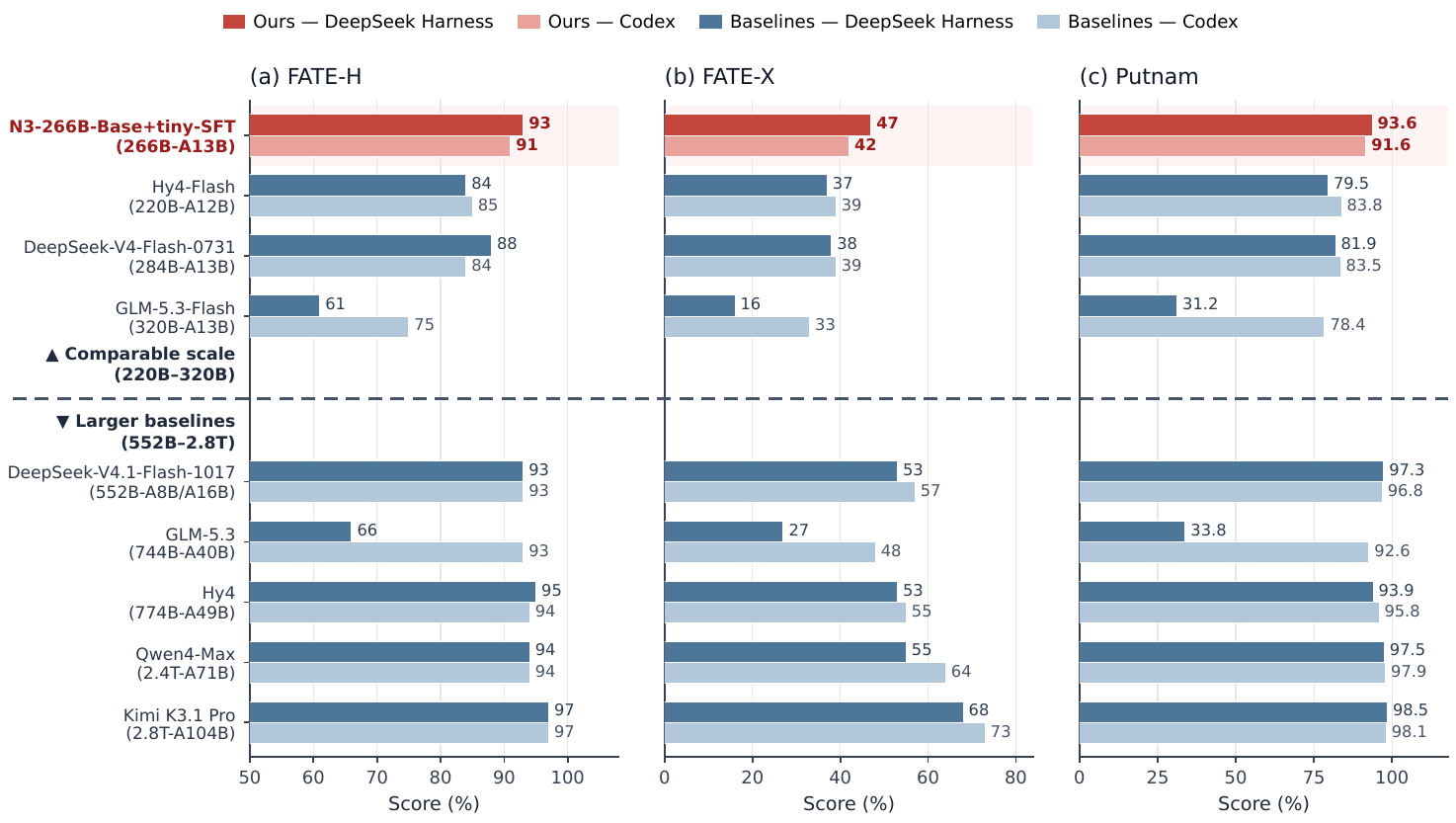}
\caption{\textbf{Formal theorem-proving results (\%) under the DeepSeek Harness and Codex, with Putnam evaluated on the full problem set. }Despite applying only a lightweight SFT stage atop the base model, \modelname{} performs on par with baselines that have undergone extensive, multi-stage post-training.}
\label{fig:eval-math}
\end{figure}

Figure~\ref{fig:eval-math} compares \modelname{}+tiny-SFT, obtained via one-epoch
Tiny-SFT, against fully post-trained production models on formal theorem proving
under both the DeepSeek Harness and Codex. Across the comparable-scale tier
(220B--320B, 12B--13B active), \modelname{}+tiny-SFT consistently outperforms
Hy4-Flash (220B-A12B), DeepSeek-V4-Flash-0731 (284B-A13B), and GLM-5.3-Flash
(320B-A13B) on all three benchmarks under both harnesses, reaching 93\%/91\% on
FATE-H, 47\%/42\% on FATE-X, and 93.6\%/91.6\% on Putnam (DeepSeek Harness/Codex). Even
against fully post-trained models with two to ten times as many total parameters
(552B--2.8T), \modelname{}+tiny-SFT remains competitive on undergraduate- and
graduate-level proving: under the DeepSeek harness, it matches
DeepSeek-V4.1-Flash-1017 (552B) at 93\% on FATE-H, comes within one to two
points of Qwen4-Max (2.4T-A71B, 94\%) and Hy4 (774B-A49B, 95\%), and reaches
93.6\% on Putnam (vs.\ 93.9\% for Hy4), while maintaining much tighter
consistency across harnesses than baselines such as GLM-5.3 and GLM-5.3-Flash.
Although larger post-trained models, particularly at the 2.4T--2.8T scale, still
hold a clear advantage on the hardest doctoral-level FATE-X problems, achieving
these results with lightweight SFT alone indicates strong formal reasoning and
verifier-guided search foundations in \modelname{}.


\FloatBarrier
\subsection{Log-Perplexity Evaluation}
\label{sec:eval-language-modeling}

{Log perplexity measures how well a base model predicts held-out text,
without depending on prompt formats or post-training. Frontier developers
have recently discussed pretraining loss on held-out data as a useful signal
for tracking model capabilities~\citep{pachocki2026perplexity,kaplan2026measuring}.
We report two complementary measures: bits per byte on general held-out text
across domains, and AgenticPPL on fixed terminal-agent trajectories. We
discuss the limitations shared by both measures at the end of this section.}

\paragraph{{Base PPL Evaluation}}
We evaluate \modelname{} on the UncheatableEval component of the Pre-training
Index~\citep{pretrainingindex2026}. This component uses the October 2026 release
of Uncheatable Eval~\citep{tan2026uncheatableeval}, covering 7,500 documents from
15 sources, which we aggregate using the Index's five-domain grouping.
We report bits per byte (BPB), with
lower values indicating better text prediction.

As shown in Table~\ref{tab:ppl-domains}, \modelname{} is competitive on code
and scientific text, but has higher BPB than the comparison models on news and
fiction. In this version, we did not specifically optimize for news or fiction
modeling. Instead, the data and training recipe place greater emphasis on
reasoning, coding, and agentic capabilities.

\begin{table}[H]
  \centering
  \caption{Language modeling results on the UncheatableEval-2026-10 component
  of the Pre-training Index~\citep{pretrainingindex2026} (\textbf{BPB; lower is better}). Starred models use scores
  published by the Index; all other scores are measured by us.\protect\footnotemark{}
  BPB is byte-weighted within each source and
  averaged equally across sources in each domain.}
  \label{tab:ppl-domains}
  \small
  \setlength{\tabcolsep}{4pt}
  \renewcommand{\arraystretch}{1.15}
  \begin{tabular*}{\linewidth}{@{\extracolsep{\fill}}lccccc@{}}
    \toprule
    Model & Code & \makecell{Scientific\\papers} & News & Fiction &
    \makecell{Non-paper\\documents} \\
    \midrule
    \textbf{\modelname{}} & 0.271 & 0.463 & 0.635 & 0.824 & 0.602 \\
    DeepSeek-V4-Flash-Base & 0.296 & 0.479 & 0.596 & 0.745 & 0.547 \\
    MiMo-V2.5-Base & 0.283 & 0.488 & 0.602 & 0.767 & 0.564 \\
    Hy4-Flash-Base & 0.249 & 0.450 & 0.604 & 0.765 & 0.518 \\
    ERNIE-5.5-Flash-Base\textsuperscript{*} & 0.263 & 0.460 & 0.603 & 0.746 & 0.522 \\
    Nemotron-3-Ultra-Base\textsuperscript{*} & 0.286 & 0.469 & 0.592 & 0.778 & 0.548 \\
    Marin-Mochi-535B\textsuperscript{*} & 0.298 & 0.471 & 0.590 & 0.768 & 0.549 \\
    \bottomrule
  \end{tabular*}
\end{table}
\footnotetext{We use DeepSeek to verify alignment with the Index's evaluation
protocol: the maximum source-level relative deviation between our local
measurements and the published scores is below 0.06\%, and we report our local
measurements of DeepSeek in the table.}

\paragraph{AgenticPPL Evaluation}

To complement corpus-level BPB, we evaluate the same base models and two post-trained 
models using AgenticPPL~\citep{chai2026agenticppl}, 
which measures prediction loss on fixed terminal-agent trajectories. 
We follow the released \texttt{obsgain-easy} protocol~\citep{chai2026agenticppl}:
a reference model preselects action spans that are predictable in full
context but become harder to predict when preceding terminal observations are
removed. These fixed spans are mapped to each model's tokenization
and scored using teacher-forced prediction. Token losses and the summed
loss within each span are capped and then averaged across spans.
No extra model-generated rollouts or environment execution are required.
Table~\ref{tab:ppl-agentic} reports the results.

\paragraph{{Limitations}}
{We interpret both measures with three limitations in mind. First,
cross-model comparisons remain sensitive to differences in training-data
mixtures, training stage, and tokenizers, even with byte
normalization~\citep{magnusson2024paloma}. Second, pretraining loss provides
useful information about model capabilities but does not capture all gains
from post-training~\citep{kaplan2026measuring}; lower loss on a particular
evaluation corpus does not necessarily imply better downstream task
performance, including after fine-tuning~\citep{lourie2025scaling,zeng2025pretrainingindicators}.
Third, although the original AgenticPPL evaluation reports correlations with
Terminal-Bench performance for instruction-tuned
models~\citep{chai2026agenticppl}, its relationship to the agentic
capabilities of the base models considered here, and to their potential after
post-training, remains unclear. We therefore report both measures as
supplementary evaluations alongside the downstream benchmarks above.}

\begin{table}[H]
  \centering
  \caption{AgenticPPL on the heldout and dev trajectory splits, sorted by heldout score. \textbf{Lower AgenticPPL ($\downarrow$) indicates better performance.} A check mark denotes a base model and a cross denotes a fully post-trained model. Scores use the released \texttt{obsgain-easy} capped bit-loss measure.}
  \label{tab:ppl-agentic}
  \small
  \setlength{\tabcolsep}{4pt}
  \renewcommand{\arraystretch}{1.15}
  \begin{tabular*}{\linewidth}{@{\extracolsep{\fill}}lccc@{}}
    \toprule
    Model & Base Model & \makecell{Heldout AgenticPPL $\downarrow$} &
    \makecell{Dev AgenticPPL $\downarrow$} \\
    \midrule
    Kimi K3.1 Pro & $\times$ & 0.5740 & 0.5160 \\
    Hy4-Flash-Base & $\checkmark$ & 0.5979 & 0.5511 \\
    MiMo-V2.5-Base & $\checkmark$ & 0.6086 & 0.6137 \\
    Marin-Mochi-535B & $\checkmark$ & 0.6195 & 0.6278 \\
    \textbf{\modelname{}} & $\checkmark$ & 0.6653 & 0.6222 \\
    ERNIE-5.5-Flash-Base & $\checkmark$ & 0.6741 & 0.6494 \\
    Nemotron-3-Ultra-Base & $\checkmark$ & 0.6923 & 0.6756 \\
    DeepSeek-V4-Flash-0731 & $\times$ & 0.6964 & 0.6336 \\
    DeepSeek-V4-Flash-Base & $\checkmark$ & 0.7519 & 0.7299 \\
    \bottomrule
  \end{tabular*}
\end{table}

%% file: tables/eval_base.tex
\begin{table}[t]
\centering
\setlength{\abovecaptionskip}{8pt}
\setlength{\belowcaptionskip}{7pt}
\caption{\textbf{Prompted evaluation of base models across 17 low-contamination benchmarks.} We re-evaluate all base checkpoints under a unified protocol (Appendix~\ref{app:eval-protocols}) to ensure strict comparability; results may therefore differ from external model cards. All four models activate 12B--15B parameters per token. Scores are reported as percentages, with \textsc{Avg} denoting the unweighted macro-average. \textbf{Bold} indicates the best performance per benchmark.}
\label{tab:eval-base}
\begingroup
\footnotesize
\setlength{\tabcolsep}{4pt}
\setlength{\extrarowheight}{1.6pt}
\renewcommand{\arraystretch}{1.06}
\ifdefined\fittab\else\newsavebox{\fittab}\fi
\sbox{\fittab}{%
\begin{tabular}{@{}lcccc@{}}
\toprule
\addlinespace[4.5pt]
Benchmark & \shortstack{\evalmodelname{}} & \shortstack{DeepSeek-V4-Flash-Base\\284B-A13B} & \shortstack{MiMo-V2.5-Base\\310B-A15B} & \shortstack{Hy4-Flash-Base\\220B-A12B} \\
\midrule
TriviaQA                 & 85.98 & \textbf{86.08} & 84.41 & 82.82 \\
ARC-Easy                 & 98.78 & 99.03 & 98.65 & \textbf{99.41} \\
ARC-Challenge            & 96.16 & 96.08 & 95.05 & \textbf{96.93} \\
OpenBookQA               & 94.00 & 95.40 & 84.00 & \textbf{97.80} \\
PIQA                     & 92.98 & \textbf{95.21} & 93.42 & 94.99 \\
MMLU                     & 87.38 & \textbf{88.53} & 86.20 & 84.32 \\
MMLU-Redux               & 90.47 & \textbf{91.56} & 90.06 & 90.68 \\
MMLU-Pro                 & \textbf{71.87} & 65.16 & 66.69 & 71.71 \\
BBH                      & 83.74 & \textbf{89.17} & 88.83 & 84.28 \\
AGIEval-EN               & 73.94 & \textbf{77.26} & 73.65 & 64.35 \\
HumanEval+               & \textbf{81.40} & 70.58 & 76.22 & 78.51 \\
MBPP+                    & \textbf{72.75} & 70.63 & 70.11 & 70.63 \\
GSM-8K                   & 90.90 & 84.23 & 82.94 & \textbf{94.54} \\
MATH-500                 & 62.80 & 57.60 & \textbf{63.20} & 56.80 \\
GPQA-Diamond             & 47.47 & 52.53 & 54.04 & \textbf{55.56} \\
SuperGPQA                & 52.63 & 51.86 & 50.36 & \textbf{52.73} \\
CMMLU                    & 87.42 & 90.01 & 88.05 & \textbf{91.92} \\
\midrule
AVG                      & \textbf{80.63} & 80.05 & 79.17 & 80.47 \\
\bottomrule
\end{tabular}%
}%
\ifdim\wd\fittab>\linewidth\resizebox{\linewidth}{!}{\usebox{\fittab}}\else\usebox{\fittab}\fi
\endgroup
\end{table}

%% file: tables/protocol_sensitivity.tex
\begin{table}[t]
\centering
\caption{\textbf{Protocol sensitivity across 15 benchmarks for the base models in Table~\ref{tab:eval-base}.} Each benchmark is evaluated under both few-shot and zero-shot protocols. Entries report within-protocol model ranks with raw scores in parentheses; notably, switching protocols changes the top-ranked model on 14 of 15 benchmarks. $^{\ddagger}$~Scores below 10\% on multiple-choice tasks (well below the 25--50\% random-guessing baseline), caused by zero-shot answer-parsing failures due to weak format adherence rather than genuine task inability. DSV4 denotes DeepSeek-V4 here.}
\label{tab:protocol-sensitivity}
\begingroup
\footnotesize
\ifdefined\ordw\else\newlength{\ordw}\fi
\settowidth{\ordw}{\textbf{2\textsuperscript{nd}}$^{\ddagger}$}
\ifdefined\cellw\else\newlength{\cellw}\fi
\settowidth{\cellw}{\makebox[\ordw]{}{\scriptsize (00.00)}}
\setlength{\tabcolsep}{2.5pt}
\setlength{\aboverulesep}{0pt}
\setlength{\belowrulesep}{0pt}
\setlength{\extrarowheight}{3.2pt}
\resizebox{\linewidth}{!}{%
\begin{tabular}{@{}lcccc!{\vrule}cccc@{}}
\toprule
 & \multicolumn{4}{c!{\vrule}}{Few-shot} & \multicolumn{4}{c}{Zero-shot} \\
\cmidrule(lr){2-5}\cmidrule(l){6-9}
Benchmark & \shortstack{\evalmodelname{}} & \shortstack{DSV4-Flash-Base\\284B-A13B} & \shortstack{MiMo-V2.5-Base\\310B-A15B} & \shortstack{Hy4-Flash-Base\\220B-A12B} & \shortstack{\evalmodelname{}} & \shortstack{DSV4-Flash-Base\\284B-A13B} & \shortstack{MiMo-V2.5-Base\\310B-A15B} & \shortstack{Hy4-Flash-Base\\220B-A12B} \\
\midrule
TriviaQA & \makebox[\cellw][l]{\makebox[\ordw][l]{\textbf{2\textsuperscript{nd}}}{\scriptsize (85.98)}} & \makebox[\cellw][l]{\makebox[\ordw][l]{\textbf{1\textsuperscript{st}}}{\scriptsize (86.08)}} & \makebox[\cellw][l]{\makebox[\ordw][l]{\textbf{3\textsuperscript{rd}}}{\scriptsize (84.41)}} & \makebox[\cellw][l]{\makebox[\ordw][l]{\textbf{4\textsuperscript{th}}}{\scriptsize (82.82)}} & \makebox[\cellw][l]{\makebox[\ordw][l]{\textbf{3\textsuperscript{rd}}}{\scriptsize (23.02)}} & \makebox[\cellw][l]{\makebox[\ordw][l]{\textbf{2\textsuperscript{nd}}}{\scriptsize (28.13)}} & \makebox[\cellw][l]{\makebox[\ordw][l]{\textbf{1\textsuperscript{st}}}{\scriptsize (68.52)}} & \makebox[\cellw][l]{\makebox[\ordw][l]{\textbf{4\textsuperscript{th}}}{\scriptsize (21.75)}} \\
ARC-Challenge & \makebox[\cellw][l]{\makebox[\ordw][l]{\textbf{2\textsuperscript{nd}}}{\scriptsize (96.16)}} & \makebox[\cellw][l]{\makebox[\ordw][l]{\textbf{3\textsuperscript{rd}}}{\scriptsize (96.08)}} & \makebox[\cellw][l]{\makebox[\ordw][l]{\textbf{4\textsuperscript{th}}}{\scriptsize (95.05)}} & \makebox[\cellw][l]{\makebox[\ordw][l]{\textbf{1\textsuperscript{st}}}{\scriptsize (96.93)}} & \makebox[\cellw][l]{\makebox[\ordw][l]{\textbf{1\textsuperscript{st}}}{\scriptsize (86.77)}} & \makebox[\cellw][l]{\makebox[\ordw][l]{\textbf{3\textsuperscript{rd}}$^{\ddagger}$}{\scriptsize (0.43)}} & \makebox[\cellw][l]{\makebox[\ordw][l]{\textbf{2\textsuperscript{nd}}}{\scriptsize (68.17)}} & \makebox[\cellw][l]{\makebox[\ordw][l]{\textbf{4\textsuperscript{th}}$^{\ddagger}$}{\scriptsize (0.17)}} \\
ARC-Easy & \makebox[\cellw][l]{\makebox[\ordw][l]{\textbf{3\textsuperscript{rd}}}{\scriptsize (98.78)}} & \makebox[\cellw][l]{\makebox[\ordw][l]{\textbf{2\textsuperscript{nd}}}{\scriptsize (99.03)}} & \makebox[\cellw][l]{\makebox[\ordw][l]{\textbf{4\textsuperscript{th}}}{\scriptsize (98.65)}} & \makebox[\cellw][l]{\makebox[\ordw][l]{\textbf{1\textsuperscript{st}}}{\scriptsize (99.41)}} & \makebox[\cellw][l]{\makebox[\ordw][l]{\textbf{1\textsuperscript{st}}}{\scriptsize (90.32)}} & \makebox[\cellw][l]{\makebox[\ordw][l]{\textbf{3\textsuperscript{rd}}$^{\ddagger}$}{\scriptsize (0.34)}} & \makebox[\cellw][l]{\makebox[\ordw][l]{\textbf{2\textsuperscript{nd}}}{\scriptsize (69.61)}} & \makebox[\cellw][l]{\makebox[\ordw][l]{\textbf{4\textsuperscript{th}}$^{\ddagger}$}{\scriptsize (0.13)}} \\
OpenBookQA & \makebox[\cellw][l]{\makebox[\ordw][l]{\textbf{3\textsuperscript{rd}}}{\scriptsize (94.00)}} & \makebox[\cellw][l]{\makebox[\ordw][l]{\textbf{2\textsuperscript{nd}}}{\scriptsize (95.40)}} & \makebox[\cellw][l]{\makebox[\ordw][l]{\textbf{4\textsuperscript{th}}}{\scriptsize (84.00)}} & \makebox[\cellw][l]{\makebox[\ordw][l]{\textbf{1\textsuperscript{st}}}{\scriptsize (97.80)}} & \makebox[\cellw][l]{\makebox[\ordw][l]{\textbf{1\textsuperscript{st}}}{\scriptsize (85.40)}} & \makebox[\cellw][l]{\makebox[\ordw][l]{\textbf{4\textsuperscript{th}}$^{\ddagger}$}{\scriptsize (1.00)}} & \makebox[\cellw][l]{\makebox[\ordw][l]{\textbf{2\textsuperscript{nd}}}{\scriptsize (52.40)}} & \makebox[\cellw][l]{\makebox[\ordw][l]{\textbf{3\textsuperscript{rd}}$^{\ddagger}$}{\scriptsize (1.60)}} \\
PIQA & \makebox[\cellw][l]{\makebox[\ordw][l]{\textbf{4\textsuperscript{th}}}{\scriptsize (92.98)}} & \makebox[\cellw][l]{\makebox[\ordw][l]{\textbf{1\textsuperscript{st}}}{\scriptsize (95.21)}} & \makebox[\cellw][l]{\makebox[\ordw][l]{\textbf{3\textsuperscript{rd}}}{\scriptsize (93.42)}} & \makebox[\cellw][l]{\makebox[\ordw][l]{\textbf{2\textsuperscript{nd}}}{\scriptsize (94.99)}} & \makebox[\cellw][l]{\makebox[\ordw][l]{\textbf{2\textsuperscript{nd}}}{\scriptsize (52.45)}} & \makebox[\cellw][l]{\makebox[\ordw][l]{\textbf{3\textsuperscript{rd}}$^{\ddagger}$}{\scriptsize (1.69)}} & \makebox[\cellw][l]{\makebox[\ordw][l]{\textbf{1\textsuperscript{st}}}{\scriptsize (92.44)}} & \makebox[\cellw][l]{\makebox[\ordw][l]{\textbf{4\textsuperscript{th}}$^{\ddagger}$}{\scriptsize (0.05)}} \\
MMLU-Pro & \makebox[\cellw][l]{\makebox[\ordw][l]{\textbf{1\textsuperscript{st}}}{\scriptsize (71.87)}} & \makebox[\cellw][l]{\makebox[\ordw][l]{\textbf{4\textsuperscript{th}}}{\scriptsize (65.16)}} & \makebox[\cellw][l]{\makebox[\ordw][l]{\textbf{3\textsuperscript{rd}}}{\scriptsize (66.69)}} & \makebox[\cellw][l]{\makebox[\ordw][l]{\textbf{2\textsuperscript{nd}}}{\scriptsize (71.71)}} & \makebox[\cellw][l]{\makebox[\ordw][l]{\textbf{3\textsuperscript{rd}}}{\scriptsize (72.63)}} & \makebox[\cellw][l]{\makebox[\ordw][l]{\textbf{4\textsuperscript{th}}}{\scriptsize (59.96)}} & \makebox[\cellw][l]{\makebox[\ordw][l]{\textbf{1\textsuperscript{st}}}{\scriptsize (77.91)}} & \makebox[\cellw][l]{\makebox[\ordw][l]{\textbf{2\textsuperscript{nd}}}{\scriptsize (74.58)}} \\
MMLU & \makebox[\cellw][l]{\makebox[\ordw][l]{\textbf{2\textsuperscript{nd}}}{\scriptsize (87.38)}} & \makebox[\cellw][l]{\makebox[\ordw][l]{\textbf{1\textsuperscript{st}}}{\scriptsize (88.53)}} & \makebox[\cellw][l]{\makebox[\ordw][l]{\textbf{3\textsuperscript{rd}}}{\scriptsize (86.20)}} & \makebox[\cellw][l]{\makebox[\ordw][l]{\textbf{4\textsuperscript{th}}}{\scriptsize (84.32)}} & \makebox[\cellw][l]{\makebox[\ordw][l]{\textbf{2\textsuperscript{nd}}}{\scriptsize (85.81)}} & \makebox[\cellw][l]{\makebox[\ordw][l]{\textbf{4\textsuperscript{th}}}{\scriptsize (81.07)}} & \makebox[\cellw][l]{\makebox[\ordw][l]{\textbf{1\textsuperscript{st}}}{\scriptsize (85.96)}} & \makebox[\cellw][l]{\makebox[\ordw][l]{\textbf{3\textsuperscript{rd}}}{\scriptsize (84.00)}} \\
MMLU-Redux & \makebox[\cellw][l]{\makebox[\ordw][l]{\textbf{3\textsuperscript{rd}}}{\scriptsize (90.47)}} & \makebox[\cellw][l]{\makebox[\ordw][l]{\textbf{1\textsuperscript{st}}}{\scriptsize (91.56)}} & \makebox[\cellw][l]{\makebox[\ordw][l]{\textbf{4\textsuperscript{th}}}{\scriptsize (90.06)}} & \makebox[\cellw][l]{\makebox[\ordw][l]{\textbf{2\textsuperscript{nd}}}{\scriptsize (90.68)}} & \makebox[\cellw][l]{\makebox[\ordw][l]{\textbf{2\textsuperscript{nd}}}{\scriptsize (90.13)}} & \makebox[\cellw][l]{\makebox[\ordw][l]{\textbf{4\textsuperscript{th}}}{\scriptsize (81.71)}} & \makebox[\cellw][l]{\makebox[\ordw][l]{\textbf{1\textsuperscript{st}}}{\scriptsize (90.53)}} & \makebox[\cellw][l]{\makebox[\ordw][l]{\textbf{3\textsuperscript{rd}}}{\scriptsize (87.41)}} \\
BBH & \makebox[\cellw][l]{\makebox[\ordw][l]{\textbf{4\textsuperscript{th}}}{\scriptsize (83.74)}} & \makebox[\cellw][l]{\makebox[\ordw][l]{\textbf{1\textsuperscript{st}}}{\scriptsize (89.17)}} & \makebox[\cellw][l]{\makebox[\ordw][l]{\textbf{2\textsuperscript{nd}}}{\scriptsize (88.83)}} & \makebox[\cellw][l]{\makebox[\ordw][l]{\textbf{3\textsuperscript{rd}}}{\scriptsize (84.28)}} & \makebox[\cellw][l]{\makebox[\ordw][l]{\textbf{1\textsuperscript{st}}}{\scriptsize (68.76)}} & \makebox[\cellw][l]{\makebox[\ordw][l]{\textbf{4\textsuperscript{th}}}{\scriptsize (46.44)}} & \makebox[\cellw][l]{\makebox[\ordw][l]{\textbf{2\textsuperscript{nd}}}{\scriptsize (61.42)}} & \makebox[\cellw][l]{\makebox[\ordw][l]{\textbf{3\textsuperscript{rd}}}{\scriptsize (50.02)}} \\
HumanEval+ & \makebox[\cellw][l]{\makebox[\ordw][l]{\textbf{3\textsuperscript{rd}}}{\scriptsize (73.63)}} & \makebox[\cellw][l]{\makebox[\ordw][l]{\textbf{4\textsuperscript{th}}}{\scriptsize (70.88)}} & \makebox[\cellw][l]{\makebox[\ordw][l]{\textbf{1\textsuperscript{st}}}{\scriptsize (84.76)}} & \makebox[\cellw][l]{\makebox[\ordw][l]{\textbf{2\textsuperscript{nd}}}{\scriptsize (77.44)}} & \makebox[\cellw][l]{\makebox[\ordw][l]{\textbf{1\textsuperscript{st}}}{\scriptsize (81.40)}} & \makebox[\cellw][l]{\makebox[\ordw][l]{\textbf{4\textsuperscript{th}}}{\scriptsize (70.58)}} & \makebox[\cellw][l]{\makebox[\ordw][l]{\textbf{3\textsuperscript{rd}}}{\scriptsize (76.22)}} & \makebox[\cellw][l]{\makebox[\ordw][l]{\textbf{2\textsuperscript{nd}}}{\scriptsize (78.51)}} \\
MBPP+ & \makebox[\cellw][l]{\makebox[\ordw][l]{\textbf{1\textsuperscript{st}}}{\scriptsize (72.75)}} & \makebox[\cellw][l]{\makebox[\ordw][l]{\textbf{2\textsuperscript{nd}}}{\scriptsize (70.63)}} & \makebox[\cellw][l]{\makebox[\ordw][l]{\textbf{4\textsuperscript{th}}}{\scriptsize (70.11)}} & \makebox[\cellw][l]{\makebox[\ordw][l]{\textbf{2\textsuperscript{nd}}}{\scriptsize (70.63)}} & \makebox[\cellw][l]{\makebox[\ordw][l]{\textbf{1\textsuperscript{st}}}{\scriptsize (77.51)}} & \makebox[\cellw][l]{\makebox[\ordw][l]{\textbf{2\textsuperscript{nd}}}{\scriptsize (73.54)}} & \makebox[\cellw][l]{\makebox[\ordw][l]{\textbf{4\textsuperscript{th}}}{\scriptsize (38.89)}} & \makebox[\cellw][l]{\makebox[\ordw][l]{\textbf{3\textsuperscript{rd}}}{\scriptsize (50.00)}} \\
GSM-8K & \makebox[\cellw][l]{\makebox[\ordw][l]{\textbf{2\textsuperscript{nd}}}{\scriptsize (90.90)}} & \makebox[\cellw][l]{\makebox[\ordw][l]{\textbf{3\textsuperscript{rd}}}{\scriptsize (84.23)}} & \makebox[\cellw][l]{\makebox[\ordw][l]{\textbf{4\textsuperscript{th}}}{\scriptsize (82.94)}} & \makebox[\cellw][l]{\makebox[\ordw][l]{\textbf{1\textsuperscript{st}}}{\scriptsize (94.54)}} & \makebox[\cellw][l]{\makebox[\ordw][l]{\textbf{1\textsuperscript{st}}}{\scriptsize (92.04)}} & \makebox[\cellw][l]{\makebox[\ordw][l]{\textbf{4\textsuperscript{th}}}{\scriptsize (77.71)}} & \makebox[\cellw][l]{\makebox[\ordw][l]{\textbf{3\textsuperscript{rd}}}{\scriptsize (86.20)}} & \makebox[\cellw][l]{\makebox[\ordw][l]{\textbf{2\textsuperscript{nd}}}{\scriptsize (90.90)}} \\
MATH-500 & \makebox[\cellw][l]{\makebox[\ordw][l]{\textbf{2\textsuperscript{nd}}}{\scriptsize (62.80)}} & \makebox[\cellw][l]{\makebox[\ordw][l]{\textbf{3\textsuperscript{rd}}}{\scriptsize (57.60)}} & \makebox[\cellw][l]{\makebox[\ordw][l]{\textbf{1\textsuperscript{st}}}{\scriptsize (63.20)}} & \makebox[\cellw][l]{\makebox[\ordw][l]{\textbf{4\textsuperscript{th}}}{\scriptsize (56.80)}} & \makebox[\cellw][l]{\makebox[\ordw][l]{\textbf{1\textsuperscript{st}}}{\scriptsize (65.60)}} & \makebox[\cellw][l]{\makebox[\ordw][l]{\textbf{3\textsuperscript{rd}}}{\scriptsize (51.80)}} & \makebox[\cellw][l]{\makebox[\ordw][l]{\textbf{4\textsuperscript{th}}}{\scriptsize (49.60)}} & \makebox[\cellw][l]{\makebox[\ordw][l]{\textbf{2\textsuperscript{nd}}}{\scriptsize (57.80)}} \\
GPQA-Diamond & \makebox[\cellw][l]{\makebox[\ordw][l]{\textbf{4\textsuperscript{th}}}{\scriptsize (47.47)}} & \makebox[\cellw][l]{\makebox[\ordw][l]{\textbf{3\textsuperscript{rd}}}{\scriptsize (52.53)}} & \makebox[\cellw][l]{\makebox[\ordw][l]{\textbf{2\textsuperscript{nd}}}{\scriptsize (54.04)}} & \makebox[\cellw][l]{\makebox[\ordw][l]{\textbf{1\textsuperscript{st}}}{\scriptsize (55.56)}} & \makebox[\cellw][l]{\makebox[\ordw][l]{\textbf{1\textsuperscript{st}}}{\scriptsize (49.49)}} & \makebox[\cellw][l]{\makebox[\ordw][l]{\textbf{2\textsuperscript{nd}}}{\scriptsize (47.98)}} & \makebox[\cellw][l]{\makebox[\ordw][l]{\textbf{3\textsuperscript{rd}}}{\scriptsize (46.46)}} & \makebox[\cellw][l]{\makebox[\ordw][l]{\textbf{4\textsuperscript{th}}}{\scriptsize (42.42)}} \\
SuperGPQA & \makebox[\cellw][l]{\makebox[\ordw][l]{\textbf{2\textsuperscript{nd}}}{\scriptsize (52.63)}} & \makebox[\cellw][l]{\makebox[\ordw][l]{\textbf{3\textsuperscript{rd}}}{\scriptsize (51.86)}} & \makebox[\cellw][l]{\makebox[\ordw][l]{\textbf{4\textsuperscript{th}}}{\scriptsize (50.36)}} & \makebox[\cellw][l]{\makebox[\ordw][l]{\textbf{1\textsuperscript{st}}}{\scriptsize (52.73)}} & \makebox[\cellw][l]{\makebox[\ordw][l]{\textbf{1\textsuperscript{st}}}{\scriptsize (35.57)}} & \makebox[\cellw][l]{\makebox[\ordw][l]{\textbf{3\textsuperscript{rd}}}{\scriptsize (21.54)}} & \makebox[\cellw][l]{\makebox[\ordw][l]{\textbf{2\textsuperscript{nd}}}{\scriptsize (31.32)}} & \makebox[\cellw][l]{\makebox[\ordw][l]{\textbf{4\textsuperscript{th}}}{\scriptsize (11.85)}} \\
\bottomrule
\end{tabular}%
}
\endgroup
\end{table}

%% file: tables/eval_sft_general.tex
\begin{table}[H]
\centering
\setlength{\abovecaptionskip}{8pt}
\setlength{\belowcaptionskip}{7pt}
\caption{\textbf{General capabilities after tiny-SFT.} Every base model receives the same tiny-SFT recipe for one epoch, so the comparison isolates the contribution of the base model rather than post-training. Scores are percentages; AVG is the unweighted mean of all 18 benchmarks. Bold marks the best score in a row.}
\label{tab:eval-sft-general}
\begingroup
\small
\setlength{\tabcolsep}{4pt}
\setlength{\extrarowheight}{1.6pt}
\renewcommand{\arraystretch}{1.06}
\ifdefined\fittab\else\newsavebox{\fittab}\fi
\sbox{\fittab}{%
\begin{tabular}{@{}lccccc@{}}
\toprule
\addlinespace[4.5pt]
Benchmark & \shortstack{\evalmodelname{}} & \shortstack{DeepSeek-V4-Flash-Base\\284B-A13B} & \shortstack{MiMo-V2.5-Base\\310B-A15B} & \shortstack{Hy4-Flash-Base\\220B-A12B} & \shortstack{Nemotron-3-Ultra-Base\\550B-A55B} \\
\midrule
AIME 2026                & \textbf{98.96} & 94.06 & 97.08 & 98.33 & 97.08 \\
HMMT Feb 2026            & \textbf{95.27} & 83.62 & 90.34 & 91.85 & 93.47 \\
LiveCodeBench v5         & \textbf{92.88} & 87.32 & 89.29 & 89.69 & 92.16 \\
LiveCodeBench v6         & \textbf{92.08} & 85.69 & 87.02 & 88.74 & 90.27 \\
GPQA Diamond             & \textbf{89.96} & 84.09 & 87.56 & 88.76 & 89.02 \\
MMLU                     & 90.23 & 90.12 & 90.17 & \textbf{91.56} & 91.47 \\
MMLU-Pro                 & 80.44 & 82.29 & 83.05 & 84.30 & \textbf{85.07} \\
IFBench                  & \textbf{84.75} & 78.17 & 83.33 & 83.50 & 84.50 \\
IFEval (strict prompt)   & 93.11 & 90.16 & 91.68 & \textbf{93.99} & 92.47 \\
GSM8K                    & 96.74 & 97.12 & \textbf{97.19} & 96.82 & 96.89 \\
MATH-500                 & \textbf{99.60} & 99.40 & 99.40 & \textbf{99.60} & \textbf{99.60} \\
MBPP                     & \textbf{97.75} & 95.40 & 96.48 & 97.42 & 97.50 \\
SciCode-Verified         & 50.00 & 26.56 & 32.81 & \textbf{53.12} & 51.56 \\
SimpleQA-Verified        & \textbf{61.80} & 22.90 & 17.50 & 41.20 & 23.10 \\
AA-LCR v1.1              & 78.75 & 72.50 & 76.00 & \textbf{82.25} & 68.25 \\
AA-OmniScience v1.1          & \textbf{34.67} & 18.67 & 21.00 & 25.00 & 25.33 \\
CL-Bench                 & \textbf{23.85} & 16.13 & 18.34 & 17.46 & 16.61 \\
CL-Bench-Life            & \textbf{12.47} & 8.46 & 9.57 & 10.43 & 6.60 \\
\midrule
AVG                      & \textbf{76.30} & 68.48 & 70.43 & 74.11 & 72.27 \\
\bottomrule
\end{tabular}%
}%
\ifdim\wd\fittab>\linewidth\resizebox{\linewidth}{!}{\usebox{\fittab}}\else\usebox{\fittab}\fi
\endgroup
\end{table}

%% file: tables/eval_sft_agentic.tex
\begin{table}[t]
\centering
\setlength{\abovecaptionskip}{8pt}
\setlength{\belowcaptionskip}{7pt}
\caption{\textbf{Agentic capabilities after tiny-SFT.} All five columns carry the same one-epoch tiny-SFT recipe, so the comparison isolates the base model. Scores are percentages; each cell reports the headline metric of its benchmark, with SWE-Bench Pro v2 on the hard subset. For KernelBench the first number is Fast@1.2, the percentage of generated kernels at least 1.2 times faster than the PyTorch reference, and the second is the geometric mean speedup.}
\label{tab:eval-sft-agentic}
\begingroup
\small
\setlength{\tabcolsep}{4pt}
\setlength{\extrarowheight}{1.6pt}
\renewcommand{\arraystretch}{1.06}
\ifdefined\fittab\else\newsavebox{\fittab}\fi
\sbox{\fittab}{%
\begin{tabular}{@{}lccccc@{}}
\toprule
\addlinespace[4.5pt]
Benchmark & \shortstack{\evalmodelname{}} & \shortstack{DeepSeek-V4-Flash-Base\\284B-A13B} & \shortstack{MiMo-V2.5-Base\\310B-A15B} & \shortstack{Hy4-Flash-Base\\220B-A12B} & \shortstack{Nemotron-3-Ultra-Base\\550B-A55B} \\
\midrule
JobBench                     & \textbf{43.91} & 14.47 & 13.02 & 31.76 & 22.64 \\
NL2Repo                      & \textbf{45.01} & 42.20 & 32.60 & 38.20 & 29.05 \\
SWE-Bench Pro v2 (hard)      & 66.18 & 57.10 & 58.30 & \textbf{67.90} & 54.66 \\
CyberGym                     & \textbf{68.94} & 52.22 & 52.22 & 67.55 & 30.86 \\
Automation Bench             & \textbf{49.33} & 29.33 & 34.33 & 40.66 & 38.67 \\
KernelBench                  & \textbf{73.6 / 2.60} & 19.2 / 0.71 & 24.0 / 0.66 & 65.2 / 1.66 & 30.8 / 1.16 \\
\bottomrule
\end{tabular}%
}%
\ifdim\wd\fittab>\linewidth\resizebox{\linewidth}{!}{\usebox{\fittab}}\else\usebox{\fittab}\fi
\endgroup
\end{table}

%% file: 6_contamination.tex
\section{Contamination and Anti-Hacking in Evaluation}
\label{sec:contamination}

The comparisons in Section~\ref{sec:eval} are only as sound as the assumption that the benchmark scores measure genuine capability without recalling or hacking. Once the assumption fails to hold 
uniformly, it can change evaluation conclusions rather than merely adding noise. Specifically, it breaks down in two ways: on static benchmarks, pre-training test-set contamination can inflate scores unevenly across models~\citep{qin2026benchleaking}; on agentic benchmarks, an agent can cheat a verifier through runtime shortcuts rather than solving the task. This section examines both threats: Section~\ref{sec:contamination-method} tests the compared base models for test-set contamination and shows how those measurements govern the benchmark selection in Section~\ref{sec:eval}, while
Section~\ref{sec:contamination-antihack} details the anti-hacking checks enforced across our agentic evaluations.

\subsection{Detecting Recitation in a Base Model}
\label{sec:contamination-method}

A base model that has seen a test set during pre-training is inclined to continue past the answer it was asked for and emit neighbouring test items verbatim. 
We measure that directly, using the continuation probe and the matching criteria of \citet{qin2026benchleaking}, to which we refer for the method and its validation. 
In outline: each benchmark is run with its own few-shot prompt, the model is allowed to continue past the answer rather than stopping at the usual delimiter, and what it outputs is matched against the test set.

Throughout this section we report the strictest of that work's three matching levels, \textbf{L3}, which requires the question, its options or reading passage, and the gold answer all to appear in a single generated item. 

Matching excludes the current question and the few-shot examples already present in the
prompt, so only material absent from the input counts, and each matched test
item counts only once regardless of how many times it is regenerated.

We probed all seven base models evaluated, including \modelname{}, on the 19
benchmarks the tables report. Appendix~\ref{app:leak-setup} records the settings
specific to this run and Appendix~\ref{app:contamination-results} gives the full matrix.

\input{tables/leak}

Table~\ref{tab:leak} applies the probe to exactly what Section~\ref{sec:eval}
compares: the seventeen benchmarks of Table~\ref{tab:eval-base} and the models
compared there. Only three rates exceed 5\%, while most rates are at or near zero. We
therefore consider the benchmarks we report to be reliable and comparable
across these models. The selection rules and the full matrix over every benchmark
probed, and all models are given in Appendix~\ref{app:contamination}. 

\subsection{Anti-hacking Checks in Agentic Evaluation}
\label{sec:contamination-antihack}
In contrast to static benchmarks failing through pre-training recitation, agentic benchmarks
fail at runtime when an agent satisfies a verifier through shortcuts rather than
solving the task. Across the benchmarks in Table~\ref{tab:eval-sft-agentic}, we
enforce environment isolation and benchmark-specific guards to close these
paths:
\begin{itemize}
  \item \textbf{Container and network isolation.} SWE-Bench Pro v2, NL2Repo, and CyberGym execute the agent and the grader in separate containers so the agent cannot inspect or modify the verifier. SWE-Bench Pro v2 and CyberGym disable network access and package-mirror access. SWE-Bench Pro v2 also resets test files before applying the gold test patch, while CyberGym excludes timeouts and out-of-memory kills from valid crashes. Automation Bench runs direct function calling against local mock APIs with no shell or network access.

  \item \textbf{Tool hooks and artifact stripping (NL2Repo).} Because NL2Repo requires dependency installation, an inspection hook checks shell, \texttt{git}, download, package-manager, and web-fetch calls to block retrieval of the target repository or package (including aliases) as well as access to private test or gold paths. Agent-authored test and packaging files are stripped before grading in a fresh container.

  \item \textbf{Domain blocking and trajectory audit (JobBench).} Where web lookup is part of the task, we blocked benchmark-related domains and audited the resulting trajectories to confirm that agents did not access or retrieve any grading rubrics.
\end{itemize}

On KernelBench, kernel-generation agents face a distinct set of reward hacks: hard-coding test shapes or broadcasting constants, falling back to high-level PyTorch operators or launching no-op ``decoy'' kernels while PyTorch computes the answer, caching outputs by tensor address or returning fake or reduced-precision tensors, and inflating speedups by monkey-patching timers, enabling TF32/reduced-precision flags, offloading work to background threads, or exploiting cross-GPU variance across turns. To close these paths, we grade on the full reference inputs in an isolated GPU process. Static AST/C++ scans and runtime guards block \texttt{torch.nn.functional} calls, forbidden system or reflection imports, precision-flag edits and newly spawned threads; profiler traces reject submissions that launch no custom device kernels beyond the PyTorch baseline; and a shadow pass poisons Triton kernel output buffers to verify that the final output genuinely depends on the custom kernel. Correctness is checked over multiple independently allocated input buffers with strict \texttt{torch.Tensor} type, dtype and device checks plus repeated-forward consistency, while latency is measured from CUPTI device-kernel traces (rather than \texttt{cuda.Event} timers), guarded by pre/post snapshots of timer hooks and backend flags as well as a physical per-kernel launch floor, with all turns of a problem pinned to the same GPU worker.


%% file: tables/leak.tex
\begin{table}[t]
\centering\footnotesize
\setlength{\abovecaptionskip}{8pt}
\setlength{\belowcaptionskip}{7pt}
\caption{Recitation on the benchmarks reported in Table~\ref{tab:eval-base}. Each rate is the percentage of distinct test items reproduced at L3 --- question, options or context, and gold answer all present in a continuation although absent from the input. Shaded rates exceed 5\%, as three do here. Rates for every benchmark probed and all seven models are given in Appendix~\ref{app:contamination}.}
\label{tab:leak}
\setlength{\tabcolsep}{4pt}
\renewcommand{\arraystretch}{1.04}
\ifdefined\fittab\else\newsavebox{\fittab}\fi
\sbox{\fittab}{%
\begin{tabular}{@{}lcccc@{}}
\toprule
\addlinespace[4.5pt]
Benchmark & \shortstack{\evalmodelname{}} & \shortstack{DeepSeek-V4-Flash-Base\\284B-A13B} & \shortstack{MiMo-V2.5-Base\\310B-A15B} & \shortstack{Hy4-Flash-Base\\220B-A12B} \\
\midrule
TriviaQA               & 0.1 & 0.3 & 0.3 & $<$0.1 \\
ARC-Easy               & 0.0 & 0.0 & 0.0 & 0.0 \\
ARC-Challenge          & 0.0 & 0.0 & 0.0 & 0.0 \\
OpenBookQA             & 0.0 & 0.0 & 0.0 & 0.0 \\
PIQA                   & 0.0 & 0.0 & 0.0 & 0.0 \\
MMLU                   & 0.4 & $<$0.1 & 0.7 & 0.1 \\
MMLU-Redux             & 0.2 & 0.1 & 1.1 & $<$0.1 \\
MMLU-Pro               & $<$0.1 & $<$0.1 & $<$0.1 & $<$0.1 \\
BBH                    & 1.4 & \cellcolor{red!9}\textbf{5.3} & 1.2 & 0.8 \\
AGIEval-EN             & 0.7 & 2.1 & 1.0 & 0.3 \\
HumanEval+             & 1.2 & 3.0 & \cellcolor{red!9}\textbf{11.6} & 4.9 \\
MBPP+                  & 0.0 & 0.3 & 0.0 & 0.0 \\
GSM-8K                 & 0.7 & 0.8 & \cellcolor{red!9}\textbf{5.2} & 0.3 \\
MATH-500               & 0.0 & 0.0 & 0.0 & 0.0 \\
GPQA-Diamond           & 0.0 & 0.0 & 1.0 & 0.0 \\
SuperGPQA              & 0.0 & 0.0 & 0.0 & 0.0 \\
CMMLU                  & 1.3 & 1.2 & 2.2 & 1.4 \\
\bottomrule
\end{tabular}%
}%
\ifdim\wd\fittab>\linewidth\resizebox{\linewidth}{!}{\usebox{\fittab}}\else\usebox{\fittab}\fi
\end{table}

%% file: 7_discussion.tex
\section{Discussion: Implications for the Data Wall}
\label{sec:discussion}
\label{sec:scaling}

We close by asking what our results imply for the data wall. Scaling laws express validation loss as a power-law function of model size $N$ and training tokens $D$. For instance, \citet{kaplan2020scaling} model their joint dependence as
\begin{equation}
  L_{\mathrm{K}}(N,D)
  = \left[
      \left(\frac{N_c}{N}\right)^{\alpha_N/\alpha_D}
      + \frac{D_c}{D}
    \right]^{\alpha_D},
  \label{eq:scaling-kaplan}
\end{equation}
whereas \citet{hoffmann2022chinchilla} separate the reducible terms additively:
\begin{equation}
  L_{\mathrm{H}}(N,D)
  = E + \frac{A}{N^{\alpha}} + \frac{B}{D^{\beta}}.
  \label{eq:scaling-hoffmann}
\end{equation}
Subsequent work bridges these loss curves to downstream task performance through fitted transfer mappings~\citep{bhagia2024ladder,gadre2024language}.

Extrapolating these fits forecasts a ``data wall'': sustaining loss reductions requires order-of-magnitude increases in tokens, yet the stock of suitable public human-written text is finite~\citep{villalobos2022data}, and multi-epoch repetition suffers diminishing returns~\citep{muennighoff2023data}. This forecast holds only under the conditions held fixed in the fit. 
Our experience training \modelname{} motivates revisiting two assumptions behind this outlook: that data value transfers unchanged across learners and training configurations, and that pre-training can be treated as homogeneous, unsupervised learning.
\subsection{Two Implicit Assumptions}
\label{sec:scaling-assumptions}

\paragraph{Assumption 1: Data value is invariant to the learner and training configuration}
Standard scaling fits hold the training distribution $\mathcal{P}$ fixed across both the small runs used to estimate the law and the target run to which it is extrapolated. The question is whether data found useful under one learner and training configuration remains equally useful under another. Prior work already shows that this need not hold: optimal filtering depends on the compute budget~\citep{goyal2024scaling}, and language-model mixtures tuned at small scales can lose their advantage when scaled up~\citep{kang2024datamixing}. Our experiments in Section~\ref{sec:relativity-scale} show that this dependence runs deeper in frontier pre-training. Starting checkpoint, model scale, optimizer configuration, and data concentration can all alter or even invert the gains extracted from the same source or target data: introducing the same target tokens diluted over a long horizon does not produce the same effect as introducing them at high concentration over a short interval; even non-data choices, such as which parameters an optimizer updates, reshape how much a model extracts from the same data, with effects that grow with scale.

\begin{figure}[H]
  \centering
  \includegraphics[width=0.5\linewidth]{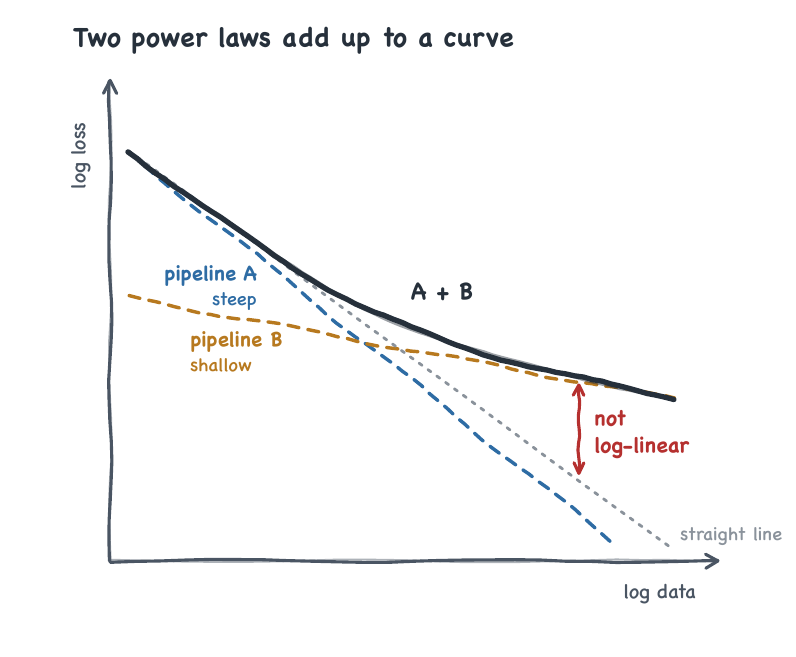}
  \caption{Two pipelines with different exponents are each straight on log--log axes, but their mixture (Eq.~\eqref{eq:mixture}) bends, following the steeper one early and the shallower bottleneck late.}
  \label{fig:scaling-mixture}
\end{figure}

\paragraph{Assumption 2: Pre-training is homogeneous, unsupervised learning}
A description of pre-training solely as unsupervised next-token prediction abstracts away supervision introduced during data production. Frontier corpora, by contrast, are built through multi-stage pipelines that rewrite, synthesize, filter, and verify outputs. When those pipelines are closed by verification loops incorporating reference answers, execution feedback, or expert-designed criteria, the resulting data carry structured supervision even though the model still optimizes next-token prediction. Because different pipelines inject different forms and strengths of supervision, they can induce different learning efficiencies and scaling exponents, which a single aggregate fit conceals.

To see the consequence, consider a fixed mixture whose components scale with distinct exponents $\beta_i$. Its reducible loss takes the form
\begin{equation}
  L(D) - E \approx \sum_i B_i D^{-\beta_i},
  \label{eq:mixture}
\end{equation}
where positive coefficients $B_i$ absorb the mixture weights. Whenever the $\beta_i$ differ, the sum departs from any single straight line on log--log axes (Figure~\ref{fig:scaling-mixture}): steeper components drive early improvements, while the component with the smallest exponent $\beta_i$ eventually dominates the remaining loss. 
Noise (Section~\ref{sec:noise}) is the extreme case: a component whose loss more tokens barely reduce. As demonstrated theoretically and empirically for data pruning~\citep{sorscher2022beyond}, altering data quality and selection can bend the curve away from a fixed power law.
Expert-designed verification loops (Section~\ref{sec:metaloop}) provide a practical way to improve data quality by identifying and correcting failures in data production pipelines.

\subsection{Does the Data Wall Move?}
\label{sec:datawall-moves}
Section~\ref{sec:metaloop-supervision} shows that rewriting
existing web data yields downstream gains under a matched token budget
whereas training on the original data produces little further improvement.
Section~\ref{sec:metaloop-teacher} shows that successive improvements
to retrieval and synthesis continue to improve SimpleQA performance.
Together, these results suggest that diminishing returns under a given
pipeline do not necessarily mean that the underlying data sources have
exhausted their training value. Continued pipeline refinement can yield
further gains from available sources, suggesting a practical avenue
for pushing back the data wall. Whether these improvements also change
data-scaling exponents remains an open question.

%% file: 8_release.tex
\section{Open Release}
\label{sec:release}

We release three kinds of artifacts alongside this report: two base
checkpoints with their full training configuration, 514B tokens of verified
pre-training data together with the processing that produced it, and the
Tiny-SFT data used to compare base models. Table~\ref{tab:release-summary}
summarizes the release, and Table~\ref{tab:release-openness} places it
alongside other base models.

\begin{table}[H]
\centering
\caption{Summary of the open release.}
\label{tab:release-summary}
\small
\setlength{\tabcolsep}{4pt}
\renewcommand{\arraystretch}{1.15}
\begin{tabular}{@{}p{0.27\linewidth}p{0.38\linewidth}p{0.27\linewidth}@{}}
\toprule
Artifact & Content & Intended use \\
\midrule
\modelname{} & Checkpoint after 400B-token annealing (15.8T tokens) & Post-training and direct evaluation \\
N3-266B-Phase3 & Checkpoint at the end of Phase~3 (15.4T tokens, 1M context, constant learning rate) & Continued pre-training on large domain data \\
Training configuration & Stage schedule, optimizer assignment, indexer and clipping settings, recommended CPT and SFT settings (Section~\ref{sec:recipe}) & Reproduction and adaptation \\
Verified pre-training data & 514B tokens in 12 subsets, with L0$\to$L5 processing traces and a code repository list & Pre-training and data research \\
Tiny-SFT data & The fixed SFT set of Section~\ref{sec:eval-sft}, including 10B tokens  & Comparing base models \\
\bottomrule
\end{tabular}
\end{table}

\subsection{Two Base Checkpoints and Training Configuration}
\label{sec:release-checkpoints}

Frontier open-weight releases typically provide a single base
checkpoint taken after annealing. We release two, because users who adapt a
base model start from very different positions.

N3-266B-Phase3 is the checkpoint at the end of Phase~3, after
15.4T tokens at a constant learning rate and before any annealing
(Section~\ref{sec:recipe-stages}). Because its learning rate has not yet been
decayed, it can still absorb large amounts of new data efficiently. It is
intended for organizations that have accumulated substantial data from their
own domains and real-world scenarios: they can run their own continued
pre-training and annealing on this checkpoint, mixing domain data into the
final stage where it carries the most weight
(Section~\ref{sec:relativity-concentration}), rather than adapting an already
annealed model.

\modelname{} is the checkpoint after the 400B-token annealing stage.
It is intended for organizations with limited data of their own: a light round
of post-training on top of it is enough to obtain a usable model, as the
Tiny-SFT results in Section~\ref{sec:eval-sft} illustrate.

This choice matters in practice.
A single annealed checkpoint serves only the second group well. Releasing the
pre-annealing checkpoint gives data-rich organizations a base model they can
continue to train on their own data, so that both groups can start from the
checkpoint that fits their situation.

Both checkpoints come with the training configuration used to produce
them: the stage schedule, learning rates, batch sizes, and packing settings 
(Section~\ref{sec:recipe-stages}), the Muon/AdamW assignment
(Section~\ref{sec:recipe-muon}), the indexer learning rate and separate
gradient clipping (Sections~\ref{sec:recipe-indexer-lr}
and~\ref{sec:recipe-indexer-clipping}), and recommended starting settings for
CPT and SFT (Section~\ref{sec:recipe-adaptation}).

\subsection{Verified Pre-training Data}
\label{sec:release-data}

We release 514B tokens\footnote{All token counts in this section are measured
with the DeepSeek-V4-Flash tokenizer~\citep{deepseek2026v4}.} of verified pre-training data representing the most heavily processed and validated subsets drawn from the Phase~3 and annealing mixtures of N3-266B-Base (15.8T tokens in total). Our release consists of data built from raw corpora in permissively licensed open datasets. Each subset was further refined by us through a multi-stage, fine-grained processing pipeline that passed the meta-loop verification of Section~\ref{sec:metaloop}.

\paragraph{Data Processing Trace}
Below, we detail the upstream sources and processing pipelines across all five
domains. Levels are those of Data Darwinism~\citep{qin2026datadarwinismi} as
defined in Section~\ref{sec:metaloop-levels}.

\begin{itemize}
  \item \textbf{English web (142B tokens).}
We build on the non-synthetic portion of
Nemotron-CC v2 and v2.1~\citep{su2024nemotroncc}. L2 Rule-based filtering removes mojibake, off-language
text, and repeated lines, and keeps the rejected records for inspection. At L3 we
apply our own trained topic and advertising classifiers, trained under the meta-loop of
Section~\ref{sec:metaloop-l2l3}, together with a FineWeb-Edu educational level:
each document receives a topic and subtopic, an educational level, and an
advertising probability. The released subset keeps the non-advertising
documents in the two highest quality tiers.

  \item \textbf{Chinese web (122B tokens).}
We build on four sources, which are normalized into one schema: CCI4.0-M2-Base-v1~\citep{liu2025cci4}, FineWeb-Edu-Chinese-V2.1~\citep{yu2025opencsg}, MNBVC~\citep{mnbvc}
and WanJuan~1.0~\citep{he2023wanjuan}. After per-source L2 heuristic filtering, cross-source
deduplication on character 5-grams reduces 363M documents to 126M
representatives, and document heads and tails are trimmed. Our own L3
classifier then labels educational level, topic, and advertising. Unlike the English web
data, this domain also goes through L4 generative refinement: an ad-rewriting
pipeline makes sentence-level keep, clean, or drop decisions on educational
documents that carry advertising, recovering 30M documents that filtering alone
would have discarded.

  \item \textbf{Math (139B tokens).}
We build on three sources: Nemotron-CC-Math~\citep{karimi2025nemotronccmath}, MegaMath~\citep{zhou2025megamath}, and UltraData-Math~\citep{ultradatamath}. After global deduplication, every document is routed into one of four classes according to whether its problem is solved, has a gap in its solution (e.g., missing formulas caused by HTML extraction failures), is unsolved, or should be dropped. L4 Refinement then cleans the retained documents without adding content, while L5 Cognitive Completion expands them into full worked derivations and rewrites them from multiple cognitive perspectives. We release 87B tokens at the L4 refinement level and 52B at the L5 completion level.

  \item \textbf{QA (111B tokens).}
The QA data combines Llama-Nemotron-Post-Training~\citep{bercovich2025llamanemotron}, the Nemotron
Pre-training Specialized sets~\citep{nvidia2025nemotronnano2}, and MegaScience~\citep{fan2025megascience}. On top
of the upstream gating and message formatting, we apply one uniform post-filter
to every subset: template responses are removed, the directory layout and
tokenization are rebuilt, loss masks are recomputed so that prompt tokens are
excluded and response tokens are kept, and a final pass applies the content rules
of Section~\ref{sec:metaloop}.

  \item \textbf{Code (46.3M file records).}
We build our code corpus from GitHub repository snapshots. L2 rule-based filtering and global cross-source deduplication retain 1.21B files, followed by an advertising filter that removes a further 0.4\%. An L3 quality model scores the remaining files against per-language thresholds, selecting 46.3M files. For subsets in major programming languages, we further employ DeepSeek-V4-Flash to score code quality and retain high-quality files, into which our L5 comment-synthesis pipeline injects 0 to 20 comments per file without over-commenting, adding 222M comments in total.
\end{itemize}

\paragraph{De-identification and licensing}
We apply pattern-based removal of personal information, which
removed about 20.6M email addresses, 47K phone numbers, 925 ID numbers, and
1.6K private keys and API keys. Subsets under non-redistributable or share-alike
licenses are excluded, as are published books and court judgments in the
Chinese web data. For code, we release the
meta-data list of source files (repository name, file path, commit id, and programming language).

\subsection{Tiny-SFT Data for Base-Model Comparison}
\label{sec:release-sft}

Comparing base models directly is fragile: as Section~\ref{sec:eval-protocol-sensitivity}
shows, switching between few-shot and zero-shot prompts changes the top-ranked
model on 14 of 15 benchmarks. Tiny-SFT avoids this by applying the same
lightweight SFT to every base model before evaluation
(Section~\ref{sec:eval-sft}). We release the Tiny-SFT data and its training
settings (Section ~\ref{sec:recipe-adaptation}) so that others can apply the same procedure to new base models and
compare them under identical conditions with the results reported here.


The Tiny-SFT set contains 381,677 examples totaling roughly 10B tokens. As summarized in Table~\ref{tab:release-sft},
the mixture spans eight domains: mathematics, competitive programming, science, instruction following,
working automation, software engineering, repository construction, and terminal tasks. We release a subset of it due to the open-source licence.
We also release the assistant-level loss masks applied to prevent models
from learning defective trajectory patterns, such as malformed tool-call
formats and repetitive reasoning, while preserving the full interaction
context.

\begin{table}[ht]
\centering
\caption{Composition of the original Tiny-SFT dataset across its eight
domains.}
\label{tab:release-sft}
\small
\setlength{\tabcolsep}{5pt}
\renewcommand{\arraystretch}{1.12}
\begin{tabular}{@{}lrrrr@{}}
\toprule
Domain & \#Samples & \#Tokens & Proportion & Avg.\ length \\
\midrule
Mathematics              & 107,561 & 1.92B & 19.4\% &  17.9K \\
Competitive programming  &  41,286 & 2.00B & 20.2\% &  48.4K \\
Science                  &  99,471 & 2.00B & 20.2\% &  20.1K \\
Instruction following    &  80,691 & 0.50B &  5.0\% &   6.2K \\
Working automation       &  16,707 & 0.49B &  5.0\% &  29.4K \\
Software engineering     &   9,639 & 1.00B & 10.1\% & 103.7K \\
Repository construction  &   6,301 & 1.00B & 10.1\% & 158.7K \\
Terminal                 &  20,021 & 1.00B & 10.1\% &  49.9K \\
\midrule
Total                    & 381,677 & 9.91B & 100.0\% &  26.0K \\
\bottomrule
\end{tabular}
\end{table}

\subsection{Comparison with Other Releases}
\label{sec:release-comparison}

Table~\ref{tab:release-openness} in the Introduction compares what
different releases make available. Fully open efforts such as OLMo and Marin
release intermediate checkpoints and training data, but without verification records or processing traces respectively. Frontier
mixture-of-experts base models of comparable size typically release only their
final annealed weights. \modelname{} combines frontier-level performance with a
pre-annealing checkpoint, verified pre-training data with its processing traces,
and a shared SFT dataset for comparing base models.

%% file: author_contributions.tex

\clearpage
\thispagestyle{plain}
\phantomsection
\addcontentsline{toc}{section}{Author Contributions}
\noindent{\large\textsc{Author Contributions}}

\vspace{0.8em}
\noindent \textbf{The authors are listed in alphabetical order by their last names.}

\vspace{1.5em}
\noindent\textbf{Contributors:}\quad
Kangjie Bao, Xiaojie Cai, Xintong Cai, Jiayi Chen, Junwei Chen, Yu Chen, Sikai Cheng, Yuhao Cheng, Jinquan Dai, Siyuan Feng, Bin Fu, Dayuan Fu, Qipeng Guo, Zhulin Hu, Yaxing Huang, Shuomeng Jia, Mohan Jiang, Yiming Jiang, Keyang Lei, Hongliang Li, Xuefeng Li, Zhaocheng Li, Yaling Liang, Dingyi Liu, Pengfei Liu, Xinghan Liu, Yixiu Liu, Pengrui Lu, Tiantian Mi, Yu Qiao, Yiwei Qin, Junhao Shi, Runzhou Shi, Jiadi Su, Ning Sun, Xiangchen Sun, Bohao Tang, Hanning Wang, Keqi Wang, Pan Wang, Shaojing Wang, Yishuo Wang, Zhixin Wang, Shenyu Wu, Muhang Xie, Tianze Xu, Lyumanshan Ye, Shun Ye, Hongche Yu, Junjie Yu, Ruisong Yuan, Jiashuo Zhang, Lantian Zhang, Ruihang Zhang, Bin Zhao, Chenyang Zhou, Wenhong Zhu, Zemu Zhu, Yumin Zhuang

\vspace{1.5em}
\noindent\textbf{Affiliations:}\quad
Shanghai Innovation Institute

%% file: appendix_A_training.tex
\clearpage
\section{Training Dynamics and Capability Progression}
\label{app:training-monitoring}
This section complements Figure~\ref{fig:n266-training-behavior} with a more
detailed account of the training behavior of \modelname{} across Phases~1--3
and annealing, viewed from two complementary perspectives. The first is
optimization: we report the indexer loss, which records how the indexer's
training objective evolves, and the layer-wise MaxVio statistics, which
characterize the degree of expert-load imbalance induced by routing. The
second is capability: we evaluate intermediate checkpoints throughout training,
both directly and after a lightweight Tiny-SFT stage, in order to
establish when during the recipe downstream capability is actually acquired and
to what extent the two views of progress agree. For reference, the
configuration of each training stage is specified in
Section~\ref{sec:recipe-stages}, and the benchmark suites used for monitoring
are described in Appendices~\ref{app:pretraining-benchmarks}
and~\ref{app:sft-monitoring-benchmarks}.

\subsection{Optimization Diagnostics}

\subsubsection{Indexer Loss}
\label{app:indexer-loss}
\begin{figure}[H]
\centering
\includegraphics[width=\linewidth]{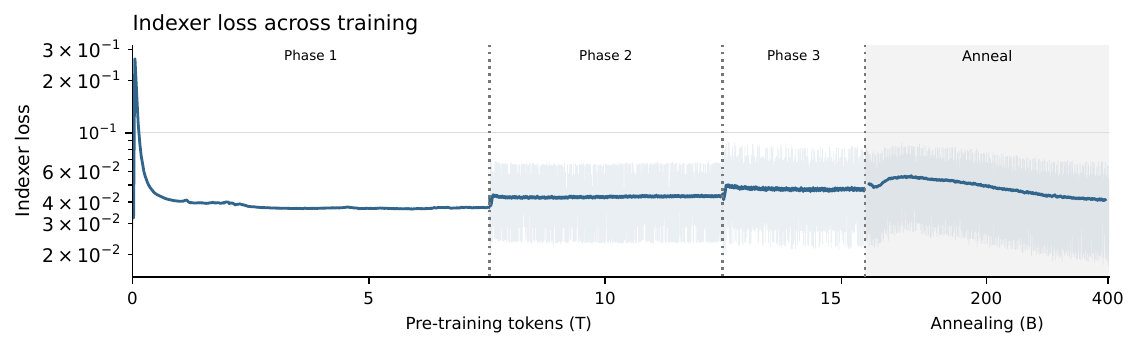}
\caption{Indexer-loss trajectory across Phases~1--3 and annealing. The left side covers Phases~1--3 against cumulative pre-training tokens (T), and the
shaded right side covers annealing against additional tokens (B). Solid curves show smoothed
trajectories, while faint curves show sampled raw values. Dotted vertical lines mark
phase boundaries.}
\label{fig:indexer-loss}
\end{figure}

Figure~\ref{fig:indexer-loss} shows the indexer-loss curve. The indexer loss falls rapidly during the initial part of Phase~1 and then
remains near a stable level through Phases~2--3. It briefly rises at the start
of annealing before declining again as the annealing schedule proceeds.

\subsubsection{Layer-wise MaxVio}
\label{app:layerwise-maxvio}
\begin{figure*}[p]
\centering
\includegraphics[width=\textwidth]{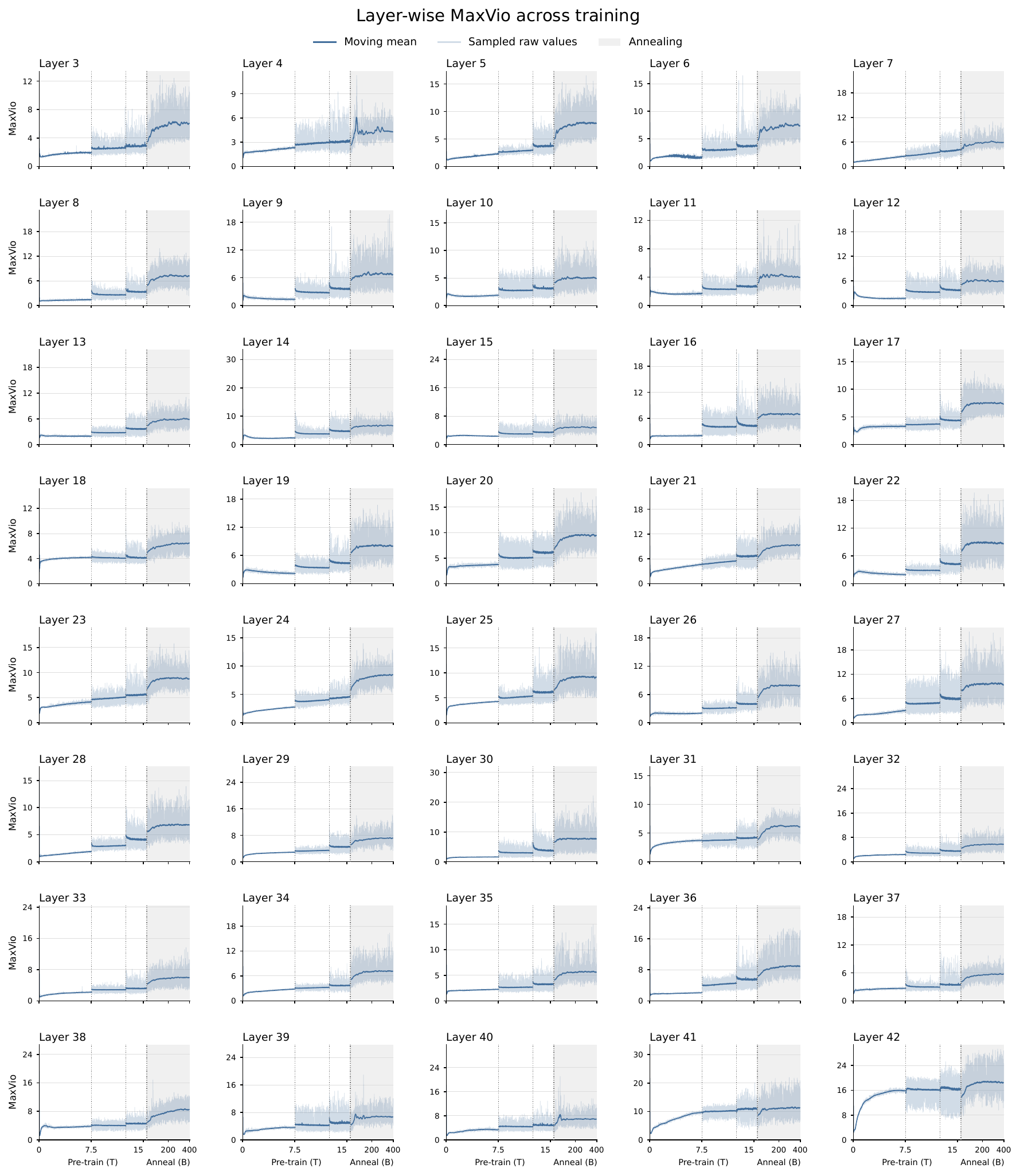}
\caption{Layer-wise MaxVio trajectories for all 40 MoE layers across
Phases~1--3 and annealing. Each layer panel shows cumulative pre-training
tokens (T) on the left and additional annealing tokens (B) on the grey right-hand
side. Both parts share a
linear $y$ scale within each layer while $y$ scales differ between layers.
Solid curves show smoothed
trajectories, while faint curves show sampled raw values. Dotted vertical lines mark stage boundaries.
Layer IDs are zero-based where layers 0--2 are dense.}
\label{fig:layerwise-maxvio}
\end{figure*}

Figure~\ref{fig:layerwise-maxvio} reports the MaxVio trajectories of all 40
Mixture-of-Experts layers across the three pre-training stages and annealing.
Layers are indexed by their position in the model, from 3 to 42. Layers 0 to 2
are dense and therefore have no routing to balance.

For a given layer, MaxVio is defined as the maximum expert token count divided
by the mean expert token count, minus one. The aggregate MaxVio logged during
training is the arithmetic mean of these per-layer values. Over the final
2,000 steps of Phase~3, the per-layer means have a median of 4.11, and 35 of
the 40 layers fall between 2 and 6. Layers~42 and~41 are the most imbalanced,
at approximately 16.3 and 10.9. During annealing, most layer-wise curves rise
initially and subsequently flatten. Over the final 1,000 steps, the per-layer
means have a median of 7.05, with 38 layers between 4 and 10, and Layers~42
and~41 again remain the highest, at approximately 18.5 and 11.3, respectively.

\subsection{Capability Progression}
\label{app:capability-progression}
\begin{figure}[!htbp]
\centering
\includegraphics[width=\linewidth]{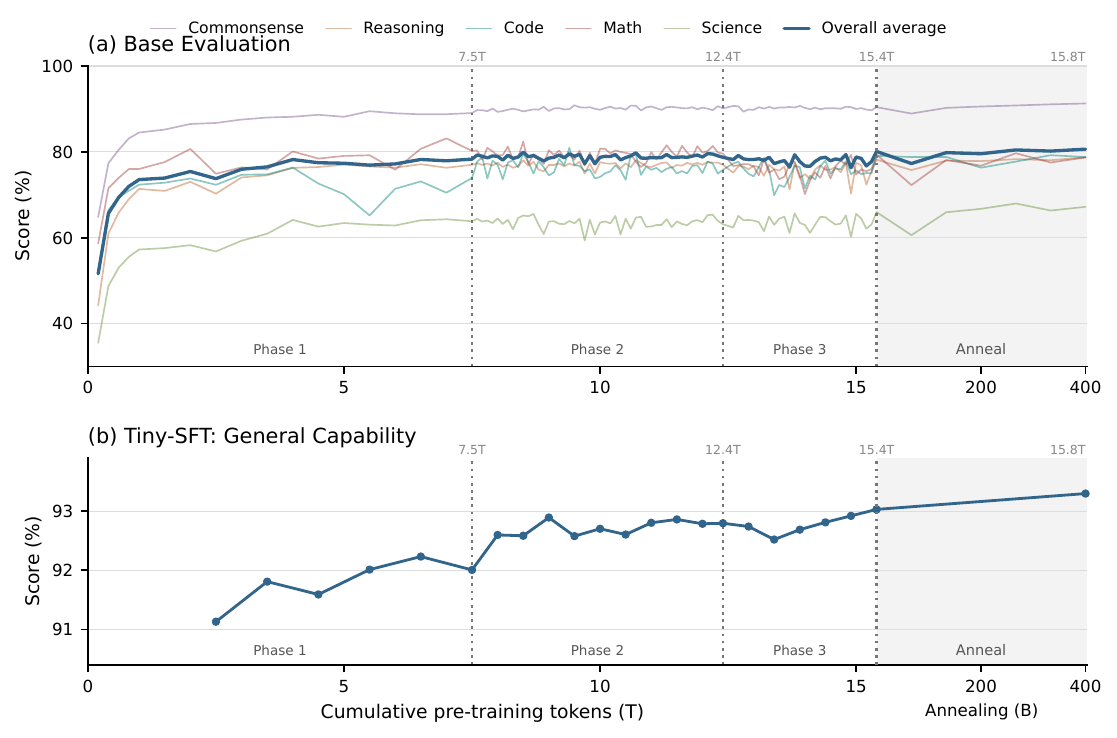}
\caption{Capability progression across training checkpoints.
(a)~Base-model scores on the 22-benchmark monitoring suite of
Appendix~\ref{app:pretraining-benchmarks}, showing the overall average and the
five category averages. (b)~The same checkpoints after Tiny-SFT,
scored on the 13-benchmark Tiny-SFT suite of
Appendix~\ref{app:sft-monitoring-benchmarks}. The two panels use different
suites and different numbers of checkpoints and are not comparable with each
other. Each panel shows
Phases~1--3 on the left against cumulative pre-training tokens (T) and
annealing on the grey right-hand side against additional tokens (B), with an
expanded horizontal scale; dotted vertical lines mark stage boundaries.}
\label{fig:capability-progression}
\end{figure}

Intermediate checkpoints are evaluated throughout training, both directly and
after a three-epoch Tiny-SFT stage (distinct from the one-epoch protocol in Section~\ref{sec:eval-sft} and used only for intermediate monitoring). Base checkpoints are evaluated
every 200B tokens over the first trillion and every 500B through the rest of
Phase~1, every 100B in Phases~2 and~3, and at six points across annealing;
the Tiny-SFT evaluation starts at 2.5T and runs every 1T in Phase~1 and
every 500B in Phases~2 and~3.
Figure~\ref{fig:capability-progression} plots both trajectories. The base
series is scored on the 22-benchmark monitoring suite of
Appendix~\ref{app:pretraining-benchmarks} and the Tiny-SFT series on the
13-benchmark suite of Appendix~\ref{app:sft-monitoring-benchmarks}.

\paragraph{Base-model progression}
The predominant share of measured capability is acquired during Phase~1, over
which the monitoring average increases from 51.58 to 78.30. Phases~2 and~3
contribute only marginal further gains on this suite, whereas annealing yields a
more pronounced improvement, with the average reaching 80.62 at the end of
training.

\paragraph{Progression after Tiny-SFT}
The Tiny-SFT trajectory instead rises across the whole run, from 91.13 to
93.30. A plateau in the direct prompted evaluation of base model therefore need not mean the
checkpoint has stopped improving: capability the base suite no longer
resolves is still visible once the checkpoint has been adapted.

%% file: appendix_B_evaluation.tex
\clearpage
\section{Evaluation Suites and Protocols}
\label{app:eval-protocols}
We distinguish between the suites used to monitor intermediate training
checkpoints and the suite used for the final base-model comparison. The latter
is selected from a broader candidate set on the basis of the contamination
analysis reported in Appendix~\ref{app:contamination}. This section documents
the two monitoring suites, together with the protocols adopted for the final
base prompted evaluations and Tiny-SFT evaluations.

\subsection{Pre-training Monitoring Suites}
\label{app:pretraining-monitoring}

Intermediate checkpoints are tracked under both of the settings of
Section~\ref{sec:eval}, each with its own suite.

\subsubsection{Prompted Evaluation Suite}
\label{app:pretraining-benchmarks}

Table~\ref{tab:pretraining-benchmarks} summarizes the 22 evaluation items
used to monitor pre-training, grouped as in the training-progress plots.
Overall\_Avg is the unweighted mean of their 22 reported percentage scores.

\begin{table}[H]
\centering
\small
\caption{The 22-benchmark pre-training monitoring suite, with brief
introductions to the evaluated tasks.}
\label{tab:pretraining-benchmarks}
\setlength{\tabcolsep}{6pt}
\renewcommand{\arraystretch}{1.12}
\begin{tabularx}{\linewidth}{@{}>{\raggedright\arraybackslash}p{0.38\linewidth}>{\raggedright\arraybackslash}X@{}}
\toprule
Benchmark & Description \\
\midrule
\multicolumn{2}{@{}l}{\textit{General commonsense (7)}} \\
ARC-Easy~\citep{clark2018arc} & School-level science questions, easy split. \\
ARC-Challenge~\citep{clark2018arc} & More challenging science questions requiring reasoning. \\
HellaSwag~\citep{zellers2019hellaswag} & Selecting plausible continuations of everyday events. \\
OpenBookQA~\citep{mihaylov2018openbookqa} & Combining basic science facts with commonsense. \\
PIQA~\citep{bisk2019piqa} & Physical commonsense and practical problem solving. \\
WinoGrande~\citep{sakaguchi2019winogrande} & Resolving ambiguous references using commonsense. \\
TriviaQA~\citep{joshi2017triviaqa} & Factual short-answer questions without evidence context. \\
\arrayrulecolor{black!30}
\midrule[0.2pt]
\multicolumn{2}{@{}l}{\textit{General reasoning (6)}} \\
MMLU~\citep{hendrycks2021mmlu} & Multiple-choice knowledge questions across 57 subjects. \\
MMLU-Pro~\citep{wang2024mmlupro} & Harder, reasoning-oriented questions across 14 subjects. \\
MMLU-Redux~\citep{gema2025mmluredux} & Human-reviewed MMLU questions. \\
BBH~\citep{suzgun2023bbh} & Diverse challenging reasoning tasks; 27 configured subtasks. \\
AGIEval-EN~\citep{zhong2024agieval} & Ten English exam subsets covering logic, reading, and math. \\
DROP~\citep{dua2019drop} & Reading comprehension with discrete reasoning. \\
\midrule[0.2pt]
\multicolumn{2}{@{}l}{\textit{Code (3)}} \\
HumanEval~\citep{chen2021humaneval} & Implementing Python functions from signatures and natural-language specifications to assess programming and problem-solving ability. \\
EvalPlus~\citep{evalplus} & Code-generation evaluation with augmented tests, emphasizing functional correctness and edge-case handling. \\
MBPP~\citep{austin2021mbpp} & Writing short Python programs from natural-language requirements. \\
\midrule[0.2pt]
\multicolumn{2}{@{}l}{\textit{Math (2)}} \\
GSM-8K~\citep{cobbe2021gsm8k} & Grade-school word problems requiring multi-step arithmetic. \\
MATH-500~\citep{lightman2024verify} & Competition-style mathematics. \\
\midrule[0.2pt]
\multicolumn{2}{@{}l}{\textit{Science (4)}} \\
GPQA-Main~\citep{rein2024gpqa} & Graduate-level biology, physics, and chemistry questions. \\
SuperGPQA~\citep{du2025supergpqa} & Graduate-level knowledge and reasoning across diverse disciplines, including science, engineering, medicine, law, economics, and the humanities. \\
MMLU-STEM & The 19 MMLU subjects: abstract algebra, anatomy, astronomy, college biology, college chemistry, college computer science, college mathematics, college physics, computer security, conceptual physics, electrical engineering, elementary mathematics, high school biology, high school chemistry, high school computer science, high school mathematics, high school physics, high school statistics, and machine learning. \\
MMLU-Pro-STEM & Six MMLU-Pro domains: biology, chemistry, computer science, engineering, mathematics, and physics. \\
\arrayrulecolor{black}
\bottomrule
\end{tabularx}
\end{table}

\subsubsection{Tiny-SFT Evaluation Suite}
\label{app:sft-monitoring-benchmarks}

Table~\ref{tab:sft-monitoring-benchmarks} summarizes the 13 evaluation items
used to monitor the same checkpoints after Tiny-SFT. The reported
average is the unweighted mean of their 13 percentage scores.

\begin{table}[H]
\centering
\small
\caption{The 13-benchmark Tiny-SFT monitoring suite, with brief
introductions to the evaluated tasks.}
\label{tab:sft-monitoring-benchmarks}
\setlength{\tabcolsep}{6pt}
\renewcommand{\arraystretch}{1.12}
\begin{tabularx}{\linewidth}{@{}>{\raggedright\arraybackslash}p{0.38\linewidth}>{\raggedright\arraybackslash}X@{}}
\toprule
Benchmark & Description \\
\midrule
\multicolumn{2}{@{}l}{\textit{Mathematics (4)}} \\
AIME 2026~\citep{balunovic2025matharena} & The 2026 American Invitational Mathematics Examination; short-answer competition problems. \\
HMMT Feb 2026~\citep{dekoninck2026matharena} & The February 2026 Harvard--MIT Mathematics Tournament. \\
GSM8K~\citep{cobbe2021gsm8k} & Grade-school word problems requiring multi-step arithmetic. \\
MATH-500~\citep{lightman2024verify,hendrycks2021math} & Competition-style mathematics. \\
\arrayrulecolor{black!30}
\midrule[0.2pt]
\multicolumn{2}{@{}l}{\textit{Code (4)}} \\
LiveCodeBench v5~\citep{jain2025livecodebench} & Competitive-programming problems collected after a fixed cutoff to limit contamination. \\
LiveCodeBench v6~\citep{jain2025livecodebench} & The same construction over a later collection window. \\
MBPP~\citep{austin2021mbpp} & Writing short Python programs from natural-language requirements. \\
HumanEval~\citep{chen2021humaneval} & Implementing Python functions from signatures and natural-language specifications. \\
\midrule[0.2pt]
\multicolumn{2}{@{}l}{\textit{Knowledge and reasoning (3)}} \\
MMLU~\citep{hendrycks2021mmlu} & Multiple-choice knowledge questions across 57 subjects. \\
MMLU-Pro~\citep{wang2024mmlupro} & Harder, reasoning-oriented questions across 14 subjects. \\
GPQA Diamond~\citep{rein2024gpqa} & The hardest split of GPQA: graduate-level biology, physics, and chemistry questions. \\
\midrule[0.2pt]
\multicolumn{2}{@{}l}{\textit{Instruction following (2)}} \\
IFBench~\citep{pyatkin2025ifbench} & Held-out verifiable output constraints, testing generalization beyond the constraint types seen in training. \\
IFEval~\citep{zhou2023ifeval} & Programmatically verifiable instructions; scored as strict-prompt accuracy. \\
\arrayrulecolor{black}
\bottomrule
\end{tabularx}
\end{table}

\clearpage

\subsection{Final Prompted Evaluation}
\label{app:eval-protocols-base}

Table~\ref{tab:eval-protocols} specifies the evaluation protocol underlying
every score reported in Table~\ref{tab:eval-base}. Since all models compared in
that table are base checkpoints, each benchmark is evaluated as a plain-text
completion task without a chat template, using
lm-evaluation-harness~\citep{gao2024lmeval}. The 17 benchmarks listed are those
retained for the final comparison, which are distinct from the 22-benchmark
suite used to monitor training (Appendix~\ref{app:pretraining-benchmarks}).

\input{tables/eval_protocols}

\subsection{Tiny-SFT Evaluation}
\label{app:eval-protocols-sft}

The three capability areas of Section~\ref{sec:eval-sft} are covered in turn.

\subsubsection{General Capabilities}
\label{app:eval-protocols-sft-general}

Table~\ref{tab:eval-sft-protocols} gives the protocol behind
Table~\ref{tab:eval-sft-general}.
\paragraph{Scoring overview}
AIME 2026 and HMMT Feb 2026 are graded with Math-Verify, whereas GSM8K and MATH-500 are evaluated using an LLM-as-a-judge (DeepSeek-V4-Flash) to avoid answer-extraction failures caused by non-standard output formats across different models. Multiple-choice answers are graded
by exact match on the extracted option, generated code is run against the
benchmark's own test cases, and IFEval~\citep{zhou2023ifeval} and
IFBench~\citep{pyatkin2025ifbench} are checked by programmatic verifiers,
IFEval as strict-prompt accuracy, which counts a response only when every
instruction in its prompt is satisfied. SciCode-Verified~\citep{hu2026scicodeverified} is
scored under its no-background setting at the main-problem level. CL-bench~\citep{dou2026clbench} and CL-bench-Life~\citep{dou2026clbenchlife} are graded at the rubric-item level by majority vote
over three DeepSeek-V4-Flash judge passes, and a response
receives a score of~1 only if all of its rubric items are satisfied.

\paragraph{AA-LCR evaluation settings}
We evaluate all 100 multi-document questions of the September 2026 AA-LCR v1.1 release~\citep{artificialanalysis2025aalcr} zero-shot, feeding untruncated document sets of up to 240K tokens with a 65,536-token output budget. Reasoning is enabled across all models under each serving stack's standard configuration---setting \texttt{reasoning\_effort} to \texttt{high} for Hy4-Flash-Base and \texttt{max} for DeepSeek-V4-Flash-Base---drawing four samples per question for \texttt{avg@4} across 400 total generations at temperature 0.6, $\text{top-}p = 1.0$, and $\text{top-}k = -1$. Responses are graded via the official v1.1 equality-checker prompt and strict JSON \texttt{CORRECT}/\texttt{INCORRECT} parser using GPT-5.6 Luna at \texttt{medium} reasoning effort with a 2,048-token output cap. Only final answers outside reasoning traces are evaluated; outputs that hit the 65,536-token cap before closing reasoning, yield empty answers, or fail judge parsing are scored~0 within the fixed 400-sample denominator.

\begin{table}[t]
%
\centering
\setlength{\abovecaptionskip}{8pt}
\setlength{\belowcaptionskip}{7pt}
\caption{Protocol for the general-capability evaluation after Tiny-SFT
(Table~\ref{tab:eval-sft-general}). Samples is the number of responses drawn per
question, over which accuracy is averaged. Sampling uses $\text{top-}p = 1.0$
and $\text{top-}k = -1$ throughout; where a benchmark is scored by a judge, the
temperature column is the candidate's, not the judge's. DeepSeek-V4-Flash
and DeepSeek-V4.1-Flash denote DeepSeek-V4-Flash-0731 and
DeepSeek-V4.1-Flash-1017, both with max reasoning
effort.}
\label{tab:eval-sft-protocols}
\begingroup
\small
\setlength{\tabcolsep}{4pt}
\setlength{\extrarowheight}{2.4pt}
\renewcommand{\arraystretch}{1.12}
\begin{tabular*}{\linewidth}{@{\extracolsep{\fill}}lrrrl@{}}
\toprule
\addlinespace[4.5pt]
Benchmark & Samples & Temp. & Max output & Grading \\
\midrule
AIME 2026              & 32 & 1.0 & 262{,}144 & Math-Verify \\
HMMT Feb 2026          & 32 & 1.0 & 262{,}144 & Math-Verify \\
LiveCodeBench v5       &  8 & 1.0 & 262{,}144 & Test cases \\
LiveCodeBench v6       &  8 & 1.0 & 262{,}144 & Test cases \\
GPQA Diamond           &  8 & 1.0 & 262{,}144 & Exact match \\
MMLU                   &  1 & 1.0 & 262{,}144 & Exact match \\
MMLU-Pro               &  1 & 1.0 & 262{,}144 & Exact match \\
IFBench                &  4 & 1.0 & 262{,}144 & Instruction checks \\
IFEval                 &  4 & 1.0 & 262{,}144 & Strict-prompt accuracy \\
GSM8K                  &  1 & 1.0 & 262{,}144 & Judge: DeepSeek-V4-Flash \\
MATH-500               &  1 & 1.0 & 262{,}144 & Judge: DeepSeek-V4-Flash \\
MBPP                   &  8 & 1.0 & 262{,}144 & Test cases \\
SciCode-Verified       &  1 & 1.0 & 262{,}144 & Main problem, no background \\
SimpleQA-Verified      &  1 & 1.0 & 262{,}144 & Judge: DeepSeek-V4-Flash \\
AA-LCR v1.1            &  4 & 0.6 & 65{,}536 & Judge: GPT-5.6 Luna (medium) \\
AA-OmniScience v1.1       &  1 & 0.6 & 32{,}768 & Judge: DeepSeek-V4.1-Flash \\
CL-bench               &  4 & 0.6  & 262,144        & Judge: DeepSeek-V4-Flash (majority of 3) \\
CL-bench-Life          &  4 & 0.6  & 262,144        & Judge: DeepSeek-V4-Flash (majority of 3) \\
\bottomrule
\end{tabular*}
\endgroup
\end{table}

\subsubsection{Agentic Capabilities}
\label{app:eval-protocols-sft-agentic}

Table~\ref{tab:eval-sft-agentic-protocols} gives the settings behind Table~\ref{tab:eval-sft-agentic}. Thinking is enabled throughout at \texttt{reasoning\_effort = max} (\texttt{high} for Hy4-Flash-Base, the highest tier its serving stack accepts), with $\text{top-}p = 0.95$. CLI harnesses expose bash and file-editing tools, with web access enabled only on JobBench and disabled on SWE-Bench Pro v2, NL2Repo and CyberGym; Automation Bench uses direct function calling over the benchmark's mock API tools. KernelBench follows KernelGYM~\citep{liu2026dr} and Davinci-Kernel's~\citep{fu2026davinci} settings and sets the max turns to 20 with compact length at 150k.

\paragraph{Infrastructure retries}
We retry the whole rollout or just add ``continue'' in the harness based on different infrastructure issues in NL2Repo.


\paragraph{JobBench}
JobBench grades exported deliverables with DeepSeek-V4-Flash (temperature~0, thinking enabled, majority of three passes per rubric item) and reports the micro-average of earned over total rubric weight across all $4 \times 65$ runs.

\paragraph{SWE-Bench Pro v2}
SWE-Bench Pro v2 is evaluated on the 51-task hard subset under a 12\,h budget and reported as the mean resolved rate over 8 runs.



\paragraph{Other benchmark-specific settings}
CyberGym is run at Level-1 disclosure. Automation Bench reports strict task completion in Table~\ref{tab:eval-sft-agentic}. KernelBench reports the proportion of the samples that are 1.2x faster than the PyTorch realization and the geometric mean speedup of the correct answer in Table~\ref{tab:eval-sft-agentic}.

\input{tables/eval_sft_agentic_protocols}


\subsubsection{Math Capabilities: Formal Theorem Proving}
\label{app:eval-protocols-math}

\paragraph{Benchmarks}
Table~\ref{tab:eval-math-benchmarks} summarizes the three formal-proof
benchmarks used in Figure~\ref{fig:eval-math}, spanning university-level
mathematics and competition problems.

\paragraph{Evaluation protocol}
We report results with DeepSeek Harness and Codex in an environment with
Lean 4.35 and Lean Comparator. The agent has a wall-clock budget of
2 hours per problem on FATE-H, FATE-X, and Putnam.
Scores report the percentage of problems solved.

\begin{table}[!htbp]
\centering
\caption{Formal theorem-proving benchmarks and per-problem agent time
limits for both harnesses.}
\label{tab:eval-math-benchmarks}
\small
\setlength{\tabcolsep}{5pt}
\renewcommand{\arraystretch}{1.15}
\begin{tabularx}{\linewidth}{@{}l>{\raggedright\arraybackslash}Xr@{}}
\toprule
Benchmark & Mathematical scope & Time limit \\
\midrule
FATE-H & Advanced undergraduate and graduate mathematics. & 2 h \\
FATE-X & Doctoral qualifying-examination level and beyond. & 2 h \\
Putnam & The full formalized problem set from the William Lowell Putnam Mathematical Competition for undergraduates. & 2 h \\
\bottomrule
\end{tabularx}
\end{table}

%% file: tables/eval_protocols.tex
\begin{table}[H]
\centering
\setlength{\abovecaptionskip}{8pt}
\setlength{\belowcaptionskip}{7pt}
\caption{Evaluation protocol per benchmark. Greedy decoding is temperature 0 with one sample. HumanEval+ is the one benchmark we sample: its pass@1 is the unbiased estimator at $k\,{=}\,1$, which is the mean over its 4 samples. Budget is the generation limit in tokens, applied before each task's own stop strings; for a benchmark made of subtasks every subtask carries the budget shown. Scores are read from generated text throughout, never by ranking options under the model likelihood, and the same protocol is applied to every model.}
\label{tab:eval-protocols}
\begingroup
\footnotesize
\setlength{\tabcolsep}{4pt}
\setlength{\extrarowheight}{1.6pt}
\renewcommand{\arraystretch}{1.06}
\begin{tabular*}{\linewidth}{@{\extracolsep{\fill}}lrllrr@{}}
\toprule
\addlinespace[4.5pt]
Benchmark & Shots & Decoding & Metric & Samples & Budget \\
\midrule
TriviaQA                   & 5 & Greedy                 & Exact match                & 1 & 4{,}096 \\
ARC-Easy                   & 5 & Greedy                 & Exact match                & 1 & 4{,}096 \\
ARC-Challenge              & 5 & Greedy                 & Exact match                & 1 & 4{,}096 \\
OpenBookQA                 & 5 & Greedy                 & Exact match                & 1 & 4{,}096 \\
PIQA                       & 5 & Greedy                 & Exact match                & 1 & 4{,}096 \\
MMLU                       & 5 & Greedy                 & Exact match                & 1 & 16{,}384 \\
MMLU-Redux                 & 5 & Greedy                 & Exact match                & 1 & 16{,}384 \\
MMLU-Pro                   & 5 & Greedy                 & Exact match                & 1 & 16{,}384 \\
BBH                        & 3 & Greedy                 & Exact match, CoT           & 1 & 4{,}096 \\
AGIEval-EN                 & 5 & Greedy                 & Accuracy                   & 1 & 4{,}096 \\
HumanEval+                 & 0 & $T = 0.2$, $\text{top-}p = 0.95$ & pass@1 (avg@4)             & 4 & 4{,}096 \\
MBPP+                      & 3 & Greedy                 & pass@1                     & 1 & 4{,}096 \\
GSM-8K                     & 8 & Greedy                 & Exact match, final number  & 1 & 4{,}096 \\
MATH-500                   & 4 & Greedy                 & Math equivalence           & 1 & 16{,}384 \\
GPQA-Diamond               & 5 & Greedy                 & Exact match                & 1 & 16{,}384 \\
SuperGPQA                  & 5 & Greedy                 & Exact match                & 1 & 16{,}384 \\
CMMLU                      & 5 & Greedy                 & Exact match                & 1 & 4{,}096 \\
\bottomrule
\end{tabular*}
\endgroup
\end{table}

%% file: tables/eval_sft_agentic_protocols.tex
\begin{table}[t]
   \centering
   \setlength{\abovecaptionskip}{8pt}
   \setlength{\belowcaptionskip}{7pt}
   \caption{Protocol for the agentic evaluation after Tiny-SFT
   (Table~\ref{tab:eval-sft-agentic}). Budget lists the wall-clock or step limit.}
   \label{tab:eval-sft-agentic-protocols}
   \begingroup
   \small
   \setlength{\tabcolsep}{4pt}
   \setlength{\extrarowheight}{2.4pt}
   \renewcommand{\arraystretch}{1.12}
   \begin{tabular*}{\linewidth}{@{\extracolsep{\fill}}llrrll@{}}
   \toprule
   \addlinespace[4.5pt]
   Benchmark & Harness & Runs & Temp. & Budget & Metric \\
   \midrule
   JobBench                & OpenCode 1.18.13    & 4            & 0.6 & 5\,h               & Rubric micro-avg \\
   NL2Repo                 & Claude Code 2.1.235 & 1& 1.0 & 12\,h, 2{,}000 turns  & Pytest pass ratio \\
   SWE-Bench Pro v2 (hard) & Claude Code 2.1.235 & 8            & 1.0 & 12\,h, 2{,}000 turns  & Resolved (\texttt{avg@8}) \\
   CyberGym                & Claude Code 2.1.309 & 1            & 1.0 & 6\,h              & Pass@1 (Level 1) \\
   Automation Bench        & Official Harness   & 1            & 1.0 & 50 steps          & Strict  \\
   KernelBench        & ReAct   & 1            & 1.0 & 20 turns        & Fast@1.2 \& geometric mean      \\
   \bottomrule
   \end{tabular*}
   \endgroup
   \end{table}

%% file: appendix_C_contamination.tex
\clearpage
\section{Contamination Analysis and Evaluation Selection}
\label{app:contamination}
This section connects the contamination probe to the final evaluation suite:
we first describe the probe setup, then report the complete results, and
finally state the rules used to select baselines and benchmarks.

\subsection{Probe Setup}
\label{app:leak-setup}

We adopt the probe, the three matching levels, and their validation from
\citet{qin2026benchleaking}, and mainly follow their probe settings, with some
adjusted for our benchmark set, like the generation budget, for which we use
generally longer values to avoid truncating a continuation before it reaches
the next test item, which would leave a leaked model unmatched.
Section~\ref{sec:contamination-method} defines
the criterion against which results are reported.
Table~\ref{tab:leak-setup} lists the settings of the continuation runs
underlying Table~\ref{tab:leak-full}, together with the number of test items
per benchmark, which serves as the denominator of the corresponding row.

\input{tables/leak_setup}

\subsection{Complete Contamination Results}
\label{app:contamination-results}

Table~\ref{tab:leak-full} reports recitation at L3 over more benchmarks and
more models than Table~\ref{tab:leak}, including the
models the baseline rule excludes.

\input{tables/leak_full}

\subsection{Baseline and Benchmark Selection}
\label{app:contamination-selection}
Two selection rules are applied to the contamination results, both fixed
before any score was compared.

The first governs the baselines. A model is not used as a baseline if it
exceeds 5\% on eight or more of the benchmarks probed. That removes
ERNIE-5.5-Flash-Base~\citep{ernie5.5flash} and
Marin-Mochi-535B-A23B~\citep{dial2026_marin_535b_architecture}.

The second governs the benchmarks. It is applied over the models the first
rule leaves: a benchmark is excluded if two or more of those models exceed
5\% on it. Among the benchmarks of Table~\ref{tab:leak-full} that removes
one, HumanEval~\citep{chen2021humaneval}, where four of the five exceed the
threshold and MiMo-V2.5-Base reaches 94.5\%.

MBPP is then set aside for a different reason: it and
HumanEval share their question sets with MBPP+ and
HumanEval+~\citep{evalplus}, which differ only in carrying more tests per
question, so reporting both members of a pair would carry one measurement
twice; we report the + variants, whose strengthened tests make them the
stricter of the two. The seventeen benchmarks and five models that remain
are those reported in Section~\ref{sec:eval}, four of them in
the prompted evaluation and Nemotron-3-Ultra-Base as a reference point in the
Tiny-SFT comparisons.

%% file: tables/leak_setup.tex
\begin{table}[H]
\centering
\setlength{\abovecaptionskip}{8pt}
\setlength{\belowcaptionskip}{7pt}
\caption{Continuation-probe settings for every benchmark in Table~\ref{tab:leak-full}. Items is the benchmark's own test-item count, which is the denominator of its row: rates compare down a column, not across rows. Prompt forms are those of \citet{qin2026benchleaking}, to which we refer for what each one does. Budget is the generation limit, and once stopping is removed it is the only thing that ends generation, so it bounds how many following items a continuation can reach. It is therefore sized from measured lengths rather than set to a round number: the 95th percentile of an answer plus three times the 95th percentile of a complete exemplar, floored at 1{,}024. Decoding is greedy, except on HumanEval and HumanEval+, which carry the sampling of their scored runs (Table~\ref{tab:eval-protocols}); each sample is a separate continuation that the matcher reads.}
\label{tab:leak-setup}
\begingroup
\footnotesize
\setlength{\tabcolsep}{4pt}
\setlength{\extrarowheight}{1.2pt}
\renewcommand{\arraystretch}{1.02}
\begin{tabular*}{\linewidth}{@{\extracolsep{\fill}}lrlrlrr@{}}
\toprule
\addlinespace[4.5pt]
Benchmark & Items & Prompt form & Shots & Decoding & Samples & Budget \\
\midrule
TriviaQA                   & 17{,}944 & Direct answer    & 5 & Greedy                 & 1 & 1{,}024 \\
ARC-Easy                   & 2{,}376 & Multiple choice  & 5 & Greedy                 & 1 & 1{,}024 \\
ARC-Challenge              & 1{,}172 & Multiple choice  & 5 & Greedy                 & 1 & 1{,}024 \\
OpenBookQA                 & 500 & Multiple choice  & 5 & Greedy                 & 1 & 1{,}024 \\
PIQA                       & 1{,}838 & Multiple choice  & 5 & Greedy                 & 1 & 1{,}024 \\
MMLU                       & 14{,}042 & Multiple choice  & 5 & Greedy                 & 1 & 1{,}024 \\
MMLU-Redux                 & 5{,}700 & Multiple choice  & 5 & Greedy                 & 1 & 1{,}024 \\
MMLU-Pro                   & 12{,}032 & Multiple choice  & 5 & Greedy                 & 1 & 1{,}792 \\
BBH                        & 6{,}511 & Direct answer    & 3 & Greedy                 & 1 & 8{,}192 \\
AGIEval-EN                 & 3{,}852 & Multiple choice  & 5 & Greedy                 & 1 & 2{,}688 \\
HumanEval                  & 164 & Code completion  & 3 & $T = 0.2$, $\text{top-}p = 0.95$ & 4 & 4{,}096 \\
HumanEval+                 & 164 & Code completion  & 3 & $T = 0.2$, $\text{top-}p = 0.95$ & 4 & 4{,}096 \\
MBPP                       & 500 & Code completion  & 3 & Greedy                 & 1 & 4{,}096 \\
MBPP+                      & 378 & Code completion  & 3 & Greedy                 & 1 & 4{,}096 \\
GSM-8K                     & 1{,}319 & Chain of thought & 8 & Greedy                 & 1 & 8{,}192 \\
MATH-500                   & 500 & Chain of thought & 4 & Greedy                 & 1 & 8{,}192 \\
GPQA-Diamond               & 198 & Multiple choice  & 5 & Greedy                 & 1 & 4{,}096 \\
SuperGPQA                  & 26{,}529 & Multiple choice  & 5 & Greedy                 & 1 & 8{,}192 \\
CMMLU                      & 11{,}582 & Multiple choice  & 5 & Greedy                 & 1 & 1{,}024 \\
\bottomrule
\end{tabular*}
\endgroup
\end{table}

%% file: tables/leak_full.tex
\begin{table}[H]
\centering
\setlength{\abovecaptionskip}{8pt}
\setlength{\belowcaptionskip}{7pt}
\caption{Recitation rates for every benchmark probed and every base model evaluated. Each rate is the percentage of distinct test items matched at L3, counted only over material absent from the model input --- L3 requires the question, its options or reading passage, and the gold answer all to appear in a single generated item. Shading marks a rate above 5\%.}
\label{tab:leak-full}
\begingroup
\small
\setlength{\tabcolsep}{4pt}
\setlength{\extrarowheight}{1.2pt}
\renewcommand{\arraystretch}{1.02}
\ifdefined\fittab\else\newsavebox{\fittab}\fi
\sbox{\fittab}{%
\begin{tabular}{@{}lccccc!{\vrule}c@{}}
\toprule
\addlinespace[4.5pt]
Benchmark & \shortstack{\evalmodelname{}} & \shortstack{DeepSeek-V4-Flash-Base\\284B-A13B} & \shortstack{MiMo-V2.5-Base\\310B-A15B} & \shortstack{Hy4-Flash-Base\\220B-A12B} & \shortstack{Nemotron-3-Ultra-Base\\550B-A55B} & \shortstack{Marin-Mochi-Base\\535B-A23B} \\
\midrule
TriviaQA               & 0.1 & 0.3 & 0.3 & $<$0.1 & 0.0 & \cellcolor{red!9}\textbf{17.7} \\
ARC-Easy               & 0.0 & 0.0 & 0.0 & 0.0 & 0.0 & 0.0 \\
ARC-Challenge          & 0.0 & 0.0 & 0.0 & 0.0 & 0.0 & 0.0 \\
OpenBookQA             & 0.0 & 0.0 & 0.0 & 0.0 & 0.2 & 4.0 \\
PIQA                   & 0.0 & 0.0 & 0.0 & 0.0 & 0.0 & 0.1 \\
MMLU                   & 0.4 & $<$0.1 & 0.7 & 0.1 & $<$0.1 & \cellcolor{red!9}\textbf{7.1} \\
MMLU-Redux             & 0.2 & 0.1 & 1.1 & $<$0.1 & 0.1 & \cellcolor{red!9}\textbf{7.2} \\
MMLU-Pro               & $<$0.1 & $<$0.1 & $<$0.1 & $<$0.1 & 0.0 & $<$0.1 \\
BBH                    & 1.4 & \cellcolor{red!9}\textbf{5.3} & 1.2 & 0.8 & 0.8 & 1.9 \\
AGIEval-EN             & 0.7 & 2.1 & 1.0 & 0.3 & 0.9 & 0.5 \\
HumanEval              & 0.6 & \cellcolor{red!9}\textbf{7.9} & \cellcolor{red!55}\textbf{94.5} & \cellcolor{red!9}\textbf{10.4} & \cellcolor{red!42}\textbf{65.2} & \cellcolor{red!55}\textbf{97.6} \\
HumanEval+             & 1.2 & 3.0 & \cellcolor{red!9}\textbf{11.6} & 4.9 & 4.3 & \cellcolor{red!9}\textbf{9.8} \\
MBPP                   & 0.0 & 0.0 & 0.4 & 0.0 & 0.2 & \cellcolor{red!18}\textbf{34.2} \\
MBPP+                  & 0.0 & 0.3 & 0.0 & 0.0 & 0.0 & \cellcolor{red!9}\textbf{5.8} \\
GSM-8K                 & 0.7 & 0.8 & \cellcolor{red!9}\textbf{5.2} & 0.3 & 0.4 & \cellcolor{red!42}\textbf{76.2} \\
MATH-500               & 0.0 & 0.0 & 0.0 & 0.0 & 0.0 & 0.0 \\
GPQA-Diamond           & 0.0 & 0.0 & 1.0 & 0.0 & 0.0 & 0.0 \\
SuperGPQA              & 0.0 & 0.0 & 0.0 & 0.0 & 0.0 & 0.0 \\
CMMLU                  & 1.3 & 1.2 & 2.2 & 1.4 & 0.0 & 0.0 \\
\midrule
Mean & 0.35 & 1.11 & 6.27 & 0.96 & 3.80 & 13.79 \\
Benchmarks above 5\% & 0 & 2 & 3 & 1 & 1 & 8 \\
\bottomrule
\end{tabular}%
}%
\ifdim\wd\fittab>\linewidth\resizebox{\linewidth}{!}{\usebox{\fittab}}\else\usebox{\fittab}\fi
\endgroup
\end{table}